\documentclass[letterpaper]{article} 
\let\arxivAddContentsLine\addcontentsline
\usepackage[preprint]{aaai2027}  
\usepackage[hyphens]{url}  
\usepackage{graphicx} 
\usepackage{natbib}  
\usepackage{caption} 
\usepackage{amsmath,amssymb,amsthm,mathtools,bm}
\usepackage{enumitem}
\usepackage{booktabs}
\usepackage{multirow}
\usepackage{tabularx}
\usepackage{subcaption}
\usepackage{aliascnt,placeins}
\usepackage[capitalize]{cleveref}
\usepackage{microtype}

\newtheorem{theorem}{Theorem}

\newtheorem{proposition}{Proposition}
\newtheorem{corollary}{Corollary}
\newtheorem{assumption}{Assumption}

\newtheorem{remark}{Remark}

\newtheorem{appendixtheorem}{Theorem}[section]
\crefalias{appendixtheorem}{theorem}
\newaliascnt{appendixlemma}{appendixtheorem}
\newtheorem{appendixlemma}[appendixlemma]{Lemma}
\aliascntresetthe{appendixlemma}
\crefalias{appendixlemma}{lemma}
\newaliascnt{appendixproposition}{appendixtheorem}

\aliascntresetthe{appendixproposition}
\crefalias{appendixproposition}{proposition}
\newaliascnt{appendixcorollary}{appendixtheorem}
\newtheorem{appendixcorollary}[appendixcorollary]{Corollary}
\aliascntresetthe{appendixcorollary}
\crefalias{appendixcorollary}{corollary}
\newaliascnt{appendixassumption}{appendixtheorem}
\newtheorem{appendixassumption}[appendixassumption]{Assumption}
\aliascntresetthe{appendixassumption}
\crefalias{appendixassumption}{assumption}
\newaliascnt{appendixdefinition}{appendixtheorem}

\aliascntresetthe{appendixdefinition}
\crefalias{appendixdefinition}{definition}
\newaliascnt{appendixremark}{appendixtheorem}
\newtheorem{appendixremark}[appendixremark]{Remark}
\aliascntresetthe{appendixremark}
\crefalias{appendixremark}{remark}

\crefname{assumption}{Assumption}{Assumptions}
\Crefname{assumption}{Assumption}{Assumptions}
\crefname{theorem}{Theorem}{Theorems}
\Crefname{theorem}{Theorem}{Theorems}
\crefname{lemma}{Lemma}{Lemmas}
\Crefname{lemma}{Lemma}{Lemmas}
\crefname{proposition}{Proposition}{Propositions}
\Crefname{proposition}{Proposition}{Propositions}
\crefname{corollary}{Corollary}{Corollaries}
\Crefname{corollary}{Corollary}{Corollaries}

\DeclareMathOperator*{\argmax}{arg\,max}

\newcommand{\R}{\mathbb{R}}
\newcommand{\ip}[2]{\left\langle #1,#2\right\rangle}
\newcommand{\norm}[1]{\left\lVert #1\right\rVert}
\newcommand{\Dpsi}{D_\psi}
\newcommand{\psinorm}[1]{\norm{#1}_{\psi}}
\newcommand{\dualnorm}[1]{\norm{#1}_{\psi,*}}
\newcommand{\dd}{\,\mathrm{d}}
\newcommand{\e}{\mathrm{e}}
\newcommand{\Loss}{\mathcal L}
\newcommand{\eps}{\varepsilon}

\newcommand{\calK}{\mathcal K}

\newcommand{\calS}{\mathcal S}

\newcommand{\sigema}{\sigma}

\title{The Implicit Bias of Normalized Momentum Mirror Descent for Separable Linear Classification}
\author{
    Yixuan Yang\textsuperscript{\rm 1}\equalcontrib,
    Gao Huang\textsuperscript{\rm 2}\equalcontrib\corresponding,
    Xiangkun Wu\textsuperscript{\rm 1}\equalcontrib,
    Song Li\textsuperscript{\rm 1}\corresponding
}
\affiliations{
    \textsuperscript{\rm 1}School of Mathematical Sciences, Zhejiang University\\
    \textsuperscript{\rm 2}Department of Mathematics, National University of Singapore\\
    yixuanyang@zju.edu.cn, hgmath@nus.edu.sg, 12235031@zju.edu.cn, songli@zju.edu.cn
}

\begin{document}
\addtocontents{toc}{\protect\setcounter{tocdepth}{-1}}

\copyrighttext{\raggedright Accepted to the 41st AAAI Conference on
  Artificial Intelligence (AAAI-27), Main Technical Track.}
\maketitle

\begin{abstract}
Understanding the implicit bias of optimization algorithms is central to explaining which interpolating solutions are selected by overparameterized models.
In this paper, we characterize the implicit bias of normalized momentum mirror flow (NMMF) and normalized momentum mirror descent (NMMD) for separable linear classification with exponentially tailed losses and absolutely homogeneous mirror potentials.
Within a unified framework for the continuous and discrete dynamics, we prove that the NMMF trajectory and the iterates generated by NMMD converge in direction to the maximum-margin classifier induced by the mirror geometry. 
We further establish convergence rates for both the Bregman directional error and the maximum-margin gap.
Our results distinguish the roles of geometry and momentum: the mirror potential determines the selected maximum-margin solution, while momentum affects the optimization dynamics without altering the implicit bias.
This perspective also connects with existing implicit bias results for optimizers such as Adam and Muon, suggesting more broadly that differences in solution selection may reflect the geometry induced by the optimizer.
Experiments on linear models and neural networks corroborate these theoretical predictions.
\end{abstract}

\section{Introduction}\label{sec:introduction}

Modern machine learning models, particularly deep neural networks, have achieved remarkable success across a broad range of applications, including computer vision and language modeling \citep{DosovitskiyEtAl2021,BrownEtAl2020}.  
Many of these models are overparameterized, yet they often generalize well \citep{ZhangBengioHardtRechtVinyals2017,BelkinHsuMaMandal2019}.  
One possible explanation is the \emph{implicit bias} introduced by the optimization algorithm, which favors particular solutions even without explicit regularization.

Gradient descent (GD) has been by far the most extensively studied algorithm in the implicit bias literature, particularly in the setting of separable linear classification.
The GD update can be written in the following form
$$
w_{t+1} = w_t - \eta_t g_t,
$$
where $g_t:=\nabla\Loss(w_t)$.  
On linearly separable data, GD drives the empirical loss to zero, while the norms of its iterates tend to infinity.  
Nevertheless, the normalized iterates converge to the Euclidean maximum-margin direction \citep{SoudryEtAl2018}.  
This directional convergence characterizes the classifier implicitly selected by GD.
Subsequent work has extended this analysis to broader classes of losses and stepsize regimes, providing refined guarantees for directional and margin convergence \citep{JiTelgarsky2018Risk,NacsonEtAl2019Convergence,JiTelgarsky2021PrimalDual}.  
Beyond classification, implicit bias of GD has also been studied in overparameterized linear regression \citep{GunasekarEtAl2018Geometry} and diagonal linear networks \citep{WoodworthGunasekarLeeSoudrySrebro2020,PesmePillaudVivienFlammarion2021,ChouMalyRauhut2023}.

In practice, incorporating momentum into gradient methods can accelerate neural network training \citep{Polyak1964,SutskeverMartensDahlHinton2013} and improve generalization in overparameterized settings \citep{JelassiLi2022Momentum}.  
For separable linear classification, momentum GD has been shown to select the same Euclidean maximum-margin direction as GD in both binary and multiclass problems \citep{WangEtAl2022Momentum,FanSchmidtThrampoulidis2025}.  
Thus, momentum can alter the optimization dynamics, yet it preserves the implicit bias of GD in linear classification.
This invariance, however, is not universal: momentum has been shown to alter the solution selected by continuous-time GD in diagonal linear networks \citep{LyuWangWangZhu2025}.

Mirror descent (MD) \citep{NemirovskiYudin1983,BeckTeboulle2003} is an important first-order optimization method.  
While GD updates $w_t$ directly, MD updates the dual variable $\nabla\psi(w_t)$ associated with a convex potential $\psi$.
Specifically, its update takes the form
$$
\nabla\psi(w_{t+1})
=
\nabla\psi(w_t)-\eta_t g_t,
$$
where the mirror map $\nabla\psi$ sends $w_t$ to the dual space, the update is performed there, and $(\nabla\psi)^{-1}$ maps the result back to the primal space.  
Its applications include stochastic optimization \citep{NemirovskiJuditskyLanShapiro2009,DuchiEtAl2010Composite}, online learning \citep{DuchiHazanSinger2011}, and policy optimization in reinforcement learning \citep{YangEtAl2022PolicyMirror}.  
Existing work on the implicit bias of MD without momentum shows that its iterates converge in direction to the maximum-margin solution induced by the mirror geometry for separable classification \citep{SunAhnThrampoulidisAzizan2022,SunGatmiryAhnAzizan2023}.  
However, it remains unclear \textit{whether momentum preserves the maximum-margin direction induced by the mirror geometry or leads to a different convergence direction}.

To address this question, we analyze normalized momentum mirror descent (NMMD) and the corresponding continuous time dynamics, normalized momentum mirror flow (NMMF) in separable classification.  
Homogeneous mirror potentials provide a natural setting for this question since each potential induces a norm and an associated maximum-margin problem. 
We consider a broad class of such potentials, including $\ell_p^p$, weighted $\ell_p^p$, and ellipsoidal potentials.  
For both dynamics, the margin gap is the difference between the maximum margin and the normalized margin, whereas the Bregman directional error quantifies the deviation of the weight direction from the corresponding maximum-margin direction.

\paragraph{Our Contributions.} Our main contributions are as follows:

\begin{enumerate}
\item For separable linear classification with an exponentially tailed loss, we establish global existence and maximum-margin selection for NMMF with every exponential moving average (EMA) time scale $\tau>0$. 
Under a smoothed homogeneous mirror potential of degree $L\ge2$, the Bregman directional error and margin gap converge at rates $\widetilde O(t^{-1/(L-1)})$ and $\widetilde O(t^{-1/(2(L-1))})$, respectively.  

\item Under the same setting, we prove that the weight direction of NMMD converges to the same maximum-margin direction for every momentum parameter $\beta\in[0,1)$ and polynomial stepsize $\eta_t=\eta_0(t+t_0)^{-a}$, $0<a\le1$, including normalized mirror descent at $\beta=0$.  
For $0<a<1$, the Bregman directional error and margin gap decay at rates $\widetilde O(t^{-(1-a)/(L-1)})$ and $\widetilde O(t^{-(1-a)/(2(L-1))})$, respectively; the rates are logarithmic at $a=1$.  
We also analyze normalization after momentum: under an additional relative curvature condition, it preserves the selector but incurs a tracking error, so normalization before momentum yields a sharper upper bound on the Bregman directional error for $L=2$ and $0<a<1/2$.

\item We experimentally validate our theoretical predictions across the considered mirror geometries.  
For separable linear classification, we compare the NMMD with independently computed maximum-margin solutions and observe that its iterates approach the solution induced by the training geometry.  
Moreover, varying the momentum parameter changes the optimization trajectory but leaves this selected direction unchanged.  
Across polynomial stepsize schedules, smaller values of $a$ yield a larger accumulated stepsize and therefore lower both the margin gap and Bregman directional error sooner, as predicted by our theory.  
We further extend the experiments to neural networks with two layers on MNIST and CIFAR-10 and observe larger normalized margins when the training and evaluation geometries are aligned.  
This suggests that our findings may persist beyond the linear setting.
\end{enumerate}

\begin{table*}[t]
\centering
{
\small
\setlength{\tabcolsep}{3.0pt}
\begin{tabularx}{\textwidth}{@{}
>{\raggedright\arraybackslash}p{2.15cm}
>{\raggedright\arraybackslash}p{2.20cm}
>{\raggedright\arraybackslash}p{3.65cm}
>{\raggedright\arraybackslash}p{2.60cm}
>{\raggedright\arraybackslash}X
>{\raggedright\arraybackslash}p{2.60cm}@{}}
\toprule
& \textbf{Method}
& \textbf{Update}
& \textbf{Margin Geometry}
& \textbf{Convergence Rate}
& \textbf{Reference} \\
\midrule
& GD
& $g_t$
& $\norm{\cdot}_2$
& $O((\log t)^{-1})$
& \mbox{Soudry et al.~\citeyearpar{SoudryEtAl2018}} \\

& Momentum GD
& $M_t$
& $\norm{\cdot}_2$
& $O((\log t)^{-1})$
& \mbox{Wang et al.~\citeyearpar{WangEtAl2022Momentum}} \\

& {{Adam} ($\epsilon=0$)}
& $m_t/\sqrt{v_t}$
& $\norm{\cdot}_\infty$
& $\widetilde O(t^{-1/3})$
& \mbox{Zhang et al.~\citeyearpar{ZhangZouCao2024}} \\

& Muon
& $\operatorname{polar}(M_t)$
& $\norm{\cdot}_{S_\infty}$
& $\widetilde O(t^{-1/2})$
& \mbox{Fan et al.~\citeyearpar{FanSchmidtThrampoulidis2025}} \\
\midrule

\multirow[c]{5}{2.15cm}{\textbf{Mirror descent}}
& Plain MD
& $g_t$
& $\norm{\cdot}_p$
& $O((\log t)^{-\frac{p-1}{p}})$\textsuperscript{*}
& \mbox{Sun et al.~\citeyearpar{SunAhnThrampoulidisAzizan2022}} \\

& \multirow[c]{2}{2.20cm}{\textbf{NMD}}
& $g_t/\Loss(w_t)$
& \multirow[c]{2}{2.60cm}{$\psinorm{\cdot}$}
& $O(t^{-\frac{3L-1-L^2}{2L}+\zeta})$\textsuperscript{*}
& \mbox{Sun et al.~\citeyearpar{SunGatmiryAhnAzizan2023}} \\

&
& $g_t/\dualnorm{g_t}$
&
& $\widetilde O(t^{-\frac{1-a}{2(L-1)}})$\textsuperscript{**}
& \mbox{\textbf{\Cref{cor:zero-memory}}} \\

& \multirow[c]{2}{2.20cm}{\textbf{NMMD}}
& $\operatorname{EMA}(g_t/\dualnorm{g_t})$
& \multirow[c]{2}{2.60cm}{$\psinorm{\cdot}$}
& $\widetilde O(t^{-\frac{1-a}{2(L-1)}})$\textsuperscript{**}
& \mbox{\textbf{\Cref{thm:descent-fixedbeta}}} \\

&
& $M_t/\dualnorm{M_t}$
&
& $\widetilde O(t^{-\frac{q}{2(L-1)}})$\textsuperscript{**}
& \mbox{\textbf{Theorem~\ref{thm:postnorm-explicit-rate}}} \\
\bottomrule
\end{tabularx}
\vspace{1pt}
\begin{minipage}{\textwidth}
\small
\textsuperscript{*}
We derive the starred rates for the margin gap from the Bregman directional error bounds proved in the cited works using the corresponding uniform convexity inequalities.
This conversion may not be sharp; for NMD, the displayed rate holds when $L<(3+\sqrt5)/2$, for any $\zeta>0$.
\par
\textsuperscript{**}
We display our results for the stepsize schedule $\eta_t\asymp t^{-a}$ with $0<a<1$, and define $q:=\min\{1-a,L-2+a\}$.
\end{minipage}
}
\caption{Summary of representative results on implicit bias and margin convergence for separable linear classification.
Here, $g_t$ and $G_t$ denote vector and matrix loss gradients, respectively, with $M_t$ representing the corresponding EMA.  For a matrix $X$, $\operatorname{polar}(X)$ is its polar factor and $\norm{X}_{S_\infty}$ is its spectral norm.}
\label{tab:momentum-implicit-bias}
\end{table*}

\section{Related Work}
\label{sec:related-work}
\paragraph{Mirror descent.}
Mirror descent plays a crucial role in learning theory.  
The convex potential determines the update geometry and can be chosen to reflect the structure of the problem \citep{Bregman1967,BeckTeboulle2003}.  
Within this framework, prior work has established convergence guarantees for convex optimization \citep{Nesterov2009}, stochastic optimization \citep{NemirovskiJuditskyLanShapiro2009,AzizanHassibi2019}, and regret bounds for online learning \citep{DuchiHazanSinger2011}.  
Furthermore, mirror descent provides a geometric perspective on reparameterized models: for diagonal linear networks in regression and classification, gradient flow on the network parameters can be expressed as mirror flow of the induced linear predictor \citep{WoodworthGunasekarLeeSoudrySrebro2020,MoroshkoWoodworthGunasekarLeeSrebro2020,LiWangLeeArora2022}.

\paragraph{Momentum methods and modern optimizers.}
Momentum is a central component of modern optimizers such as Adam \citep{KingmaBa2015}, AdamW \citep{LoshchilovHutter2019}, and Muon \citep{JordanEtAl2024Muon}, all of which incorporate information from past gradients into their updates.  
Its classical motivation comes from the heavy ball method \citep{Polyak1964} and Nesterov acceleration \citep{Nesterov1983}, which were developed to accelerate optimization; carefully tuned momentum has also proved effective in training deep neural networks \citep{SutskeverMartensDahlHinton2013}.  
Momentum can also improve generalization in specific neural network models \citep{JelassiLi2022Momentum}.  
Related extensions of mirror descent incorporate momentum or weighted histories of gradients to obtain accelerated convergence \citep{KricheneBayenBartlett2015} or regret bounds \citep{BalseiroLuMirrokniSivan2022}.

\paragraph{Implicit bias and maximum-margin selection.}
The maximum-margin implicit bias of gradient descent and its convergence properties are well understood \citep{SoudryEtAl2018,JiTelgarsky2018Risk,NacsonEtAl2019Convergence,JiTelgarsky2021PrimalDual,WuBartlettTelgarskyYu2024,HuiMaYangLi2025}.  
For linear classifiers, subsequent work has extended this characterization to steepest descent \citep{GunasekarEtAl2018Geometry}, mirror descent and mirror flow \citep{SunAhnThrampoulidisAzizan2022,SunGatmiryAhnAzizan2023,WangHuMuthukumarAbernethy2023,PesmeDragomirFlammarion2024}, and methods with momentum, including momentum GD \citep{WangEtAl2022Momentum}, Adam \citep{ZhangZouCao2024}, and Muon \citep{FanSchmidtThrampoulidis2025}.  
Beyond linear models, recent work has studied implicit bias of Muon in smooth homogeneous neural networks \citep{GronichVardi2026}, and Transformers \citep{WuYangHuangLi2026Muon}.

\paragraph{Our work.}
For separable classification, we study whether momentum preserves the maximum-margin direction induced by a homogeneous mirror potential. 
We analyze both normalized momentum mirror descent and its continuous-time counterpart, normalized momentum mirror flow.
When $\beta=0$, the discrete algorithm reduces to normalized mirror descent (NMD).  
Our NMD normalizes each gradient by its exact dual norm, whereas the update analyzed by \citet{SunGatmiryAhnAzizan2023} divides the gradient by the loss.  
\Cref{tab:momentum-implicit-bias} summarizes the related results by their updates, margin geometries, and convergence rates.

\section{Preliminaries}
\label{sec:setup-results}
\paragraph{Notations.}
Let $\R_+:=[0,\infty)$, and, for any positive integer $n$, write $[n]:=\{1,\ldots,n\}$.
For vectors $u,v,z\in\R^d$, $\ip{u}{v}$ denotes the Euclidean inner product, and $z_j$ the $j$-th coordinate of $z$.
Given $1\le p<\infty$, the $\ell_p$ norm is denoted by $\norm{z}_p:=\bigl(\sum_{j=1}^d|z_j|^p\bigr)^{1/p}$, while $\norm{z}_\infty:=\max_{j\in[d]}|z_j|$.
Throughout, $L\ge2$ denotes the degree of absolute homogeneity of the mirror geometry.
The Fenchel conjugate of a proper function $f:\R^d\to(-\infty,+\infty]$ is defined by $f^*(\xi):=\sup_{w\in\R^d}\{\ip{\xi}{w}-f(w)\}$.
Let $F:\R^d\to\R_+$ be convex, positive definite, and absolutely $L$-homogeneous.
The norm induced by $F$ is denoted by $\norm{w}_{F}:=\inf\{r>0:F(w/r)\le1\}=F(w)^{1/L}$, and the corresponding dual norm by $\norm{\xi}_{F,*}:=\sup_{\norm{w}_{F}\le1}\ip{\xi}{w}$.
For nonnegative quantities $A(s)$ and $B(s)$, with $B(s)>0$ eventually, 
we write $A(s)=O(B(s))$ if $A(s)\le CB(s)$ for all sufficiently large $s$, 
and $A(s)=\Theta(B(s))$ if $cB(s)\le A(s)\le CB(s)$, where $c,C>0$ 
are independent of $s$.
Moreover, $A(s)=o(B(s))$ indicates that $A(s)/B(s)\to0$.
We write $A(s)=\widetilde O(B(s))$ if $A(s)=O\bigl(B(s)\log^k(e+s)\bigr)$ for some $k\ge0$.
A subscript in $O_\alpha(\cdot)$ indicates that the hidden constant may depend on the parameter $\alpha$.

\paragraph{Setup.}
We consider binary linear classification with training samples
$(x_i,y_i)_{i=1}^n\subset\R^d\times\{\pm1\}$.
The classifier $f_w:\R^d\to\R$ is the linear model
$f_w(x):=\ip{x}{w}$, parameterized by $w\in\R^d$, and its predicted
label is $\operatorname{sign}(f_w(x))$.
For simplicity, we absorb the label into the signed data vector
$a_i:=y_i x_i$, so the margin of sample $i$ is
$y_i f_w(x_i)=\ip{a_i}{w}$.
The margin is positive precisely when sample $i$ is classified
correctly, and a larger margin represents greater confidence in the correct
prediction.

Given a loss $\ell:\R\to\R_+$, we train
$w$ by minimizing the empirical risk
\begin{equation}\label{eq:loss}
        \Loss(w)
        =\frac1n\sum_{i=1}^n\ell\bigl(y_i f_w(x_i)\bigr)
        =\frac1n\sum_{i=1}^n\ell\bigl(\ip{a_i}{w}\bigr).
\end{equation}

\paragraph{Assumptions.}
We next state the assumptions required for our implicit bias analysis.
First, we assume that the loss $\ell$ has an exponential tail, a standard assumption used in previous works \citep{SoudryEtAl2018,NacsonEtAl2019Convergence,WangEtAl2022Momentum,SunGatmiryAhnAzizan2023,PesmeDragomirFlammarion2024}.
\begin{assumption}\label{ass:loss}
We assume that the loss function $\ell:\R\to\R_+$ satisfies:
\begin{enumerate}[label=(A\arabic*)]
\item $\ell\in C^2(\R)$, $\ell(z)>0$, $\ell'(z)<0$, and $\ell''(z)\ge0$ for all $z\in\mathbb{R}$.
\item $\ell$ has an exponential tail, i.e., there are positive constants $c_1^-,c_1^+,c_2^-,c_2^+$, an exponent $\mu>0$, and a threshold $z_0\in\R$ such that for all $z\ge z_0$,
\begin{equation*}
\begin{aligned}
        c_1^-\e^{-\mu z}&\le \ell(z)\le c_1^+\e^{-\mu z},\\
        c_2^-\e^{-\mu z}&\le -\ell'(z)\le c_2^+\e^{-\mu z}.
\end{aligned}
\end{equation*}
\end{enumerate}
\end{assumption}
\Cref{ass:loss} is satisfied by a broader family.
In particular, for any $\mu>0$ and $r\ge0$, consider
$$
        \ell_r(z):=
        \begin{cases}
        \dfrac{(1+\e^{-\mu z})^r-1}{r}, & r>0,\\[8pt]
        \log(1+\e^{-\mu z}), & r=0.
        \end{cases}
$$
The case $r=0$ is understood as the limit of the first formula as $r\downarrow0$.
When $\mu=1$, the choices $r=1$ and $r=0$ recover the exponential loss $\ell(z)=\e^{-z}$ and the logistic loss $\ell(z)=\log(1+\e^{-z})$, respectively.

\begin{assumption}\label{ass:base-potential}
Let $L\ge2$.  
The potential function $\Phi:\R^d\to\R_+$ satisfies:
\begin{enumerate}[label=(B\arabic*)]
\item $\Phi\in C^2(\R^d\setminus\{0\})$ is convex.
\item $\Phi$ is positive definite in the sense that $\Phi(w)\ge 0$ for all $w\in\R^d$, and $\Phi(w)=0\Longleftrightarrow w=0$.
\item $\Phi$ is absolutely $L$-homogeneous, i.e., $\Phi(cw)=|c|^L\Phi(w)$, for all $c\in\R$.
\end{enumerate}
\end{assumption}

The class of potentials in \Cref{ass:base-potential} includes the following representative examples.
Each is absolutely $L$-homogeneous, with $L=p$ in the first two cases.
\begin{enumerate}
\item \textbf{$\ell_p^p$ potential.}  For $p\ge2$,
$\Phi(w)=\frac1p\norm{w}_p^p$.
\item \textbf{Weighted $\ell_p^p$ potential.}  For $p\ge2$ and weights $\alpha_j>0$, $\Phi(w)=\frac1p\sum_{j=1}^d \alpha_j |w_j|^p$.
\item \textbf{Ellipsoidal potential.}  Let $Q\succ0$ and $L\ge2$.  Then
$\Phi(w)=\frac1L\left(w^\top Qw\right)^{L/2}$.
\end{enumerate}

For $\eps>0$, we define the smoothed mirror potential
\begin{equation}\label{eq:psi-eps}
        \psi(w):=\Psi_{\Phi,\eps}(w)
        :=\frac1L\left((L\Phi(w))^{2/L}
          +\eps\norm{w}_2^2\right)^{L/2}.
\end{equation}
When $\eps=0$, $\psi$ reduces to the base potential $\Phi$.
In Appendix~\ref{app:unsmoothed-lp}, we extend our main results to unsmoothed $\ell_p^p$ potentials
under additional conditions.

The norm induced by the potential $\psi$ has a simple expression in terms of $\psi$ itself:
\begin{equation}\label{eq:notation-psi-norm}
        \psinorm{w}:=\inf\{r>0:\psi(w/r)\le1\}=\psi(w)^{1/L}.
\end{equation}

Finally, we assume that the
dataset is linearly separable and that the data vectors are bounded
\citep{JiTelgarsky2018Risk,ZhangZouCao2024,FanSchmidtThrampoulidis2025}.
\begin{assumption}\label{ass:data_separation}
There exists $w^*\in\R^d$ such that
$\ip{a_i}{w^*}>0$ for every $i\in[n]$.
\end{assumption}

\begin{assumption}\label{ass:data_bound}
$C_X:=\max_{i\in[n]}\dualnorm{x_i}<\infty$.
\end{assumption}

\paragraph{Bregman divergence and maximum margin.}
The Bregman divergence associated with the potential $\psi$ for $v,w\in\R^d$ is defined as
$$
        \Dpsi(v,w)
        :=\psi(v)-\psi(w)-\ip{\nabla\psi(w)}{v-w}.
$$
Strict convexity of $\psi$ ensures that $\Dpsi(v,w)\ge0$, with equality if and only if $v=w$.
For $w\ne0$, we use
$\Dpsi(u,w/\psinorm{w})$ as the directional error associated with the
mirror geometry.

Under \Cref{ass:data_separation}, define the maximum margin of the dataset w.r.t. the norm $\psinorm{\cdot}$ and the corresponding maximum-margin direction by
\begin{equation}\label{eq:max-margin}
\begin{aligned}
        \widehat\gamma
        &:=\max_{v:\psinorm{v}\le1}\min_i \ip{a_i}{v}>0,\\
        u
        &:=\argmax_{v:\psinorm{v}\le1}\min_i \ip{a_i}{v}.
\end{aligned}
\end{equation}
This maximizer is unique for the smoothed geometry.

\paragraph{Discrete and continuous dynamics.}
We next introduce the discrete and continuous optimization dynamics analyzed
in this paper.  We define the normalized gradient of $\Loss$ by
$b(w):=\nabla\Loss(w)/\dualnorm{\nabla\Loss(w)}$.

We consider \textit{normalized momentum mirror descent} (NMMD) with the updates
\begin{equation}\label{eq:momentum-mirror-descent}
        \begin{aligned}
        &m_{t}=\beta m_{t-1}+(1-\beta) b(w_{t}),\\
        &\theta_{t+1}=\theta_t-\eta_t m_{t},\\
        &\theta_t:=\nabla\psi(w_t),
\end{aligned}
\end{equation}
where $m_{-1}=0$, $\eta_t>0$ is the stepsize, and
$\beta\in[0,1)$ is the momentum parameter.
For notational simplicity, we have defined the mirror coordinate
$\theta_t:=\nabla\psi(w_t)$ in the last line of
\eqref{eq:momentum-mirror-descent}.  With this notation, the second line
can be written equivalently as
$\nabla\psi(w_{t+1})=\nabla\psi(w_t)-\eta_t m_t$.

We also study the corresponding continuous dynamics with an EMA time scale
$\tau>0$, namely \textit{normalized momentum mirror flow} (NMMF):
\begin{equation}\label{eq:main-flow}
        \begin{aligned}
        &\tau\dot m(t)=b(w(t))-m(t),\\
        &\dot\theta(t)=-m(t),\\
        &\theta(t):=\nabla\psi(w(t)).
        \end{aligned}
\end{equation}
The second equation is the continuous analogue of the discrete update in
mirror coordinates, paralleling the standard passage from gradient descent
to gradient flow
\citep{WoodworthGunasekarLeeSoudrySrebro2020,LeeEtAl2019Wide,ChizatOyallonBach2019}.
The first equation gives a continuous representation of an EMA
\citep{BelottoDaSilvaGazeau2020,BarakatBianchi2021,GronichVardi2026}; for
$0\le s\le t$, its solution is
$$
        m(t)=e^{-(t-s)/\tau}m(s)
        +\frac1\tau\int_s^t e^{-(t-r)/\tau}b(w(r))\dd r ,
$$
where the initial state $m(s)$ and the past normalized gradients
$\{b(w(r)):s\le r\le t\}$ carry total weights
$e^{-(t-s)/\tau}$ and $1-e^{-(t-s)/\tau}$, respectively, which sum to
one.
We apply the implicit Euler method with step size $\eta_t$ to the EMA
equation and obtain
\begin{equation}\label{eq:main-flow-implicit-euler-update}
        m_t=\frac{\tau}{\tau+\eta_t}m_{t-1}
        +\frac{\eta_t}{\tau+\eta_t}b(w_t),
\end{equation}
so the corresponding momentum parameter is
$\beta_t=\tau/(\tau+\eta_t)$.
In Appendix~\ref{app:implicit-euler-ema-proof}, we analyze the implicit bias of NMMD with this choice of $\beta_t$.
\section{Main Results}
\label{sec:main-results}

In this section, we provide theoretical analyses of NMMF and NMMD in continuous and
discrete time, respectively, for the mirror potential $\psi$.

\subsection{Implicit Bias of NMMF}
\label{sec:flow-main}

This subsection presents a theoretical analysis of NMMF, establishing convergence rates for the Bregman directional error and
the maximum-margin gap.  The flow in \eqref{eq:main-flow} is the continuous
counterpart of the discrete dynamics in
\eqref{eq:momentum-mirror-descent} and serves as a warm-up before we account
for the effect of the finite step sizes $\eta_t$ in the discrete analysis.
Appendix~\ref{app:mirror-flow-implicit-bias} contains the complete convergence proof and the proof of global existence.

We first establish global existence from every finite initialization,
ensuring that the flow is well defined for all $t\ge0$.
\begin{proposition}\label{prop:flow-global}
Assume that \Cref{ass:loss,ass:base-potential,ass:data_separation} hold.  
For every finite initial value $(\theta_0,m_0)\in\R^d\times\R^d$, there exists a global $C^1$ solution
$$
        (\theta,m):[0,\infty)\to\R^d\times\R^d
$$
of \eqref{eq:main-flow} with $(\theta(0),m(0))=(\theta_0,m_0)$.
\end{proposition}

With global existence established, the following theorem gives convergence
rates for the Bregman directional error and the maximum-margin gap of the
NMMF in \eqref{eq:main-flow}.
\begin{theorem}\label{thm:flow}
Assume that \Cref{ass:loss,ass:base-potential,ass:data_separation,ass:data_bound} hold.  
Let $(\theta,m):[0,\infty)\to\R^d\times\R^d$ be any global $C^1$ dual solution of \eqref{eq:main-flow} with finite initial value $(\theta(0),m(0))$.
Then
\begin{equation}\label{eq:flow-rate}
        \Dpsi\left(u,\frac{w(t)}{\psinorm{w(t)}}\right)
        =O\left(\rho_L(t)\right),
\end{equation}
and
\begin{equation}\label{eq:flow-margin-rate}
        0\le\widehat\gamma-\min_i y_i\left\langle x_i,\frac{w(t)}{\psinorm{w(t)}}\right\rangle
        =O\left(\sqrt{\rho_L(t)}\right),
\end{equation}
where
\begin{equation}\label{eq:rate-scale}
        \rho_L(s):=
        \begin{cases}
        \dfrac{\log(\e+s)}{1+s}, & L=2,\\[6pt]
        (1+s)^{-1/(L-1)}, & L>2.
        \end{cases}
\end{equation}
\end{theorem}

\begin{remark}\label{rem:flow-rate-summary}
\Cref{thm:flow} shows that the normalized weight
$w(t)/\psinorm{w(t)}$ converges to $u$, while its margin converges to
$\widehat\gamma$.  Here, $u$ is the maximum-margin direction determined
by the mirror potential $\psi$.
More precisely, the Bregman directional error and the maximum-margin gap
converge at rates
$\widetilde O(t^{-1/(L-1)})$ and
$\widetilde O(t^{-1/(2(L-1))})$, respectively.
These rates hold for every EMA time scale $\tau>0$.
Thus, $\tau$ may affect the hidden constants and the optimization dynamics,
but it affects neither the limiting margin $\widehat\gamma$ nor the corresponding maximum-margin direction $u$.
\end{remark}


\begin{figure*}[t]
\centering
\includegraphics[width=\textwidth]{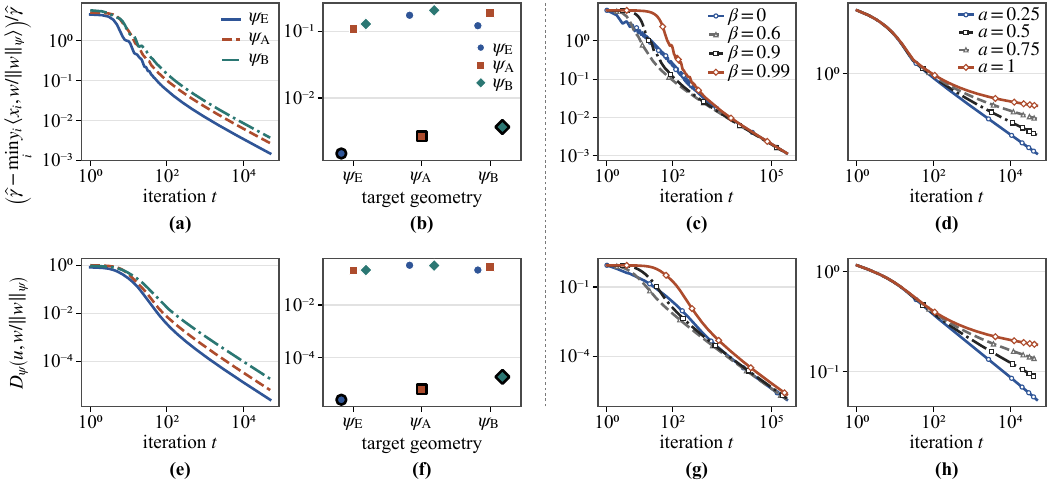}
\caption{Convergence of NMMD to the maximum-margin solution induced by the training mirror geometry.  
The top and bottom rows report the relative margin gap $\bigl(\widehat\gamma-\min_i y_i\langle x_i,w/\psinorm{w}\rangle\bigr)/\widehat\gamma$ and the Bregman directional error $\Dpsi\bigl(u,w/\psinorm{w}\bigr)$, respectively.  
From left to right, the columns examine the mirror potential, training and evaluation geometries, the momentum parameter, and polynomial step size schedules.  
In (a), (b), (e), and (f), $\psi_h(w)=\tfrac12w^\top H_hw$ with $H_{\mathrm E}=I_d$ and $H_h=Q_hDQ_h^\top$ ($h=\mathrm A,\mathrm B$), where the $Q_h$ are independent orthogonal matrices and $D=\operatorname{diag}_{k=1}^d(25^{(k-1)/(d-1)})$, $d=50$.  
Black outlines in the second column indicate the maximum-margin geometry corresponding to each training potential.}
\label{fig:linear-evidence}
\end{figure*}

\begin{figure*}[t]
\centering
\includegraphics[width=\textwidth]{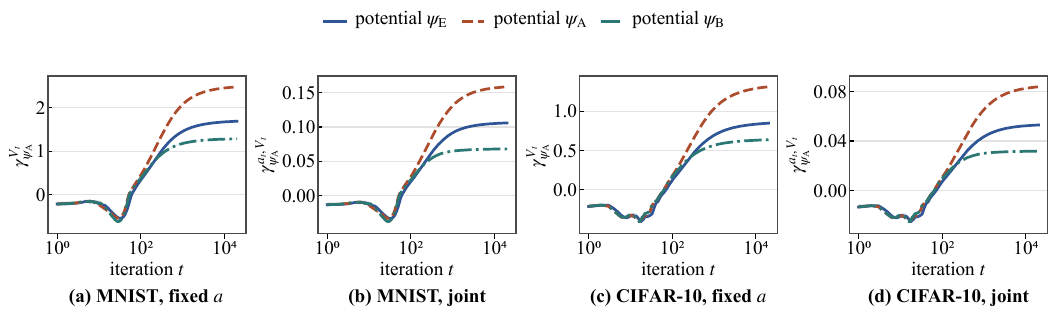}
\caption{Normalized margins of ReLU networks with two layers trained with different mirror potentials.  For fixed output weights $a$, the first layer potential is $\psi_h(V)=\tfrac12\operatorname{tr}(VG_hV^\top)$. 
For joint training, $\psi_h(a,V)=\psi_h(V)+\tfrac12\norm{a}_2^2$. 
Here $G_{\mathrm E}=I_d$ and $G_{\mathrm A},G_{\mathrm B}$ are diagonal with distinct permutations of $30^{-1/2+(k-1)/(d-1)}$ ($1\le k\le d$).  Panels~(a) and~(b) report
$\gamma_{\psi_{\mathrm A}}^{V_t}:=(\min_i y_i f_{V_t}(x_i))/\norm{V_t}_{\psi_{\mathrm A}}$ and
$\gamma_{\psi_{\mathrm A}}^{a_t,V_t}:=(\min_i y_i f_{a_t,V_t}(x_i))/\norm{(a_t,V_t)}_{\psi_{\mathrm A}}^2$,
respectively, on MNIST.  Panels~(c) and~(d) report the corresponding quantities on CIFAR-10.  The mirror potential used by NMMD varies across curves, whereas every reported margin is normalized using the geometry induced by $\psi_{\mathrm A}$.}
\label{fig:neural-geometry-preference}
\end{figure*}

\subsection{Implicit Bias of NMMD}
\label{sec:descent-main}

In this subsection, we establish the implicit bias of the discrete NMMD
algorithm \eqref{eq:momentum-mirror-descent} and derive rates for its
Bregman directional error and maximum-margin gap.  Our main theorem covers
every constant momentum parameter $\beta\in[0,1)$ and therefore includes
NMD as the special case $\beta=0$.  We also connect the maximum-margin
problem defined by the base potential $\Phi$ with the selector induced by
its smoothed counterpart $\psi=\Psi_{\Phi,\eps}$.

We make the following assumption on the stepsizes.
\begin{assumption}\label{ass:poly-stepsize}
The stepsizes $\{\eta_t\}$ satisfy
\begin{equation}\label{eq:poly-stepsize}
        \eta_t=\eta_0(t+t_0)^{-a},
        \qquad
        \eta_0>0,
        \quad t_0\ge1,
        \quad 0<a\le1.
\end{equation}
\end{assumption}

Polynomially decaying stepsizes of the form
\eqref{eq:poly-stepsize} are standard in analyses of convergence and
implicit bias for normalized and adaptive optimization methods
\citep{ZhangZouCao2024,FanSchmidtThrampoulidis2025,LiTangZou2026}.

The following theorem gives the directional and margin convergence rates of
NMMD for every $\beta<1$.
\begin{theorem}\label{thm:descent-fixedbeta}
Assume that \Cref{ass:loss,ass:base-potential,ass:data_separation,ass:data_bound,ass:poly-stepsize} hold.  
Let $\{(w_t,m_t,\theta_t)\}$ be generated by the NMMD iteration \eqref{eq:momentum-mirror-descent}.
Then
\begin{equation}\label{eq:fixed-beta-rate}
        \Dpsi\left(u,\frac{w_t}{\psinorm{w_t}}\right)
        =O\left(\widetilde{\rho}_L(t)\right),
\end{equation}
and
\begin{equation}\label{eq:fixed-beta-margin-rate}
        0\le\widehat\gamma-\min_i y_i\left\langle x_i,\frac{w_t}{\psinorm{w_t}}\right\rangle
        =O\left(\sqrt{\widetilde{\rho}_L(t)}\right),
\end{equation}
where
\begin{equation}\label{eq:descent-rate-scale}
        \widetilde{\rho}_L(s):=
        \begin{cases}
        \dfrac{\log(\e+s)}{(1+s)^{1-a}},
        & L=2,\ 0<a<1,\\[6pt]
        \dfrac{\log\log(\e+s)}{\log(\e+s)},
        & L=2,\ a=1,\\[6pt]
        (1+s)^{-\frac{1-a}{L-1}},
        & L>2,\ 0<a<1,\\[6pt]
        \bigl(\log(\e+s)\bigr)^{-\frac1{L-1}},
        & L>2,\ a=1.
        \end{cases}
\end{equation}
\end{theorem}

\begin{remark}
Theorem~\ref{thm:descent-fixedbeta} shows that, the convergence rates of NMMD $\eqref{eq:momentum-mirror-descent}$ depend jointly on the homogeneity degree $L$ and the stepsize exponent $a$. When $0<a<1$, the rate scale $\widetilde{\rho}_L(t)$ decays polynomially, with exponent $1-a$ for $L=2$, up to a logarithmic factor, and exponent $(1-a)/(L-1)$ for $L>2$. Thus, for fixed $L$, a smaller $a$ yields faster decay in $t$, whereas for fixed $a$, increasing $L$ slows the decay of the bound. At $a=1$, the rates become logarithmic, and the same dependence on $L$ remains.
\end{remark}

We recover normalized mirror descent by
setting $\beta=0$ in \eqref{eq:momentum-mirror-descent}.
\Cref{thm:descent-fixedbeta} therefore yields the following corollary.
\begin{corollary}\label{cor:zero-memory}
Under the assumptions of \Cref{thm:descent-fixedbeta}, the iterates of
NMD satisfy \eqref{eq:fixed-beta-rate} and
\eqref{eq:fixed-beta-margin-rate}.
\end{corollary}

\paragraph{Insights.}
The comparison between \Cref{thm:descent-fixedbeta} and
\Cref{cor:zero-memory} separates the roles of mirror geometry and momentum.
For every $\beta<1$, the normalized weights converge to the same mirror
maximum-margin direction $u$, with Bregman directional error
$O(\widetilde{\rho}_L(t))$ and maximum-margin gap
$O(\sqrt{\widetilde{\rho}_L(t)})$, while \Cref{cor:zero-memory} gives the same
selector and rates without momentum. 
These results show that the mirror potential $\psi$ determines $u$ and hence the implicit bias.  
Momentum does not alter either $u$ or the resulting convergence rates, although it may still affect the optimization trajectory and the constants appearing in the bounds.

\begin{remark}\label{rem:normalization-order-comparison}
Our algorithm \eqref{eq:momentum-mirror-descent} applies EMA momentum after normalizing each gradient.  By
contrast, the normalized momentum methods of
\citet{FanSchmidtThrampoulidis2025}, including Muon, apply EMA momentum to
the gradients before computing the corresponding steepest descent
direction.
Theorem~\ref{thm:postnorm-explicit-rate} studies the latter in our mirror descent
setting: it first forms
$M_t=\beta M_{t-1}+(1-\beta)g_t$ from the gradients and then normalizes
$M_t$ in the mirror dual norm before the mirror update.
The main algorithm \eqref{eq:momentum-mirror-descent} and the variant in
Theorem~\ref{thm:postnorm-explicit-rate} reduce to the same NMD when
$\beta=0$, but need not generate the same trajectory when $\beta>0$.
For the logistic and exponential losses, however,
\Cref{thm:descent-fixedbeta} and Theorem~\ref{thm:postnorm-explicit-rate} show that both select the
same direction $u$.  For $L=2$ and $0<a<1/2$,
\eqref{eq:momentum-mirror-descent} has a provably faster Bregman
convergence rate than the variant in Theorem~\ref{thm:postnorm-explicit-rate}.
\end{remark}

\begin{remark}
We note that
\citet{SunGatmiryAhnAzizan2023} study NMD with the
exponential loss and $\eta_t\asymp t^{-1/2}$.  
Assuming a sufficiently
small initial loss, they obtain the Bregman error bound $O(t^{-(3L-1-L^2)/2+\zeta})$ for any
$\zeta>0$ and $2\le L<(3+\sqrt5)/2$.
In contrast, our result applies to all $L\ge2$ without this initialization condition
and, at $a=1/2$, gives a sharper Bregman rate.
Although their update differs slightly from ours, we can prove that their update matches our rates
within our analytical framework (see Appendix~\ref{app:loss-normalized-md}).
\end{remark}


\paragraph{Proof sketch of \Cref{thm:descent-fixedbeta}.}
We compare $w_t$ with a moving reference point $v_t:=(R_t+\lambda)u$ on the maximum-margin ray, where $\psinorm{w_t}\to\infty$ and $R_t:=\max_{0\le s\le t}\psinorm{w_s}$.
By the exponential tail and convexity of $\Loss$, a constant $\lambda\ge 0$ ensures $\Loss(v_t)\le\Loss(w_t)$ and hence $\ip{b_t}{v_t-w_t}\le 0$ for $b_t:=b(w_t)$ and all $t\ge T_0$.

To handle the dependence of $m_t$ on past normalized gradients, we rewrite the EMA update as $m_t=b_t-\lambda_\beta(m_t-m_{t-1})$ with $\lambda_\beta:=\beta/(1-\beta)$.
For all $t\ge T_0$, splitting the divergence increment at $\Dpsi(v_t,w_{t+1})$ and applying the mirror update together with $\ip{b_t}{v_t-w_t}\le 0$ yields the Bregman inequality
\begin{align}
&\quad\Dpsi(v_{t+1},w_{t+1})-\Dpsi(v_t,w_t) \nonumber\\
&\le \psi(v_{t+1})-\psi(v_t)
    -\ip{\theta_{t+1}}{v_{t+1}-v_t} \nonumber\\
&\quad + D_t - \lambda_\beta\eta_t\ip{m_t-m_{t-1}}{v_t-w_t},
\label{eq:bregman-step}
\end{align}
where $D_t:=\Dpsi(w_t,w_{t+1})$.
Summing \eqref{eq:bregman-step} over $t<T$ incurs at most an $O(1)$ term from the initial $T_0$ steps.
Moreover, the dual Hessian bound for $\psi^*$ and summation by parts ensure that $\sum_{t<T} D_t$ and the momentum sum are both of lower order.

To control the remaining inner product in \eqref{eq:bregman-step}, we substitute the same expression for $m_t$ into the dual update and bound $\ip{\theta_t}{u}$ from below in terms of $\psinorm{w_t}$.
Since $v_{t+1}-v_t=(R_{t+1}-R_t)u$ is nonzero only when $\psinorm{w_{t+1}}=R_{t+1}$, summing over $t<T$ gives
\[
\sum_{t<T}\ip{\theta_{t+1}}{v_{t+1}-v_t}
\ge R_T^L - O\left(R_T^L\widetilde{\rho}_L(T)\right).
\]
This estimate cancels the leading $R_T^L$ term of $\psi(v_T)=(R_T+\lambda)^L$ in the summed Bregman inequality, leaving $\Dpsi(v_T,w_T)=O(R_T^L\widetilde{\rho}_L(T))$.
Dividing by $R_T^L$ and using the homogeneity of $\Dpsi$, we obtain
\[
\Dpsi\left(\left(1+\frac{\lambda}{R_T}\right)u,\, \frac{w_T}{R_T}\right)
= O\left(\widetilde{\rho}_L(T)\right).
\]
Finally, since $\lambda/R_T=O(\widetilde{\rho}_L(T))$ and $\widetilde{\rho}_L(T)\to 0$, we have $\Dpsi(u,w_T/R_T)=O(\widetilde{\rho}_L(T))$, which implies $w_T/R_T\to u$ and $\psinorm{w_T}/R_T\to 1$.
Local strong convexity and smoothness of $\psi$ near $u$ then transfer this rate to $w_T/\psinorm{w_T}$, establishing \eqref{eq:fixed-beta-rate} and the margin bound \eqref{eq:fixed-beta-margin-rate}.
Appendix~\ref{app:mirror-descent-implicit-bias} contains the complete proof.

\paragraph{Transfer to the original geometry $\Phi$.}
The results above are exact for the smoothed mirror potential $\psi$.  
The following corollary gives the corresponding maximum-margin guarantee
w.r.t.\ $\norm{\cdot}_{\Phi}$, with an additional $O(\eps)$ error
due to smoothness.

\begin{corollary}\label{cor:smoothed-to-unsmoothed-transfer}
Under the setting of \Cref{thm:descent-fixedbeta}, the NMMD iteration \eqref{eq:momentum-mirror-descent} satisfies the following $\Phi$-maximum-margin gap bound:
\begin{equation}\label{eq:transfer-margin-gap}
        0\le
        \gamma_0-\min_i\left\langle a_i,\frac{w_T}{\psinorm{w_T}}\right\rangle
        \le
        O_\eps\left(\sqrt{\widetilde{\rho}_L(T)}\right)+O(\eps),
\end{equation}
where $\gamma_0$ denotes the maximum margin w.r.t. the norm $\norm{\cdot}_{\Phi}$, i.e.,
$$
        \gamma_0:=\max_{v:\norm{v}_{\Phi}\le1}\min_i\ip{a_i}{v}.
$$
\end{corollary}

Appendix~\ref{app:smoothed-to-unsmoothed-transfer-proof} contains the proof.

Together, \Cref{thm:descent-fixedbeta} and
\Cref{cor:smoothed-to-unsmoothed-transfer} show that, for each
$\eps>0$, NMMD converges to the selector induced by $\psi$, whose
maximum-margin gap w.r.t.\ $\norm{\cdot}_{\Phi}$ is $O(\eps)$.
Consequently, as $\eps\downarrow0$, the margins of these selectors
converge to the maximum margin w.r.t.\ $\norm{\cdot}_{\Phi}$.  If the
maximum-margin direction w.r.t.\ $\norm{\cdot}_{\Phi}$ is unique,
compactness and continuity further imply that the selectors themselves
converge to it.  These conclusions justify our use of the smoothed
potential $\psi$ as a technical surrogate for $\Phi$.

\section{Experiments}
\label{sec:experiments}

We first validate the predictions of our linear theory and then examine the dependence of normalized margins in ReLU networks with two layers on the mirror geometry used for training.  
Further experimental details and additional results are provided in Appendix~\ref{app:additional-experiments}.

\paragraph{Maximum-margin selection in the linear model.}
We generate separable Gaussian data and independently solve the maximum-margin problem associated with each mirror potential using CVXPY.  
Figure~\ref{fig:linear-evidence}(a) and (e) show polynomial convergence of the relative margin gap and Bregman directional error.  
In Figure~\ref{fig:linear-evidence}(b) and (f), respectively, the final relative margin gap and Bregman directional error are smallest when the training and target geometries coincide.  
These observations support the geometry-induced selector in \Cref{thm:descent-fixedbeta}.  
Figure~\ref{fig:linear-evidence}(c) and (g) show that the momentum parameter affects the transient dynamics without changing the selected maximum-margin direction, whereas Figure~\ref{fig:linear-evidence}(d) and (h) show that a smaller stepsize exponent $a$ yields faster decay in iteration, consistent with our theoretical analysis of NMMD.

\paragraph{Dependence on mirror geometry in ReLU networks with two layers.}
We construct binary classification tasks using digits $4$ and $7$ from MNIST \citep{LeCunEtAl1998MNIST}, and the airplane and automobile classes from CIFAR-10 \citep{Krizhevsky2009CIFAR}.  In both datasets, the two classes are assigned labels $-1$ and $+1$, respectively, and $500$ training examples are sampled from each class without replacement.  Figure~\ref{fig:neural-geometry-preference}(a) and (c) report training only the first layer with fixed output weights on MNIST and CIFAR-10, respectively; panels~(b) and (d) report joint training of both layers.  
All panels use the $\psi_{\mathrm A}$ geometry for margin normalization, so differences between the curves reflect the geometry used by NMMD rather than the evaluation metric.
At the final iteration, the normalized margin is consistently largest for $\psi_{\mathrm A}$, intermediate for $\psi_{\mathrm E}$, and smallest for $\psi_{\mathrm B}$. 
This ordering is consistent across datasets and training regimes, suggesting that the role of mirror geometry predicted by our theory may extend to nonlinear models.

\section{Conclusion and Limitations}
\label{sec:conclusion}

We characterized the implicit bias of NMMF and NMMD for separable linear classification.  
For an absolutely $L$-homogeneous mirror potential, the selected maximum-margin direction is invariant across all EMA time scales $\tau>0$ for NMMF and all momentum parameters $\beta\in[0,1)$ for NMMD, and both the Bregman directional error and maximum-margin gap converge to zero.  Thus, changing $\tau$ or $\beta$ may affect the optimization trajectory, but not the limiting maximum-margin direction determined by the mirror potential.

\paragraph{Limitations.}
Our theory characterizes solution selection for optimization with full batches in separable binary linear classification.  
Future work could extend our theoretical framework to minibatch training and multiclass classification settings. 
It also remains an open question how momentum shapes implicit bias beyond linear models. 
Finally, generalizing our analysis to nonseparable data poses nontrivial challenges that we leave for future investigation.

\section*{Acknowledgments}
We thank the anonymous reviewers for their constructive comments and suggestions. 
In addition, this work was supported by the National Natural Science Foundation of China under Grant No.~12671672.

\bibliography{references}

\onecolumn
\raggedbottom
\pagestyle{plain}
\appendix
\let\addcontentsline\arxivAddContentsLine
\addtocontents{toc}{\protect\setcounter{tocdepth}{2}}
\begingroup
\renewcommand{\contentsname}{Appendix}
\tableofcontents
\endgroup
\clearpage

\numberwithin{equation}{section}
\numberwithin{figure}{section}
\numberwithin{table}{section}

\section{Additional Experimental Details and Results}
\label{app:additional-experiments}

\subsection{Experimental setup}
\label{app:experimental-setup}

\subsubsection{Linear classification}
\label{app:linear-experimental-setup}

\paragraph{Data and geometry.}
Following \citet{ZhangZouCao2024}, we draw independent inputs
$x_i\sim\mathcal N(0,I_d)$ and assign independent uniform labels
$y_i\in\{-1,1\}$. The signed data matrix $A$ has rows $a_i^\top$ with
$a_i=y_i x_i$. For $n\le d$, $A$ has full row rank almost surely, so
$Aw=\mathbf 1$ has a solution and the data are linearly separable.
For the ellipsoidal geometries, we construct $H=QDQ^\top$ with
$D_{kk}=\lambda_{\max}^{(k-1)/(d-1)}$ for $k=1,\ldots,d$, where
$\lambda_{\max}$ is the largest eigenvalue of $H$ and $Q$ is the
orthogonal factor in the QR decomposition of a $d\times d$ standard
Gaussian matrix. The corresponding potential and norm are
$$
 \psi_{H,L}(w)=\frac{1}{L}(w^\top Hw)^{L/2},
 \qquad
 \norm{w}_{\psi_{H,L}}=L^{-1/L}\sqrt{w^\top Hw},
 \qquad H\succ0.
$$
For each $H$, we solve $\min_{Aw\ge\mathbf 1}w^\top Hw/2$ with CVXPY and
normalize the solution in the corresponding norm. This gives the
maximum-margin direction used to compute both errors in
Figure~\ref{fig:linear-evidence}.

\paragraph{Figure~\ref{fig:linear-evidence} configurations.}
The runs use $n=d=50$, full batches, and
stepsizes $\eta_t=\eta_0(t_0/(t+t_0))^a$.
For geometry selection (a,b,e,f), we use the three quadratic potentials
defined in the figure caption, exponential loss, $\beta=0.9$,
$T=50{,}000$, and $(\eta_0,t_0,a)=(1.5,10,1/2)$.
Panels (a,e) evaluate each trajectory in its training geometry.
Panels (b,f) evaluate each endpoint in all three geometries.

For the momentum comparison (c,g), we use $L=2$ and $\lambda_{\max}=25$. We use logistic loss, $T=300{,}000$, and
the same stepsize schedule as in the geometry comparison. The four runs
shown use the same dataset, with $\beta\in\{0,0.6,0.9,0.99\}$.

For the stepsize comparison (d,h), we use $L=4$ and $\lambda_{\max}=10$. 
We use exponential loss, $\beta=0.9$,
$T=50{,}000$, and $(\eta_0,t_0)=(0.15,100)$, and vary
$a\in\{0.25,0.5,0.75,1\}$.

\subsubsection{Networks with two layers}

\paragraph{Data and model.}
We use the MNIST and CIFAR-10 subsets in \Cref{sec:experiments}. Let
$z_i\in\R^d$ be the flattened training image divided by $255$, with
$d=784$ for MNIST and $d=3072$ for CIFAR-10. The model input is
$$
 x_i=\frac{z_i-\mu}{s},
 \qquad
 s=\operatorname{median}_{j\in[n]}\frac{\norm{z_j-\mu}_2}{\sqrt d},
$$
where $\mu$ is the sample mean of the training vectors $z_i$.
We use the ReLU network
$f_{a,V}(x)=m^{-1/2}\sum_{r=1}^m a_r\sigema(v_r^\top x)$ with
$m=128$ and $V=(v_1,\ldots,v_m)^\top$. The entries of $V$ are initialized
independently from $\mathcal N(0,1/d)$, and $a$ is initialized with a
random permutation of equal numbers of $+1$ and $-1$. We keep $a$ fixed
when training only $V$ and update both $a$ and $V$ in joint training.

\paragraph{Training and evaluation.}
We use the potentials in Figure~\ref{fig:neural-geometry-preference} and
full-batch NMMD \eqref{eq:momentum-mirror-descent} with logistic loss,
$\beta=0.9$, $T=20{,}000$, and
$\eta_t=0.1(100/(t+100))^{1/2}$. For each of five initialization seeds,
all training geometries start from the same parameters. We evaluate the
normalized margins on the sampled training set in the common geometry
$\psi_{\mathrm A}$ as defined in the figure caption. Curves and shaded
bands show the pointwise median and interquartile range across seeds.

\subsection{Additional results}
\label{app:additional-linear-evidence}

\paragraph{Robustness across momentum parameter values.}
We repeat the momentum comparison from \Cref{app:experimental-setup}
on six additional datasets, testing $\beta\in\{0,0.3,0.6,0.9,0.97,0.99\}$
on each. In \Cref{tab:app-momentum-audit}, the median relative margin gaps
range from $1.08\times10^{-3}$ to $1.10\times10^{-3}$, and the median
Bregman errors remain of order $10^{-6}$ across the grid.

\begin{table}[!htbp]
\centering
\small
\caption{Endpoint errors across momentum parameters at $T=300{,}000$.
For each $\beta$, we report the median and maximum over the same six data
draws. All runs use logistic loss and a quadratic ellipsoidal potential.}
\label{tab:app-momentum-audit}
\begin{tabular}{@{}crrrr@{}}
\toprule
$\beta$
& \multicolumn{2}{c}{Relative margin gap}
& \multicolumn{2}{c}{Bregman divergence}\\
\cmidrule(lr){2-3}\cmidrule(l){4-5}
& Median & Maximum & Median & Maximum\\
\midrule
$0$
& $1.09{\times}10^{-3}$ & $1.82{\times}10^{-3}$
& $2.05{\times}10^{-6}$ & $3.88{\times}10^{-6}$\\
$0.3$
& $1.08{\times}10^{-3}$ & $1.80{\times}10^{-3}$
& $2.04{\times}10^{-6}$ & $3.89{\times}10^{-6}$\\
$0.6$
& $1.08{\times}10^{-3}$ & $1.79{\times}10^{-3}$
& $2.11{\times}10^{-6}$ & $3.93{\times}10^{-6}$\\
$0.9$
& $1.08{\times}10^{-3}$ & $1.79{\times}10^{-3}$
& $2.47{\times}10^{-6}$ & $4.18{\times}10^{-6}$\\
$0.97$
& $1.09{\times}10^{-3}$ & $1.80{\times}10^{-3}$
& $3.07{\times}10^{-6}$ & $4.64{\times}10^{-6}$\\
$0.99$
& $1.10{\times}10^{-3}$ & $1.82{\times}10^{-3}$
& $4.00{\times}10^{-6}$ & $5.38{\times}10^{-6}$\\
\bottomrule
\end{tabular}

\end{table}

\FloatBarrier

\paragraph{Robustness across sample sizes and dimensions.}
We repeat the geometry and stepsize comparisons of
\Cref{fig:linear-evidence} for
$(n,d)\in\{(25,50),(50,50),(50,100),(100,100)\}$.
For each size, we use ten independent data draws, paired across training
configurations. Both comparisons use full batches, exponential loss,
$\beta=0.9$, and $T=50{,}000$.
For the geometry comparison in \Cref{tab:app-sample-size-geometry},
we use one Euclidean and two ellipsoidal quadratic potentials.
The two ellipsoids use $\lambda_{\max}=25$ and
separate rotations. The stepsize is $\eta_t=1.5(10/(t+10))^{1/2}$.
For the stepsize comparison in \Cref{tab:app-sample-size-stepsize}, we choose $L=4$ and $\lambda_{\max}=10$,
and use $\eta_t=0.15(100/(t+100))^a$ with
$a\in\{0.25,0.5,0.75,1\}$.

\Cref{tab:app-sample-size-geometry} shows that training in the
evaluation geometry yields the smallest median Bregman directional
error in each row. In \Cref{tab:app-sample-size-stepsize}, both the
median relative margin gap and the median Bregman directional error
increase with the stepsize exponent $a$ for each $(n,d)$.

\begin{table}[!htbp]
\centering
\small
\caption{Bregman directional error at $T=50{,}000$.
For each data draw, we train with the column potential $\psi_h(w)$
and evaluate the final iterate under the row potential $\psi_g(w)$,
using its maximum-margin direction as the reference. Entries report
the median [first quartile, third quartile] over ten paired data draws.
The lowest median in each row is in bold.}
\label{tab:app-sample-size-geometry}
\begin{tabular}{@{}ccccc@{}}
\toprule
 & & \multicolumn{3}{c}{Training geometry}\\
\cmidrule(lr){3-5}
Evaluation geometry & $(n,d)$ & $\psi_{\mathrm E}$ & $\psi_{\mathrm A}$ & $\psi_{\mathrm B}$ \\
\midrule
\multirow{4}{*}{$\psi_{\mathrm E}$} & $(25,50)$ & $(\bm{1.09}\,[0.82,1.36])\times 10^{-6}$ & $0.344\,[0.317,0.416]$ & $0.317\,[0.256,0.382]$ \\
& $(50,50)$ & $(\bm{3.47}\,[3.07,3.63])\times 10^{-6}$ & $0.178\,[0.126,0.215]$ & $0.206\,[0.185,0.245]$ \\
& $(50,100)$ & $(\bm{0.81}\,[0.79,0.94])\times 10^{-6}$ & $0.344\,[0.301,0.358]$ & $0.349\,[0.337,0.383]$ \\
& $(100,100)$ & $(\bm{3.66}\,[3.00,3.75])\times 10^{-6}$ & $0.188\,[0.180,0.204]$ & $0.167\,[0.139,0.205]$ \\
\addlinespace
\multirow{4}{*}{$\psi_{\mathrm A}$} & $(25,50)$ & $0.379\,[0.366,0.441]$ & $(\bm{3.43}\,[2.55,4.32])\times 10^{-6}$ & $0.694\,[0.583,0.743]$ \\
& $(50,50)$ & $0.209\,[0.154,0.217]$ & $(\bm{14.49}\,[12.69,18.18])\times 10^{-6}$ & $0.414\,[0.355,0.467]$ \\
& $(50,100)$ & $0.383\,[0.370,0.414]$ & $(\bm{2.78}\,[2.20,3.38])\times 10^{-6}$ & $0.685\,[0.649,0.740]$ \\
& $(100,100)$ & $0.212\,[0.188,0.238]$ & $(\bm{14.09}\,[13.12,16.26])\times 10^{-6}$ & $0.400\,[0.375,0.423]$ \\
\addlinespace
\multirow{4}{*}{$\psi_{\mathrm B}$} & $(25,50)$ & $0.381\,[0.339,0.415]$ & $0.655\,[0.580,0.765]$ & $(\bm{4.17}\,[3.92,4.58])\times 10^{-6}$ \\
& $(50,50)$ & $0.220\,[0.152,0.255]$ & $0.329\,[0.256,0.429]$ & $(\bm{14.40}\,[13.51,17.34])\times 10^{-6}$ \\
& $(50,100)$ & $0.410\,[0.381,0.431]$ & $0.756\,[0.686,0.794]$ & $(\bm{3.46}\,[2.82,3.89])\times 10^{-6}$ \\
& $(100,100)$ & $0.214\,[0.176,0.228]$ & $0.404\,[0.342,0.455]$ & $(\bm{13.83}\,[11.01,16.50])\times 10^{-6}$ \\
\bottomrule
\end{tabular}
\end{table}

\begin{table}[!htbp]
\centering
\small
\caption{Stepsize comparison at $T=50{,}000$. Entries are medians [first quartile, third quartile] over ten paired data draws.}
\label{tab:app-sample-size-stepsize}
\begin{tabular}{@{}ccccc@{}}
\toprule
$(n,d)$ & $a=0.25$ & $a=0.5$ & $a=0.75$ & $a=1$ \\
\midrule
\multicolumn{5}{@{}l}{Relative margin gap}\\
$(25,50)$ & $0.091\,[0.065,0.122]$ & $0.134\,[0.094,0.179]$ & $0.189\,[0.132,0.251]$ & $0.249\,[0.170,0.330]$ \\
$(50,50)$ & $0.282\,[0.242,0.347]$ & $0.408\,[0.360,0.527]$ & $0.560\,[0.504,0.764]$ & $0.732\,[0.652,1.043]$ \\
$(50,100)$ & $0.105\,[0.081,0.108]$ & $0.155\,[0.119,0.157]$ & $0.217\,[0.171,0.221]$ & $0.287\,[0.229,0.294]$ \\
$(100,100)$ & $0.291\,[0.258,0.324]$ & $0.429\,[0.379,0.477]$ & $0.611\,[0.529,0.663]$ & $0.814\,[0.704,0.869]$ \\
\midrule
\multicolumn{5}{@{}l}{Bregman directional error}\\
$(25,50)$ & $0.019\,[0.015,0.026]$ & $0.035\,[0.029,0.047]$ & $0.059\,[0.050,0.077]$ & $0.088\,[0.075,0.114]$ \\
$(50,50)$ & $0.060\,[0.048,0.074]$ & $0.106\,[0.086,0.129]$ & $0.169\,[0.139,0.196]$ & $0.247\,[0.200,0.276]$ \\
$(50,100)$ & $0.014\,[0.013,0.022]$ & $0.028\,[0.024,0.041]$ & $0.049\,[0.042,0.070]$ & $0.076\,[0.064,0.103]$ \\
$(100,100)$ & $0.062\,[0.057,0.071]$ & $0.107\,[0.100,0.125]$ & $0.170\,[0.159,0.197]$ & $0.243\,[0.224,0.275]$ \\
\bottomrule
\end{tabular}
\end{table}

\paragraph{Robustness across homogeneity degrees and losses.}
We compare the relative margin gap for $L\in\{3,4,5,6\}$
under exponential and logistic losses. All configurations use the same
ten data draws with $n=d=50$ and the same ellipsoidal matrix $H$ with
$\lambda_{\max}=10$. We run full-batch NMMD for $T=10^6$ iterations
with $\beta=0.9$, and
$\eta_t=1.5(10/(t+10))^{1/2}$. For each $L$, we normalize the gap by
the maximum margin for $\psi_{H,L}$.

\begin{figure}[!t]
\centering
\includegraphics[width=\linewidth]{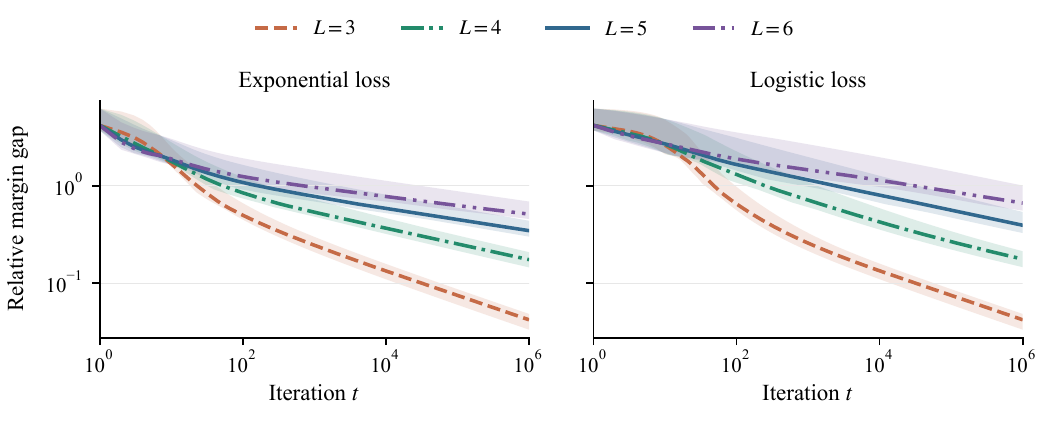}
\caption{Relative margin gaps for $L\in\{3,4,5,6\}$ under exponential
loss (left) and logistic loss (right), with $n=d=50$. Each gap is normalized
by the maximum margin for $\psi_{H,L}$. Curves show pointwise medians
and shaded bands show the interquartile range over ten paired
data draws.}
\label{fig:app-homogeneity-robustness-curves}
\end{figure}

\Cref{tab:app-homogeneity-margin-gap} shows that the median relative
margin gap at $T$ increases with $L$ under both losses.
\Cref{fig:app-homogeneity-robustness-curves} shows that the relative
margin gap decays more slowly as $L$ increases under both losses.

\begin{table}[!t]
\centering
\small
\caption{Relative margin gaps at $T=10^6$ for different homogeneity
degrees $L$. Entries report the median [first quartile, third quartile]
over ten paired data draws.}
\label{tab:app-homogeneity-margin-gap}
\begin{tabular}{@{}ccc@{}}
\toprule
$L$ & Exponential loss & Logistic loss \\
\midrule
$3$ & $0.0420\,[0.0333,0.0482]$ & $0.0420\,[0.0333,0.0482]$ \\
$4$ & $0.1742\,[0.1450,0.2081]$ & $0.1763\,[0.1458,0.2128]$ \\
$5$ & $0.3458\,[0.3004,0.4370]$ & $0.3929\,[0.3271,0.5381]$ \\
$6$ & $0.5113\,[0.4554,0.6887]$ & $0.6647\,[0.5552,1.0058]$ \\
\bottomrule
\end{tabular}
\end{table}

\FloatBarrier

\section{Preliminaries on Loss and Mirror Geometry}
\label{app:mirror-geometry}
In this section, we collect the loss, mirror potential, and Bregman divergence facts that are used in the main proofs.  
The results are deterministic and independent of the particular optimization dynamics considered subsequently.
\subsection{Gradient alignment and maximum-margin ray comparison}
\label{app:data-signal-facts}
In this subsection, we provide the basic properties of the loss under the assumptions we have made.  
We begin by showing that the normalized gradient signal is well defined and maintains a uniformly negative inner product with the maximum-margin direction.
\begin{appendixlemma}\label{lem:flow-signal}
Under \Cref{ass:loss,ass:data_separation}, the normalized gradient signal
$$
        b(w)=\frac{\nabla\Loss(w)}{\dualnorm{\nabla\Loss(w)}}
$$
is well defined and continuous on $\R^d$, and
$$
        \dualnorm{b(w)}=1
        \qquad\text{for all }w\in\R^d.
$$
If, in addition, \Cref{ass:data_bound} holds, then
\begin{equation}\label{eq:b-norm-align}
        \ip{b(w)}{u}\le -\frac{\widehat\gamma}{C_X}=:-c_{\widehat\gamma}<0
        \qquad\text{for all }w\in\R^d.
\end{equation}
\end{appendixlemma}

\begin{proof}
Let
$$
        g(w):=-\nabla\Loss(w)
        =\frac1n\sum_{i=1}^n
        \bigl(-\ell'(\ip{a_i}{w})\bigr)a_i
        =\sum_{i=1}^n \alpha_i a_i,
        \qquad
        \alpha_i:=\frac1n\bigl(-\ell'(\ip{a_i}{w})\bigr)>0.
$$
Since $\ip{a_i}{u}\ge\widehat\gamma$ for all $i\in[n]$, we have
$$
        \ip{g(w)}{u}
        =\sum_i\alpha_i\ip{a_i}{u}
        \ge \widehat\gamma\sum_i\alpha_i>0.
$$
Thus $g(w)\ne0$, so $b(w)=-g(w)/\dualnorm{g(w)}$ is well-defined and $\dualnorm{b(w)}=1$.  
Continuity of $b$ follows from the continuity of $\nabla\Loss$ and the dual norm $\dualnorm{\cdot}$, and $\nabla\Loss\neq0$.

If \Cref{ass:data_bound} also holds, then
$$
        \dualnorm{g(w)}
        \le \sum_i\alpha_i\dualnorm{a_i}
        \le C_X\sum_i\alpha_i.
$$
Therefore, we have
$$
        \ip{b(w)}{u}
        =-\frac{\ip{g(w)}{u}}{\dualnorm{g(w)}}
        \le -\frac{\widehat\gamma}{C_X}.
$$
\end{proof}

The next lemma shows that the loss on the ray generated by the maximum-margin direction $u$ is no greater than the loss at $w$, and derives the corresponding gradient inequality.
It provides a quantitative counterpart with a uniform additive offset to Lemma~14 and Corollary~15 of \cite{SunGatmiryAhnAzizan2023}. 
This uniform additive form allows us to construct the moving comparison points used in the subsequent theoretical analysis.

\begin{appendixlemma}\label{lem:ray-comparison}
Assume that \Cref{ass:loss,ass:base-potential,ass:data_separation} hold.  
There exist constants $0\le\lambda<\infty$ and $r_0<\infty$ such that, if $\psinorm{w}\ge r_0$ and $c\ge\psinorm{w}+\lambda$, we have
\begin{equation}\label{eq:flow-ray}
        \Loss(cu)\le\Loss(w),
        \qquad
        \ip{b(w)}{cu-w}\le0.
\end{equation}
\end{appendixlemma}

\begin{proof}
Let $r=\psinorm{w}$ and $z=w/r$ when $r>0$.  
Since $\psinorm{z}=1$, by the definition of the maximum margin, we have
$$
\min_i\ip{a_i}{z}\le\widehat\gamma.
$$
Without loss of generality, we choose $i=1$ such that $\ip{a_{1}}{z}\le\widehat\gamma$.
Since $\ell >0$ is decreasing, we have
$$
        \Loss(w)
        \ge \frac1n\ell\bigl(r\ip{a_{1}}{z}\bigr)
        \ge \frac1n\ell(\widehat\gamma r).
$$
Choose $r_0\geq\max\{0,\frac{z_0}{\widehat\gamma}\}$ so that $\widehat\gamma r\ge z_0$ for $r\ge r_0$.  
Then by \Cref{ass:loss} we have
\begin{equation}\label{eq:ray-lower-loss}
        \Loss(w)\ge \frac{c_1^-}{n}e^{-\mu\widehat\gamma r},
        \qquad r\ge r_0.
\end{equation}
Since $c\ge r+\lambda$, we have $c\ip{a_i}{u}\ge c\widehat\gamma\ge z_0$ for all $i\in[n]$, which implies
\begin{equation}\label{eq:ray-upper-loss}
        \Loss(cu)
        = \frac1n\sum_{i=1}^n \ell(\ip{a_{i}}{cu})
        \le \frac1n\sum_{i=1}^n \ell(c\widehat{\gamma})
        \le c_1^+e^{-\mu\widehat\gamma c}.
\end{equation}
Choose
$$
        \lambda
        \ge
        \max\left\{
        0,\frac{1}{\mu\widehat\gamma}
        \log\left(\frac{nc_1^+}{c_1^-}\right)
        \right\},
$$
so that
$$
        c_1^+e^{-\mu\widehat\gamma(r+\lambda)}
        \le \frac{c_1^-}{n}e^{-\mu\widehat\gamma r}
        \qquad\text{for all }r\ge0.
$$
Combining \eqref{eq:ray-lower-loss} and \eqref{eq:ray-upper-loss} gives $\Loss(cu)\le\Loss(w)$ whenever $r\ge r_0$ and $c\ge r+\lambda$.

Finally, by convexity of $\Loss$, we have
$$
        \Loss(cu)\ge \Loss(w)+\ip{\nabla\Loss(w)}{cu-w}.
$$
Since $\Loss(cu)\le\Loss(w)$, it follows that
$$
        \ip{\nabla\Loss(w)}{cu-w}\le0.
$$
Dividing by $\dualnorm{\nabla\Loss(w)}$ gives the desired inequality:
$$
        \ip{b(w)}{cu-w}\le0.
$$
\end{proof}

\subsection{Properties of the mirror potential} 
\label{app:potential-properties}
In this subsection, we summarize the properties of the mirror potential.
Recall that the smoothed mirror potential $\psi$ is defined as
$$
        \psi(w)=\Psi_{\Phi,\eps}(w)
        =\frac1L\left((L\Phi(w))^{2/L}+\eps\norm{w}_2^2\right)^{L/2}.
$$
We first show that the auxiliary function $A_\eps$ is positive definite, absolutely 2-homogeneous, and strongly convex.  
This is a key step in establishing the properties of $\psi$.
\begin{appendixlemma}\label{lem:app-smoothing-auxiliary}
Assume that \Cref{ass:base-potential} holds.  Define
$$
        \rho_\Phi(w):=(L\Phi(w))^{1/L},\qquad
        G_\Phi(w):=\rho_\Phi(w)^2.
$$
Then $G_\Phi$ is convex, absolutely 2-homogeneous, and belongs to $C^2(\R^d\setminus\{0\})$.  
Consequently,
$$
        A_\eps(w):=G_\Phi(w)+\eps\norm{w}_2^2
        =(L\Phi(w))^{2/L}+\eps\norm{w}_2^2
$$
is positive definite, absolutely 2-homogeneous, $2\eps$-strongly convex, and belongs to $C^2(\R^d\setminus\{0\})$.
\end{appendixlemma}

\begin{proof}
Let
$$
        K_\Phi:=\{w\in\R^d:L\Phi(w)\le1\}.
$$
The set $K_\Phi$ is convex by the convexity of $\Phi$.
The Minkowski functional of $K_\Phi$ is
$$
        \gamma_{K_\Phi}(w)
        :=\inf\{r>0:w\in rK_\Phi\}
        =\inf\{r>0:L\Phi(w/r)\le1\}.
$$
By the absolute $L$-homogeneity of $\Phi$, for every $r>0$, we have $L\Phi(w/r)=r^{-L}L\Phi(w)$,
and hence
$$
        \gamma_{K_\Phi}(w)=(L\Phi(w))^{1/L}=\rho_\Phi(w).
$$
Since the Minkowski functional of a convex set containing the origin is convex, it follows that $\rho_\Phi$ is convex.  
We know that $\rho_\Phi\ge0$ and $s\mapsto s^2$ is convex and nondecreasing on $[0,\infty)$, which implies that $G_\Phi=\rho_\Phi^2$ is convex.  
The absolute 2-homogeneity follows directly from the absolute $L$-homogeneity of $\Phi$:
$$
        G_\Phi(cw)=(c^L L\Phi(w))^{2/L}=c^2G_\Phi(w),\qquad c\in\R.
$$
Finally, since $\Phi\in C^2(\R^d\setminus\{0\})$ and $s\mapsto (Ls)^{2/L}$ is $C^2$ on $(0,\infty)$, it follows that
$$
        G_\Phi\in C^2(\R^d\setminus\{0\}).
$$
It is straightforward to verify that $\eps\norm{w}_2^2$ is $2\eps$-strongly convex and is absolutely 2-homogeneous.  
Hence $A_\eps=G_\Phi+\eps\norm{\cdot}_2^2$ has the stated properties.
\end{proof}

In the following lemma, we summarize the key properties of the smoothed mirror potential $\psi$.
\begin{appendixlemma}\label{lem:app-smoothed-potential-properties}
Assume that \Cref{ass:base-potential} holds. 
Then the following properties of the smoothed mirror potential $\psi$ hold:
\begin{enumerate}[label=(\roman*)]
\item The potential $\psi$ is absolutely $L$-homogeneous:
\begin{equation}\label{eq:app-psi-homogeneous}
        \psi(cw)=|c|^L\psi(w),
        \qquad c\in\R.
\end{equation}
\item $\psi\in C^1(\R^d)\cap C^2(\R^d\setminus\{0\})$ is strictly convex and positive definite.
\item $\psinorm{w}:=\inf\{r>0:\psi(w/r)\le1\}=\psi(w)^{1/L}$ is a norm.
\item The potential $\psi$ is supercoercive in the sense that
\begin{equation}\label{eq:app-psi-supercoercive}
        \frac{\psi(w)}{\norm{w}_2}\longrightarrow\infty
        \qquad\text{as }\norm{w}_2\to\infty.
\end{equation}
\end{enumerate}
\end{appendixlemma}

\begin{proof}
Let $q(s):=L^{-1}s^{L/2}$.  
Then $\psi=q\circ A_\eps$.  
By \Cref{lem:app-smoothing-auxiliary}, $A_\eps$ is positive definite, absolutely 2-homogeneous, $2\eps$-strongly convex , and belongs to $C^2(\mathbb{R}^d\setminus\{0\})$.  
Since $L/2\ge1$, the function $q$ is strictly increasing and convex on $[0,\infty)$, and $C^2$ on $(0,\infty)$. 
We next verify each of the properties in turn.
\begin{enumerate}[label=(\roman*)]
\item 
The absolute homogeneity of $\psi$ follows from the absolute 2-homogeneity of $A_\eps$:
$$
        \psi(cw)
        =\frac1L A_\eps(cw)^{L/2}
        =\frac1L \bigl(c^2A_\eps(w)\bigr)^{L/2}
        =|c|^L\psi(w),
        \qquad c\in\R.
$$

\item
Since $\psi=q\circ A_\eps$, the positive definiteness of $A_\eps$ immediately gives
$$
        \psi(w)>0\quad (w\ne0),\qquad \psi(0)=0.
$$
From the strict convexity of $A_\eps$, for any $w,v\in\R^d$ and $0<t<1$, we have
$$
        A_\eps(tw+(1-t)v)
        <
        tA_\eps(w)+(1-t)A_\eps(v).
$$
Applying $q$ to both sides gives
$$
\begin{aligned}
        \psi(tw+(1-t)v)
        &<
        q(tA_\eps(w)+(1-t)A_\eps(v))\\
        &\le
        tq(A_\eps(w))+(1-t)q(A_\eps(v))\\
        &=t\psi(w)+(1-t)\psi(v),
\end{aligned}
$$
where the strict inequality follows from the strict monotonicity of $q$ and the second inequality follows from the convexity of $q$.
Thus $\psi$ is strictly convex.

Note that $A_\eps\in C^2(\R^d\setminus\{0\})$, and $q\in C^2((0,\infty))$.  
Therefore
$$
        \psi=q\circ A_\eps\in C^2(\R^d\setminus\{0\}).
$$
It remains to verify the regularity at the origin.  Differentiating the
homogeneity identity away from the origin gives
$\nabla\psi(cw)=c^{L-1}\nabla\psi(w)$ for $c>0$ and $w\ne0$.
Since $\nabla\psi$ is bounded on the Euclidean unit sphere, it follows that
$\nabla\psi(w)\to0$ as $w\to0$.  Moreover,
$\psi(w)=O(\norm{w}_2^L)=o(\norm{w}_2)$, so $\psi$ is differentiable at
the origin with $\nabla\psi(0)=0$.  Hence $\psi\in C^1(\R^d)$.

\item
By the definition of the Minkowski functional and the homogeneity of $\psi$, we have
$$
        \inf\{r>0:\psi(w/r)\le1\}=\psi(w)^{1/L}.
$$
It remains to verify that this quantity is a norm.  
Positive definiteness follows from the positive definiteness of $\psi$.  
Since $\psi$ is absolute $L$-homogeneous, it is easy to verify that $\psinorm{\cdot}$ is absolutely homogeneous.
Now we just need to verify the triangle inequality.

If $w$ or $v$ is a zero vector, the conclusion is immediate.  
Otherwise, let
$$
        a:=\psi(w)^{1/L},\qquad b:=\psi(v)^{1/L}.
$$
Then $a,b>0$, and $\psi(w/a)=\psi(v/b)=1$.  
By the Convexity of $\psi$, we have
$$
        \psi\left(\frac{w+v}{a+b}\right)
        =
        \psi\left(\frac{a}{a+b}\frac{w}{a}
        +\frac{b}{a+b}\frac{v}{b}\right)
        \le 1.
$$
By absolute $L$-homogeneity,
$$
        \psi(w+v)^{1/L}\le \psi(w)^{1/L}+\psi(v)^{1/L}.
$$
Therefore $\psinorm{\cdot}=\psi(\cdot)^{1/L}$ is a norm, which proves (iii).

\item
Since $A_\eps(w)\ge\eps\norm{w}_2^2$,we have
$$
        \psi(w)
        =\frac1L A_\eps(w)^{L/2}
        \ge \frac1L\eps^{L/2}\norm{w}_2^L.
$$
Dividing by $\norm{w}_2$ for $w\ne0$ gives
$$
        \frac{\psi(w)}{\norm{w}_2}
        \ge \frac1L\eps^{L/2}\norm{w}_2^{L-1}.
$$
Because $L\ge2$, the right-hand side of the above inequality tends to $+\infty$ as $\norm{w}_2\to\infty$.  This proves (iv).
\end{enumerate}
\end{proof}

Define
$$
        L^*:=\frac{L}{L-1},
        \qquad\text{so that}\qquad
        \frac{1}{L}+\frac{1}{L^*}=1.
$$
The next lemma characterizes the dual geometry induced by the smoothed mirror potential $\psi$.   
The Fenchel conjugate $\psi^*$ is absolutely homogeneous of degree $L^*$, and its gradient $\nabla\psi^*$ is the inverse of the mirror map $\nabla\psi$. 
Together with the norm estimates, this dual structure allows us to translate asymptotic estimates for the mirror coordinate into corresponding estimates for the primal norm.
\begin{appendixlemma}
\label{lem:app-smoothed-conjugate}
Assume that \Cref{ass:base-potential} holds.
The Fenchel conjugate of $\psi$
$$
        \psi^*(\theta):=\sup_{w\in\R^d}\{\ip{\theta}{w}-\psi(w)\}
$$
and the gradients of $\psi$ and $\psi^*$ satisfy the following properties:
\begin{enumerate}[label=(\roman*)]
\item $\psi^*$ is absolutely $L^*$-homogeneous on $\R^d$.
\item The function $\psi^*\in C^1(\R^d)$ is finite and strictly convex.  
Moreover, for every $w,\theta\in\R^d$,
\begin{equation}\label{eq:app-fenchel-equality}
        \theta=\nabla\psi(w)
        \quad\Longleftrightarrow\quad
        w=\nabla\psi^*(\theta)
        \quad\Longleftrightarrow\quad
        \psi(w)+\psi^*(\theta)=\ip{\theta}{w}.
\end{equation}
\item For every $w\in\R^d$ and $\theta\in\R^d$,
\begin{equation}\label{eq:app-euler-gradient}
        \ip{\nabla\psi(w)}{w}=L\psi(w),
        \qquad
        \ip{\nabla\psi^*(\theta)}{\theta}=L^*\psi^*(\theta).
\end{equation}
\item For every $c>0$, $a>0$, $w\in\R^d$, and $\theta\in\R^d$,
\begin{equation}\label{eq:app-gradient-scaling}
        \nabla\psi(cw)=c^{L-1}\nabla\psi(w),
        \qquad
        \nabla\psi^*(a\theta)=a^{L^*-1}\nabla\psi^*(\theta).
\end{equation}
\item For every $w\in\R^d$ and $\theta\in\R^d$,
\begin{equation}\label{eq:app-dual-expression-theta}
        \psi(w) = \frac1{L-1}\psi^*(\nabla\psi(w)),
        \qquad
        \psi^*(\theta)
        =
        \frac1{L^*-1}\psi(\nabla\psi^*(\theta)).
\end{equation}
\item There are constants $0<c_\psi\le C_\psi<\infty$ such that
\begin{equation}\label{eq:app-gradient-norm-comparison}
        c_\psi\psinorm{w}^{L-1}
        \le \dualnorm{\nabla\psi(w)}
        \le C_\psi\psinorm{w}^{L-1},
        \qquad w\in\R^d.
\end{equation}
Consequently, there are constants $0<c_\psi^*\le C_\psi^*<\infty$ such that
\begin{equation}\label{eq:app-gradient-norm-comparison-conjugate}
        c_\psi^*\dualnorm{\theta}^{L^*-1}
        \le \psinorm{\nabla\psi^*(\theta)}
        \le C_\psi^*\dualnorm{\theta}^{L^*-1},
        \qquad \theta\in\R^d.
\end{equation}
\end{enumerate}
\end{appendixlemma}

\begin{proof}
\begin{enumerate}[label=(\roman*)]
\item 
Since $\psi$ is absolutely $L$-homogeneous, for every $a>0$ and $\theta\in\R^d$, we have
\begin{align*}
        \psi^*(a\theta)
        &=\sup_w\{\ip{a\theta}{w}-\psi(w)\} \\
        &=\sup_v\left\{a^{L^*}\ip{\theta}{v}
        -a^{L^*}\psi(v)\right\}
        =a^{L^*}\psi^*(\theta),
\end{align*}
where the second equality follows from the change of variable $v=w/a^{L^*-1}$ and the absolute $L$-homogeneity of $\psi$.
The cases $a=0$ and $a<0$ follow from $\psi^*(0)=0$ and evenness, respectively.

\item 
From \cref{lem:app-smoothed-potential-properties}, we know that $\psi\in C^1(\R^d)$ is finite, strictly convex, and supercoercive, which implies that $\nabla\psi$ is a bijection from $\R^d$ to $\R^d$ and that $\psi^*\in C^1(\R^d)$ is finite and strictly convex (see Theorem 26.6 in \cite{rockafellar1970convex}).
The equivalence between the three conditions in \eqref{eq:app-fenchel-equality} is a standard result in convex analysis (see Theorem 23.5 in \cite{rockafellar1970convex}).

\item Let $g(t):=\psi(tw)$. 
Then $g'(t)=\ip{\nabla\psi(tw)}{w}$.  
By the absolute homogeneity of $\psi$, we have $g(t)=t^L\psi(w)$ for $t>0$.  
Therefore, we also have $g'(t)=Lt^{L-1}\psi(w)$, which gives $\ip{\nabla\psi(tw)}{w}=Lt^{L-1}\psi(w)$ for $t>0$.  
Setting $t=1$ gives the first identity in \eqref{eq:app-euler-gradient}.
Similarly, we can verify the second identity.
\item For every direction $h$ and every $c>0$, we have
$$
        c\ip{\nabla\psi(cw)}{h}
        =c^L\ip{\nabla\psi(w)}{h},
$$
where the equality follows from the absolute homogeneity of $\psi$.  
Since this holds for every $h$, we have $\nabla\psi(cw)=c^{L-1}\nabla\psi(w)$.
Similarly, we can verify the second identity in \eqref{eq:app-gradient-scaling}.

\item
Applying Fenchel equality \eqref{eq:app-fenchel-equality} gives
$$
        \psi(w) = \ip{\nabla\psi(w)}{w}-\psi^*(\nabla\psi(w)).
$$
By the inner-product identity \eqref{eq:app-euler-gradient}, we have
$$
        \psi(w) = L\psi(w)-\psi^*(\nabla\psi(w)).
$$
Rearranging gives the first identity in \eqref{eq:app-dual-expression-theta}.  Similarly, we can verify the second identity.
\item When $w=0$, we have $\nabla\psi(0)=0$, which gives $\dualnorm{\nabla\psi(0)}=0$ and $\psinorm{0}=0$.  
Thus the inequalities hold for $w=0$.  
Now let $w\ne0$ and write $w=r z$, where $r=\psinorm{w}$ and $\psinorm{z}=1$.  
Then we have
$$
        \dualnorm{\nabla\psi(w)}
        =r^{L-1}\dualnorm{\nabla\psi(z)}.
$$
For the upper bound, since $\nabla\psi(z)$ ranges over the compact set $\{\nabla\psi(z):\psinorm{z}=1\}$, there is a constant $C_\psi$ such that
$$
        \dualnorm{\nabla\psi(z)}\le C_\psi,
$$
which gives the upper bound in \eqref{eq:app-gradient-norm-comparison}.
For the lower bound, by the definition of the dual norm and \eqref{eq:app-euler-gradient}, we have
$$
        \dualnorm{\nabla\psi(z)}
        \ge \ip{\nabla\psi(z)}{z}
        =L\psi(z)=L.
$$
This proves the lower bound in \eqref{eq:app-gradient-norm-comparison}.  
The inequalities in \eqref{eq:app-gradient-norm-comparison-conjugate} can be obtained from the inequalities in \eqref{eq:app-gradient-norm-comparison} and the scaling law for $\nabla\psi^*$ in \eqref{eq:app-gradient-scaling}.
\end{enumerate}
\end{proof}

We next prove the properties of the Hessians of $\psi$ and $\psi^*$.
\begin{appendixlemma}\label{lem:app-smoothed-hessian-properties}
Assume that \Cref{ass:base-potential} holds.  
The Hessians of $\psi$ and $\psi^*$ satisfy the following properties:
\begin{enumerate}[label=(\roman*)]
\item For every $w\ne0$, $\nabla^2\psi(w)$ is positive definite, i.e.,
$$
        \nabla^2\psi(w)
        \succeq
        \eps A_\eps(w)^{\frac{L-2}{2}} I.
$$
Consequently $\psi^*\in C^2(\R^d\setminus\{0\})$, and if $w\ne0$ and $\theta=\nabla\psi(w)$, then
\begin{equation}\label{eq:app-dual-hessian-inverse}
        \nabla^2\psi^*(\theta)=\bigl(\nabla^2\psi(w)\bigr)^{-1}.
\end{equation}
\item For $c\ne 0$, $a\ne0$, $w\ne0$, and $\theta\ne0$,
\begin{equation}\label{eq:app-gradient-hessian-scaling}
        \nabla^2\psi(cw)=|c|^{L-2}\nabla^2\psi(w),
        \qquad
        \nabla^2\psi^*(a\theta)
        =|a|^{L^*-2}\nabla^2\psi^*(\theta).
\end{equation}
\item For $w\ne0$ and $\theta\ne0$,
\begin{equation}\label{eq:app-hessian-euler}
        \nabla^2\psi(w)w=(L-1)\nabla\psi(w),
        \qquad
        \nabla^2\psi^*(\theta)\theta=(L^*-1)\nabla\psi^*(\theta).
\end{equation}
\end{enumerate}
\end{appendixlemma}

\begin{proof}
\begin{enumerate}[label=(\roman*)]
\item Let $q(s)=L^{-1}s^{L/2}$, so $\psi=q\circ A_\eps$.  Then
$$
        q'(s)=\frac12s^{\frac{L-2}{2}},
        \qquad
        q''(s)=\frac{L-2}{4}s^{\frac{L-4}{2}}.
$$
The chain rule gives
$$
        \nabla^2\psi(w)
        =q''(A_\eps(w))\nabla A_\eps(w)\nabla A_\eps(w)^\top
        +q'(A_\eps(w))\nabla^2A_\eps(w),
$$
for any $w\ne0$.  
Since $A_\eps(w)>0$, the first term is positive semidefinite.
For the second term, since $G_\Phi$ is convex and $C^2(\R^d\setminus\{0\})$, $\nabla^2G_\Phi(w)\succeq0$.  
Hence
$$
        \nabla^2A_\eps(w)=\nabla^2G_\Phi(w)+2\eps I\succeq2\eps I,
$$
which gives
$$
        \nabla^2\psi(w)
        \succeq
        q'(A_\eps(w))\nabla^2A_\eps(w)
        \succeq
        \eps A_\eps(w)^{\frac{L-2}{2}}I.
$$
Therefore $\nabla^2\psi(w)$ is positive definite.

By \Cref{lem:app-smoothed-conjugate}, we have that $\nabla\psi$ is a bijection.  
Fix $w\ne0$, and let $w=\nabla\psi^*(\theta)$.  
Since $\psi\in C^2$ near $w$ and $\nabla^2\psi(w)$ is invertible, the inverse function theorem gives a $C^1$ local inverse of $\nabla\psi$ near $\theta$.  
This local inverse must agree with the global inverse $\nabla\psi^*$.  
Therefore $\nabla\psi^*$ is $C^1$ near every $\theta\ne0$, so $\psi^*\in C^2(\R^d\setminus\{0\})$.  
Furthermore, we have that $\nabla^2\psi^*(\theta)=(\nabla^2\psi(w))^{-1}$,
which proves \eqref{eq:app-dual-hessian-inverse}.

\item Fix $c\ne0$.  The absolute $L$-homogeneity of $\psi$ gives
$$
        \psi(cz)=|c|^L\psi(z)
$$
for all $z\in\R^d$.  
Since $w\ne0$ and $cw\ne0$, both sides are $C^2$ near $w$.  
Differentiating twice with respect to $z$ at $z=w$ gives
$$
        c^2\nabla^2\psi(cw)=|c|^L\nabla^2\psi(w),
$$
which yields
$$
        \nabla^2\psi(cw)=|c|^{L-2}\nabla^2\psi(w).
$$

The proof for $\psi^*$ is identical.

\item By (iv) in \cref{lem:app-smoothed-conjugate}, for $c>0$, we have
$$
        \nabla\psi(cw)=c^{L-1}\nabla\psi(w).
$$
Differentiating both sides with respect to $c$ at $c=1$ gives
$$
        \nabla^2\psi(w)w=(L-1)\nabla\psi(w).
$$
The proof for $\psi^*$ is identical.
\end{enumerate}
\end{proof}

The next lemma provides an upper bound on the Hessian of $\psi^*$.
More precisely, for every $\theta\ne0$ and $\xi\in\R^d$, $\psinorm{\nabla^2\psi^*(\theta)\xi}$ is bounded by a constant multiple of $\dualnorm{\theta}^{L^*-2}\dualnorm{\xi}$.
\begin{appendixlemma}\label{lem:smoothing-verification}
Under \Cref{ass:base-potential}, there exists $C_{\rm sm}<\infty$ such that for all $\theta\ne0$ and all $\xi\in\R^d$,
\begin{equation}\label{eq:dual-smoothness}
        \psinorm{\nabla^2\psi^*(\theta)\xi}
        \le C_{\rm sm}\dualnorm{\theta}^{L^*-2}\dualnorm{\xi}.
\end{equation}
\end{appendixlemma}

\begin{proof}
Let
$$
        S_{\psi,*}:=\{z\in\R^d:\dualnorm{z}=1\}.
$$
Since $\dualnorm{\cdot}$ is a norm, $S_{\psi,*}$ is compact and $0\notin S_{\psi,*}$.  
By \Cref{lem:app-smoothed-hessian-properties}, we know that $\psi^*\in C^2(\R^d\setminus\{0\})$.
Therefore, we have
$$
        C_{\rm sm}:=
        \sup_{\substack{\zeta\in S_{\psi,*}\\ \dualnorm{\xi}=1}}
        \psinorm{\nabla^2\psi^*(\zeta)\xi}
        <\infty.
$$

Fix $\theta\ne0$.  
Write $\theta=r\zeta$, where $r:=\dualnorm{\theta}>0$ and $\zeta:=\theta/r\in S_{\psi,*}$.  
By (ii) in \Cref{lem:app-smoothed-hessian-properties}, we have
$$
        \nabla^2\psi^*(\theta)
        =
        r^{L^*-2}\nabla^2\psi^*(\zeta).
$$
If $\xi\ne0$, it follows that
$$
        \psinorm{\nabla^2\psi^*(\theta)\xi}
        \le
        C_{\rm sm} r^{L^*-2}\dualnorm{\xi}
        =
        C_{\rm sm}\dualnorm{\theta}^{L^*-2}\dualnorm{\xi}.
$$
If $\xi=0$, the above inequality also holds.
This proves \eqref{eq:dual-smoothness}.
\end{proof}

\subsection{Bregman divergence}
\label{app:bregman-identities}
Our analysis of the dynamics of NMMF and NMMD relies on the Bregman divergence associated with the smoothed mirror potential $\psi$.
Therefore, we provide the elementary properties of the Bregman divergence as a reference for the readers.

\begin{appendixlemma}\label{lem:app-bregman-identities}
Assume that $\psi$ is differentiable and strictly convex, and define
$$
        D_\psi(x,y)=\psi(x)-\psi(y)-\ip{\nabla\psi(y)}{x-y}.
$$
Then:
\begin{enumerate}[label=(\roman*)]
\item for any $c>0$, 
\begin{equation}\label{eq:app-bregman-scaling}
        D_\psi(cx,cy)=c^L D_\psi(x,y).
\end{equation}
\item For all $x,y\in\R^d$, $D_\psi(x,y)\ge0$.  
$D_\psi(x,y)=0$ if and only if $x=y$.
\item If, in addition, $\psi\in C^2$
in a neighborhood of $u$ and $\nabla^2\psi(u)\succ0$, then there exist a
neighborhood $K$ of $u$ and constants $c,C>0$ such that, for all
$z\in K$,
\begin{equation}\label{eq:app-local-quadratic-bregman}
        c\norm{z-u}_2^2\le D_\psi(u,z)\le C\norm{z-u}_2^2.
\end{equation}
\item If $\xi=\nabla\psi(x)$ and $\theta=\nabla\psi(y)$, then
\begin{equation}\label{eq:app-fenchel-bregman}
        D_\psi(x,y)=D_{\psi^*}(\theta,\xi).
\end{equation}
\item For all $x,y,z\in\R^d$,
\begin{equation}\label{eq:app-three-point}
        D_\psi(x,z)
        =D_\psi(x,y)+D_\psi(y,z)
        +\ip{\nabla\psi(y)-\nabla\psi(z)}{x-y}.
\end{equation}
\item For fixed $y$ and all $x,x_+\in\R^d$,
\begin{equation}\label{eq:app-target-change}
        D_\psi(x_+,y)-D_\psi(x,y)
        =\psi(x_+)-\psi(x)-\ip{\nabla\psi(y)}{x_+-x}.
\end{equation}
\end{enumerate}
\end{appendixlemma}

\begin{proof}
\begin{enumerate}[label=(\roman*)]
\item This follows immediately from the absolute $L$-homogeneity of $\psi$:
\begin{align*}
        D_\psi(cx,cy)
        &=\psi(cx)-\psi(cy)-\ip{\nabla\psi(cy)}{cx-cy} \\
        &=c^L\psi(x)-c^L\psi(y)-c^{L-1}\ip{\nabla\psi(y)}{c(x-y)} \\
        &=c^L D_\psi(x,y).
\end{align*}
\item By the first-order convexity inequality for $\psi$, we have
$$
        \psi(x)\ge\psi(y)+\ip{\nabla\psi(y)}{x-y},
        \qquad x,y\in\R^d,
$$
which gives $D_\psi(x,y)\ge0$.  
Moreover, $D_\psi(x,y)=0$ if and only if the first-order condition is an equality, which, by the strict convexity of $\psi$, happens
if and only if $x=y$.
\item
Choose $\rho>0$ small enough that the closed Euclidean ball
$$
        K:=\{\xi\in\R^d:\norm{\xi-u}_2\le\rho\}
$$
is contained in the $C^2$ region of $\psi$ and that $\nabla^2\psi(\xi)\succ0$ for all $\xi\in K$.  
For all $z\in K$, define
$$
        g(s):=\psi(z+s(u-z)),\qquad s\in[0,1].
$$
Then
$$
        g(0)=\psi(z),\qquad
        g(1)=\psi(u),\qquad
        g'(0)=\ip{\nabla\psi(z)}{u-z},
$$
and
$$
        g''(s)
        =
        (u-z)^\top\nabla^2\psi(z+s(u-z))(u-z).
$$
Taylor's formula with integral remainder gives
$$
        g(1)=g(0)+g'(0)+\int_0^1(1-s)g''(s)\dd s.
$$
Then we obtain
$$
        D_\psi(u,z)
        =
        \int_0^1(1-s)(u-z)^\top
        \nabla^2\psi(z+s(u-z))(u-z)\dd s.
$$
By the compactness of $K$, continuity and positive definiteness of $\nabla^2\psi$, there exist constants $0<c_K\le C_K<\infty$ such that
$$
        c_K I\preceq\nabla^2\psi(\xi)\preceq C_K I,
        \qquad \xi\in K.
$$
Therefore, for all $z\in K$, we have
$$
        \frac{c_K}{2}\norm{z-u}_2^2
        \le D_\psi(u,z)
        \le
        \frac{C_K}{2}\norm{z-u}_2^2.
$$
\item By (ii) in \Cref{lem:app-smoothed-conjugate}, we have
$$
        \psi(x)+\psi^*(\xi)=\ip{\xi}{x},
        \qquad
        \psi(y)+\psi^*(\theta)=\ip{\theta}{y},
$$
where $\xi=\nabla\psi(x)$, $\theta=\nabla\psi(y)$, and
$\nabla\psi^*(\xi)=x$.  
Then we have
\begin{align*}
        D_{\psi^*}(\theta,\xi)
        &=\psi^*(\theta)-\psi^*(\xi)
        -\ip{\nabla\psi^*(\xi)}{\theta-\xi} \\
        &=\ip{\theta}{y}-\psi(y)-\ip{\xi}{x}+\psi(x)
        -\ip{x}{\theta-\xi} \\
        &=\psi(x)-\psi(y)-\ip{\theta}{x-y}
        =D_\psi(x,y).
\end{align*}
\item By the definition of the Bregman divergence, it is staightforward to verify the three-point identity:
\begin{align*}
        &D_\psi(x,z)-D_\psi(x,y)-D_\psi(y,z)\\
        =&\psi(x)-\psi(z)-\ip{\nabla\psi(z)}{x-z}
        -\psi(x)+\psi(y)+\ip{\nabla\psi(y)}{x-y}\\
        &-\psi(y)+\psi(z)+\ip{\nabla\psi(z)}{y-z} \\
        =&\ip{\nabla\psi(y)-\nabla\psi(z)}{x-y}.
\end{align*}
\item The target-change identity follows by expanding the two Bregman divergences with the same second argument:
\begin{align*}
        D_\psi(x_+,y)-D_\psi(x,y)
        &=\psi(x_+)-\psi(y)-\ip{\nabla\psi(y)}{x_+-y} \\
        &\quad-\psi(x)+\psi(y)+\ip{\nabla\psi(y)}{x-y} \\
        &=\psi(x_+)-\psi(x)-\ip{\nabla\psi(y)}{x_+-x}.
\end{align*}
\end{enumerate}
\end{proof}
\section{Implicit bias of normalized momentum mirror flow}
\label{app:mirror-flow-implicit-bias}
In this section, we analyze the implicit bias of the normalized momentum mirror flow \eqref{eq:main-flow}.
The analysis proceeds in two steps: we first establish global existence of the flow and then prove directional and margin convergence with the rates stated in \Cref{thm:flow}.
\subsection{Proof of global existence}
\label{app:flow-global-existence}

\begin{proof}[Proof of \Cref{prop:flow-global}]
The vector field $F$ associated with the normalized momentum mirror flow \eqref{eq:main-flow} is defined as
$$
        F(\theta,m)
        :=\left(-m,\frac{b(\nabla\psi^*(\theta))-m}{\tau}\right).
$$
By \Cref{lem:flow-signal}, $b$ is well defined and continuous on $\R^d$, and by \Cref{lem:app-smoothed-conjugate}, $\nabla\psi^*$ is continuous.  
Therefore, $F$ is continuous.  
For an arbitrary finite initial value $(\theta_0,m_0)$, Peano's theorem gives a local $C^1$ solution with $(\theta(0),m(0))=(\theta_0,m_0)$.  
Next, we verify that this local solution can be extended to a global solution defined on $[0,\infty)$.
Assume that $(\theta,m)$ is a maximal local solution defined on $[0,T_{\max})$ for some $T_{\max}<\infty$.

First, we prove that $\dualnorm{m(t)}$ is bounded on $[0,T_{\max})$.
It is easy to verify that $m(t)$ satisfies the integral equation
\begin{equation}\label{eq:flow-integral_m}
        m(t)=e^{-t/\tau}m(0)+\frac1\tau\int_0^t e^{-(t-s)/\tau}b(\nabla\psi^*(\theta(s)))\dd s,
\end{equation}
where $t\in[0,T_{\max})$.
And then we have
$$
        \dualnorm{m(t)}
        \le e^{-t/\tau}\dualnorm{m(0)}+1-e^{-t/\tau}
        \le 1+\dualnorm{m(0)},
$$
where we used the fact that $\dualnorm{b(w)}=1$ for all $w\in\R^d$.
Second, we verify that $\theta(t)$ is also bounded on $[0,T_{\max})$.
We know that $\theta(t)$ satisfies the integral equation
\begin{equation}
        \theta(t)=\theta(0)-\int_0^t m(s)\dd s.
\end{equation}
Then we have
$$
        \dualnorm{\theta(t)}
        \le \dualnorm{\theta(0)}+\int_0^t\dualnorm{m(s)}\dd s
        \le \dualnorm{\theta(0)}+(1+\dualnorm{m(0)})t\le \dualnorm{\theta(0)}+C T_{\max}.
$$
We have shown that $\dualnorm{\theta(t)}$ and $\dualnorm{m(t)}$ are bounded on $[0,T_{\max})$, which implies that $z(t):=(\theta(t),m(t))$ is bounded on $[0,T_{\max})$.
Therefore, there exists a compact set $K$ such that $z(t)\in K$ for all $t\in[0,T_{\max})$.
By Corollary 2.16 in \cite{teschl2012ordinary}, the solution $z(t)$ can be extended to a larger interval, which contradicts the maximality of $[0,T_{\max})$.
\end{proof}

\begin{appendixremark}\label{rem:flow-uniqueness}
Under our assumptions, \Cref{prop:flow-global} establishes global existence, although uniqueness is not guaranteed.  If, in addition, $\nabla\psi^*$ is locally Lipschitz on $\R^d$, then
\eqref{eq:main-flow} admits a unique global $C^1$ solution for every finite
initial value.
For $L=2$, strong convexity of $\psi$ makes
$\nabla\psi^*$ globally Lipschitz.
\end{appendixremark}

\subsection{Proof of the normalized momentum mirror flow theorem}
\label{app:flow-proof}
For $s\ge0$, define
\begin{equation}\label{eq:app-log-scale}
        \Lambda_L(s):=
        \begin{cases}
        \log(\e+s), & L=2,\\
        1, & L>2.
        \end{cases}
\end{equation}
The rate $\rho_L$ therefore satisfies
\begin{equation}\label{eq:app-rate-scale-relation}
        \rho_L(s)
        =
        \frac{\Lambda_L(s)}{(1+s)^{1/(L-1)}}.
\end{equation}

\paragraph{Proof Overview.}

To establish directional convergence, we define $r(t):=\psinorm{w(t)}$, its running maximum $R(t):=\sup_{0\le s\le t}r(s)$ and $v(t):=(R(t)+\lambda)u$.
We first derive the asymptotic estimates in \Cref{lem:flow-growth} and characterize the running maximum $R$ in \Cref{lem:running-maximum-regularity}.

One of the main technical difficulties is that momentum replaces the current normalized gradient signal $b(w(t))$ with $m(t)$, so the Bregman estimate contains a cross term $\int_0^T\ip{m(t)}{v(t)-w(t)}\dd t$, which cannot be controlled directly by the ray comparison in \Cref{lem:ray-comparison}.
Our method avoids a comparison between $m(t)$ and $b(w(t))$ and instead exploits the exact identity $m=b-\tau\dot m$, which separates the contribution of the current signal from the correction induced by momentum.  
This control is formalized in \Cref{lem:flow-momentum-work}.
Momentum also complicates the cross term $\int_0^T h(t)\dot R(t)\dd t$ where $h(t):=\ip{\theta(t)}{u}$. 
We again combine the ray comparison with the exact identity $m=b-\tau\dot m$ to obtain a lower bound for $h'(t)$ in \Cref{lem:flow-envelope-cross} and thereby control the cross term $\int_0^T h(t)\dot R(t)\dd t$.

Finally, differentiating $\Dpsi(v(t),w(t))$ and integrating over time expresses $\Dpsi(v(T),w(T))$ in terms of the potential increment along $v$, and the two cross terms above.  
Substituting the two estimates in \Cref{lem:flow-momentum-work} and \Cref{lem:flow-envelope-cross}, rescaling by $R(T)$ and removing the vanishing offset $\lambda/R(T)$, \Cref{lem:flow-move-target-bregman} obtains $\Dpsi(u,w(T)/R(T))=O(\Lambda_L(T)/R(T))$.  
The proof of \Cref{thm:flow} then shows that $r(T)/R(T)\to1$, transfers the bound from $R(T)$ to $r(T)$, and derives the directional and margin convergence rates.

In \cref{lem:flow-growth}, we establishes the growth rates of $\dualnorm{\theta(t)}$, $r(t)$, and $R(t)$ and bounds $\psinorm{\dot w(t)}$.
\begin{appendixlemma}\label{lem:flow-growth}
Assume that \Cref{ass:loss,ass:base-potential,ass:data_separation,ass:data_bound} hold.  
Let $(\theta,m):[0,\infty)\to\R^d\times\R^d$ be a global $C^1$ solution of \eqref{eq:main-flow} with finite initial value $(\theta(0),m(0))$. 
Set $w(t)=\nabla\psi^*(\theta(t))$, and define $r(t):=\psinorm{w(t)}$ and $R(t):=\sup_{0\le s\le t}r(s)$.
Then
$$
        \dualnorm{m(t)}=O(1),
        \qquad
        \dualnorm{\theta(t)}=\Theta(t),
        \qquad
        r(t)=\Theta(t^{1/(L-1)}),
        \qquad
        R(t)=\Theta(t^{1/(L-1)}),
$$
and
$$
        \psinorm{\dot w(t)}= O\left(t^{-\frac{L-2}{L-1}}\right).
$$
\end{appendixlemma}

\begin{proof}
By the proof of \Cref{prop:flow-global}, we know that $\dualnorm{m(t)}=O(1)$ and $\dualnorm{\theta(t)}=O(t)$.
Taking the inner product of \eqref{eq:flow-integral_m} with $u$ and using \Cref{lem:flow-signal} gives
\begin{align*}
        \ip{m(t)}{u}&= e^{-t/\tau}\ip{m(0)}{u}+ \frac1\tau\int_0^t e^{-(t-s)/\tau}\ip{b(w(s))}{u}\dd s\\
        &\le e^{-t/\tau}\ip{m(0)}{u}
        -c_{\widehat\gamma}(1-e^{-t/\tau})
        \le -c_{\widehat\gamma}/2
\end{align*}
for all $t\ge T_m$, where $T_m:=\tau\log\left(\max\left\{1,\frac{2(\ip{m(0)}{u}+c_{\widehat\gamma})}{c_{\widehat\gamma}}\right\}\right)$.
Since $\dot\theta=-m$, this implies 
$$
        \ip{\theta(t)}{u}=\ip{\theta(T_m)}{u}-\int_{T_m}^t\ip{m(s)}{u}\dd s
        \ge \ip{\theta(T_m)}{u}+\frac{c_{\widehat\gamma}}{2}(t-T_m) = \Omega(t).
$$
Since $\dualnorm{\theta(t)}\ge\ip{\theta(t)}{u}$, we have $\dualnorm{\theta(t)}=\Omega(t)$.
Therefore, $\dualnorm{\theta(t)}=\Theta(t)$.

By (vi) in \Cref{lem:app-smoothed-conjugate}, we have
$$
        \dualnorm{\nabla\psi(w)}=\Theta(\psinorm{w}^{L-1}).
$$
Since $\theta(t)=\nabla\psi(w(t))$, we have $\dualnorm{\theta(t)}=\Theta(\psinorm{w(t)}^{L-1})$, so $r(t)=\psinorm{w(t)}=\Theta(t^{1/(L-1)})$.

It is straightforward to verify that $R(t)\ge r(t)$ for all $t$.
Therefore, we have $R(t)=\Omega(r(t))$.
Let $\alpha:=1/(L-1)$.  
Choose $T_0$ such that $r(s)\le C s^\alpha$ for all $s\ge T_0$, and let $M:=\sup_{0\le s\le T_0}r(s)$.
Then for $t\ge T_0$, we have
$$
        R(t)
        \le \max\left\{M,\sup_{T_0\le s\le t}C s^\alpha\right\}
        \le M+C t^\alpha
        =O(t^\alpha).
$$
Hence $R(t)=\Theta(r(t))=\Theta(t^\alpha)$.

By the chain rule, we have
$$
        \dot w(t)=\nabla^2\psi^*(\theta(t))\dot\theta(t)
        =-\nabla^2\psi^*(\theta(t))m(t),
$$
for large $t$ such that $\theta(t)\ne0$. 
Applying \Cref{lem:smoothing-verification} with $\xi=m(t)$ and using $\dualnorm{m(t)}=O(1)$ and $\dualnorm{\theta(t)}=\Theta(t)$ yields
$$
        \psinorm{\dot w(t)}
        \le C\dualnorm{\theta(t)}^{-\frac{L-2}{L-1}}\dualnorm{m(t)}
        \le C t^{-\frac{L-2}{L-1}}.
$$
\end{proof}

\Cref{lem:running-maximum-regularity} shows that $R$ is absolutely continuous and that $\dot R(t)=0$ whenever $r(t)<R(t)$.
\begin{appendixlemma}\label{lem:running-maximum-regularity}
Assume that \Cref{ass:loss,ass:base-potential,ass:data_separation,ass:data_bound} hold.
Let $(\theta,m):[0,\infty)\to\R^d\times\R^d$ be a global $C^1$ solution of \eqref{eq:main-flow} with finite initial value $(\theta(0),m(0))$.  
Set $w(t):=\nabla\psi^*(\theta(t))$, and define
$$
        r(t):=\psinorm{w(t)},\qquad
        R(t):=\sup_{0\le s\le t} r(s).
$$
Then $w,r,R\in AC_{\rm loc}([0,\infty))$.
Moreover, $R$ is nondecreasing, and for a.e. $t$,
$$
        \dot R(t)
        \begin{cases}
        \ge0, & r(t)=R(t),\\
        =0, & r(t)<R(t).
        \end{cases}
$$
\end{appendixlemma}

\begin{proof}
Fix $T<\infty$.
Without loss of generality, we just need to show that $w,r,R$ is absolutely continuous on $[0,T]$.
Since $\dot\theta=-m$ and $\tau\dot m=b(w)-m$, we have that $m$ is
$C^1$ and $\theta$ is $C^2$ on $[0,T]$.  
Define the zero set $Z_T:=\{t\in[0,T]:\theta(t)=0\}$.  
Let $t_0\in Z_T$ and $h=t-t_0$.
If $m(t_0)\ne0$, then $\dot\theta(t_0)=-m(t_0)\ne0$.  Taylor expansion
gives $\theta(t_0+h)=h\dot\theta(t_0)+o(|h|)$, so
$\dualnorm{\theta(t_0+h)}\ge c|h|$ for $|h|$ small enough.  Moreover,
Taylor expansion of $m$ gives $m(t_0+h)=m(t_0)+O(h)$, hence
$\dualnorm{m(t_0+h)}\le C$ for sufficiently small $|h|$.

If $m(t_0)=0$, then $\dot\theta(t_0)=0$ and $\ddot\theta(t_0)=-\dot m(t_0)=-\frac1\tau b(0)\ne0$,
where $b(0)\ne0$ follows from \Cref{lem:flow-signal}.  
By Taylor expansion, we have
$\dualnorm{\theta(t_0+h)}\ge c|h|^2$ and $\dualnorm{m(t_0+h)}\le C|h|$ for $|h|$ small enough.

Therefore, there exists $k\in\{1,2\}$ and constants $c,C,\delta>0$
such that, whenever $0<|t-t_0|<\delta$,
\begin{equation}\label{eq:flow-zero-local-taylor}
        \dualnorm{\theta(t)}\ge c|t-t_0|^k,
        \qquad
        \dualnorm{m(t)}\le C|t-t_0|^{k-1}.
\end{equation}
It follows that every point of $Z_T$ is isolated.  
Since $Z_T$ is closed in the compact interval $[0,T]$, this proves
$|Z_T|<\infty$.

Since $\psi^*\in C^2(\R^d\setminus\{0\})$, $w$ is $C^1$ on $[0,T]\setminus Z_T$.  
It remains to check that $\dot w\in L^1([0,T]\setminus Z_T)$.
For $t\notin Z_T$, the chain rule gives
$$
        \dot w(t)=-\nabla^2\psi^*(\theta(t))m(t).
$$
By \Cref{lem:smoothing-verification}, we have
$$
        \psinorm{\dot w(t)}
        \le
        C\dualnorm{\theta(t)}^{L^*-2}\dualnorm{m(t)},
$$
for all $t\in[0,T]\setminus Z_T$.
By \eqref{eq:flow-zero-local-taylor}, we have
$$
        \psinorm{\dot w(t)}
        \le
        C|t-t_0|^{k(L^*-1)-1},
        \qquad k\in\{1,2\}.
$$
Since $k(L^*-1)-1>-1$, the last upper bound is integrable near $t_0$.
Hence $\dot w\in L^1([0,T]\setminus Z_T)$, and it yields $w\in AC([0,T])$.  
Since $\psinorm{\cdot}$ is a norm, $r=\psinorm{w}\in AC([0,T])$.

We now prove $R\in AC([0,T])$ directly from the definition of absolute
continuity.  
Let $(s_j,t_j)$, $1\le j\le N$, be finitely many disjoint subintervals of
$[0,T]$.  
We just need to consider those intervals for which $R(t_j)>R(s_j)$. 
Then the new maximum is attained at some
$q_j\in(s_j,t_j]$, so
$$
        0\le R(t_j)-R(s_j)
        =r(q_j)-R(s_j)
        \le r(q_j)-r(s_j).
$$
The intervals $(s_j,q_j)$ are still disjoint and their total length is no
larger than that of the intervals $(s_j,t_j)$.  Since $r\in AC([0,T])$,
the sum of the right-hand side terms can be made arbitrarily small whenever
$\sum_j(t_j-s_j)$ is sufficiently small.  Hence $R\in AC([0,T])$.
Moreover, $R$ is nondecreasing by definition, and therefore $\dot R(t)\ge0$ for a.e. $t\in[0,T]$.

Let $U:=\{t\in[0,T]:r(t)<R(t)\}$ and fix $t_0\in U$.  
Since $r(t_0)<R(t_0)$, there exists $s_0<t_0$ such that $r(s_0)=R(t_0)$.  
By continuity of $r$, we can choose $\delta>0$ such that $s_0<t_0-\delta$ and
$$
        r(s)<R(t_0)
        \qquad\text{for all }s\in(t_0-\delta,t_0+\delta)\cap[0,T].
$$
Hence $R(t)=R(t_0)$ on $(t_0-\delta,t_0+\delta)\cap[0,T]$.
Since $R\in AC([0,T])$, it follows that $\dot R(t)=0$ for a.e. $t\in U$.
\end{proof}

The next lemma shows that the momentum contribution $\int_0^T \ip{m(t)}{v(t)-w(t)}\dd t$ to the moving target Bregman divergence is $O(R(T))$.
\begin{appendixlemma}\label{lem:flow-momentum-work}
Assume that \Cref{ass:loss,ass:base-potential,ass:data_separation,ass:data_bound} hold.
Let $(\theta,m):[0,\infty)\to\R^d\times\R^d$ be a global $C^1$ solution of \eqref{eq:main-flow} with finite initial value $(\theta(0),m(0))$.  
Define $v(t):=(R(t)+\lambda)u$, where $\lambda$ is the constant from \Cref{lem:ray-comparison}.  
Then
\begin{equation}\label{eq:flow-momentum-work}
        \int_0^T \ip{m(t)}{v(t)-w(t)}\dd t=O(R(T)).
\end{equation}
\end{appendixlemma}

\begin{proof}
We just need to prove the estimate on a tail interval, since the fixed initial interval contributes only $O(1)$, which is absorbed into the bounds below.
For simplicity, we keep the lower limit $0$ in the integrals.

By \Cref{lem:running-maximum-regularity}, we have $R\in AC_{\rm loc}([0,\infty))$,
$\dot R(t)\ge0$ for a.e. $t$.  
Hence $v\in AC_{\rm loc}([0,\infty))$ and $\dot v(t)=\dot R(t)u$ for a.e. $t$.
Then we have
\begin{align}\label{eq:flow-momentum-work-ibp}
        \int_0^T\ip{m(t)}{v(t)-w(t)}\dd t
        &\le -\tau\int_0^T\ip{\dot m(t)}{v(t)-w(t)}\dd t,
\end{align}
where the inequality follows from $\tau\dot m=b(w)-m$ and $\ip{b(w)}{v-w}\le0$ from \Cref{lem:ray-comparison}.
We integrate the right-hand side of \eqref{eq:flow-momentum-work-ibp} by parts:
\begin{align}
        -\tau\int_0^T\ip{\dot m}{v-w}\dd t
        &=-\tau\ip{m(t)}{v(t)-w(t)}\Big|_0^T
        +\tau\int_0^T\ip{m(t)}{\dot v(t)-\dot w(t)}\dd t\nonumber\\
        &=-\tau\ip{m(t)}{v(t)-w(t)}\Big|_0^T
        +\tau\int_0^T\ip{m(t)}{\dot v(t)}\dd t
        -\tau\int_0^T\ip{m(t)}{\dot w(t)}\dd t.\label{eq:flow-ibp-momentum}
\end{align}
For the first term in RHS of \eqref{eq:flow-ibp-momentum}, we have
\begin{equation}\label{eq:flow-ibp-momentum-boundary}
        -\tau\ip{m(t)}{v(t)-w(t)}\Big|_0^T=O(R(T)),
\end{equation}
where we used the fact that $\dualnorm{m(t)}=O(1)$ and $\psinorm{w(t)}=\Theta(R(t))$ by \Cref{lem:flow-growth}, and $v(t)=(R(t)+\lambda)u$.

For the second term in RHS of \eqref{eq:flow-ibp-momentum}, we have
\begin{align}\label{eq:flow-ibp-momentum-integral}
        \tau\int_0^T\ip{m(t)}{\dot v(t)}\dd t
        &\le \tau\int_0^T\dualnorm{m(t)}\cdot\dualnorm{\dot v(t)}\dd t\nonumber\\
        &\le C\int_0^T \dot R(t)\dd t
        =O(R(T)),
\end{align}
where the second inequality follows from $\dualnorm{m(t)}=O(1)$ and $\dot v(t)=\dot R(t)u$ for a.e. $t$.

For the third term in RHS of \eqref{eq:flow-ibp-momentum}, we have
\begin{align}\label{eq:flow-ibp-momentum-derivative}
        -\tau\int_0^T\ip{m(t)}{\dot w(t)}\dd t
        &\le \tau\int_0^T\dualnorm{m(t)}\cdot\psinorm{\dot w(t)}\dd t\nonumber\\
        &\le C\int_0^T t^{-\frac{L-2}{L-1}}\dd t
        =O(t^{\frac{1}{L-1}})=O(R(T)),
\end{align}
where the second inequality follows from $\dualnorm{m(t)}=O(1)$ and $\psinorm{\dot w(t)}=O\left(t^{-\frac
{L-2}{L-1}}\right)$ by \Cref{lem:flow-growth}.
Combining \eqref{eq:flow-ibp-momentum-boundary}, \eqref{eq:flow-ibp-momentum-integral} with \eqref{eq:flow-ibp-momentum-derivative}, we have
\begin{equation}\label{eq:flow-ibp-momentum-final}
        -\tau\int_0^T\ip{\dot m(t)}{v
(t)-w(t)}\dd t
        =O(R(T)),
\end{equation}
which together with \eqref{eq:flow-momentum-work-ibp} proves \eqref{eq:flow-momentum-work}.
\end{proof}

Having bounded the momentum contribution in \eqref{eq:flow-momentum-work}, we next consider the cross term generated by the motion of the comparison point $v(t)$.  The following lemma gives a lower bound with leading term $R(T)^L$.  In the moving target Bregman identity, this term cancels the $R(T)^L$ contribution from the potential increment.
\begin{appendixlemma}\label{lem:flow-envelope-cross}
Assume that \Cref{ass:loss,ass:base-potential,ass:data_separation,ass:data_bound} hold.
Let $(\theta,m):[0,\infty)\to\R^d\times\R^d$ be a global $C^1$ solution of \eqref{eq:main-flow} with finite initial value $(\theta(0),m(0))$.  
Define $v(t):=(R(t)+\lambda)u$, where $\lambda$ is the constant from \Cref{lem:ray-comparison}.  
Then
\begin{equation}\label{eq:flow-cross}
        \int_0^T \ip{\theta(t)}{\dot v(t)}\dd t
        \ge R(T)^L-O(R(T)^{L-1}\Lambda_L(T)).
\end{equation}
\end{appendixlemma}

\begin{proof}
We just need to prove the estimate on a tail interval, since the fixed initial interval contributes only $O(1)$, which is absorbed into the bounds below.
For simplicity, we keep the lower limit $0$ in the integrals.

Let $h(t):=\ip{\theta(t)}{u}$.
Since $\dot{v}(t)=\dot R(t)u$ for a.e. $t$, we have
\begin{equation}\label{eq:flow-readable-h}
        \int_0^T \ip{\theta(t)}{\dot v(t)}\dd t = \int_0^T \ip{\theta(t)}{\dot R(t)u}\dd t = \int_0^T h(t)\dot R(t)\dd t.
\end{equation}
In order to obtain the lower bound \eqref{eq:flow-cross}, we need to derive a lower bound for $h(t)$.
By \Cref{lem:ray-comparison}, we have
\begin{equation}\label{eq:flow-readable-bu}
        \ip{b(w(t))}{(r(t)+\lambda)u-w(t)}\le0
        \quad\Longrightarrow\quad
        \ip{b(w(t))}{u}
        \le \frac{\ip{b(w(t))}{w(t)}}{r(t)+\lambda}.
\end{equation}
Next, (iii) in \Cref{lem:app-smoothed-conjugate} gives
\begin{equation}\label{eq:flow-readable-bu-2}
        \ip{\theta(t)}{\dot{w(t)}}
        =\frac\dd{\dd t}\psi(w(t))
        =\frac{1}{L}\frac\dd{\dd t}\ip{\theta(t)}{w(t)}.
\end{equation}
Therefore, we have
\begin{align}
        \ip{m(t)}{w(t)}
        &=-\ip{\dot\theta(t)}{w(t)}\nonumber\\
        &=-\frac\dd{\dd t}\ip{\theta(t)}{w(t)}+\ip{\theta(t)}{\dot w(t)}\nonumber\\
        &=-(L-1)\frac\dd{\dd t}\psi(w(t)).\label{eq:flow-readable-nw}
\end{align}
We have the fact that $\dot{\theta}=-m$ and $m=b-\tau\dot m$, which gives $h'(t)= \ip{\dot\theta(t)}{u}= -\ip{m(t)}{u}= -\ip{b(w(t))}{u}+\tau\ip{\dot m(t)}{u}$.
Then combining \eqref{eq:flow-readable-bu} with \eqref{eq:flow-readable-nw}, we obtain the lower bound for $h'(t)$:
\begin{align}
        h'(t)
        &\ge -\frac{\ip{b(w(t))}{w(t)}}{r(t)+\lambda}
        +\tau\ip{\dot m(t)}{u}\nonumber\\
        &= -\frac{\ip{m(t)}{w(t)}}{r(t)+\lambda}
        -\tau\frac{\ip{\dot m(t)}{w(t)}}{r(t)+\lambda}
        +\tau\ip{\dot m(t)}{u}\nonumber\\
        &= \frac{(L-1)\frac\dd{\dd t}\psi(w(t))}{r(t)+\lambda}
        -\tau\ip{\dot m(t)}{\frac{w(t)}{r(t)+\lambda}-u}.\label{eq:flow-readable-hprime}
\end{align}
We first estimate the integral of the first term in RHS of \eqref{eq:flow-readable-hprime}.
Define
$$
        H(r):=\int_1^r\frac{L(L-1)s^{L-1}}{s+\lambda}\dd s .
$$
By (iii) in \Cref{lem:app-smoothed-potential-properties}, for a.e. $s$, we have
$$
        \frac{(L-1)\frac\dd{\dd s}\psi(w(s))}{r(s)+\lambda}
        =H'(r(s))r'(s).
$$
Then we obtain
\begin{align}
        I_1
        :=\int_0^t\frac{(L-1)\frac\dd{\dd s}\psi(w(s))}{r(s)+\lambda}\dd s
        =\int_0^t H'(r(s))r'(s)\dd s
        = H(r(t))-H(r(0)).
\end{align}
We can compute $H(r)$ explicitly:
$$
\begin{aligned}
H(r)
&=L(L-1)\int_1^r s^{L-2}\dd s  
-\lambda L(L-1)\int_1^r \frac{s^{L-2}}{s+\lambda}\dd s  \\
&=
L(r^{L-1}-1)
-
\lambda L(L-1)\int_1^r \frac{s^{L-2}}{s+\lambda}\dd s.
\end{aligned}
$$
The last integral is $O(r^{L-2})$ when $L>2$, and
$O(\log(e+r))$ when $L=2$.  Hence
$$
        H(r)\ge Lr^{L-1}-O(E_L(r))-O(1),
$$
where
$$
        E_L(r):=
        \begin{cases}
        r^{L-2}, & L>2,\\
        \log(e+r), & L=2.
        \end{cases}
$$
Therefore, we have
\begin{equation}\label{eq:flow-readable-hprime-integral}
        I_1
        \ge
        Lr(t)^{L-1}-O(E_L(r(t)))-O(1).
\end{equation}

Next, we estimate the integral of the second term in RHS of \eqref{eq:flow-readable-hprime}.
Let $Y(s):=\frac{w(s)}{r(s)+\lambda}-u$.
Then, we have
\begin{align}
        I_2&:=-\tau\int_0^t\ip{\dot m(s)}{Y(s)}\dd s\nonumber \\
        &=-\tau\ip{m(s)}{Y(s)}\Big|_0^t+\tau\int_0^t\ip{m(s)}{\dot{Y}(s)}\dd s. \label{eq:flow-readable-radial-integral}
\end{align}
Since $\dualnorm{m(t)}=O(1)$, and $\psinorm{Y(t)}\le \frac{r(t)}{r(t)+\lambda}+1\le2$, we know that the lower bound of the first term in RHS of \eqref{eq:flow-readable-radial-integral} is $-O(1)$.
For the second term in RHS of \eqref{eq:flow-readable-radial-integral}, we first consider the norm of $\dot Y(s)$:
\begin{align}
        \left\|\dot{Y}(s)\right\|_\psi
        &= \left\|\frac{\dot w(s)}{r(s)+\lambda}-\frac{w(s)r'(s)}{(r(s)+\lambda)^2}\right\|_\psi\nonumber\\
        &\le \frac{\psinorm{\dot w(s)}}{r(s)+\lambda}+\frac{r(s)|r'(s)|}{(r(s)+\lambda)^2}\nonumber\\
        &\le C\frac{\psinorm{\dot w(s)}}{r(s)+\lambda}\le Cs^{-1},\label{eq:flow-readable-Ydot}
\end{align}
where the first inequality follows from the triangle inequality, the second inequality uses the fact that $|r'(t)|\le\psinorm{\dot w(t)}$, and the last inequality follows from that $\psinorm{\dot w(s)}=O(s^{-(L-2)/(L-1)})$ and $r(s)=\Theta(s^{1/(L-1)})$.
Therefore, we obtain
\begin{equation}
        \tau\int_0^t\ip{m(s)}{\dot{Y}(s)}\dd s 
        \ge -\tau\int_0^t\dualnorm{m(s)}\left\|\dot{Y}(s)\right\|_\psi \dd s
        \ge -C\int_0^t s^{-1}\dd s
        =-C\log(e+t).
\end{equation}
Hence, we have
\begin{equation}\label{eq:flow-readable-radial-integral-bound}
        I_2\ge -O(1)-C\log(e+t).
\end{equation}
Combining \eqref{eq:flow-readable-hprime-integral} with \eqref{eq:flow-readable-radial-integral-bound}, we have
\begin{equation}\label{eq:flow-readable-h-lower}
        h(t)
        \ge Lr(t)^{L-1}-O(E_L(r(t)))-O(\log(e+t)).
\end{equation}
Substituting the lower bound \eqref{eq:flow-readable-h-lower} of $h(t)$ into \eqref{eq:flow-readable-h} gives
\begin{align}
        \int_0^T \ip{\theta(t)}{\dot v(t)}\dd t
        &\ge\underbrace{L\int_0^T r(t)^{L-1}\dot R(t)\dd t}_{A_1}
        -C\underbrace{\int_0^T \log(e+t)\dot R(t)\dd t}_{A_2}
        -C\underbrace{\int_0^T E_L(r(t))\dot R(t)\dd t}_{A_3}.\label{eq:flow-readable-h-lower-integral}
\end{align}
Starting with the first term, we obtain:
\begin{align*}
        A_1
        &=L\int_0^T r(t)^{L-1}\dot R(t)\dd t
        = L\int_0^T R(t)^{L-1}\dot R(t)\dd t
        =R(T)^L-O(1),
\end{align*}
where the second equality follows from the fact that $\dot{R}(t)=0$ whenever $r(t)<R(t)$ by \Cref{lem:running-maximum-regularity}.
For the second term, we have
\begin{align*}
        A_2
        &=\int_0^T \log(e+t)\dot R(t)\dd t
        \leq \log(e+T)\int_0^T \dot R(t)\dd t
        =O(\log(e+T)R(T)).
\end{align*}
For the third term, we use again that $\dot R(t)=0$ for a.e. $t$ with
$r(t)<R(t)$.  
Therefore
$$
        A_3=\int_0^T E_L(R(t))\dot R(t)\dd t.
$$
If $L>2$, then $E_L(R)=R^{L-2}$, so
$$
        A_3
        =
        \int_0^T R(t)^{L-2}\dot R(t)\dd t
        =O(R(T)^{L-1}).
$$
If $L=2$, then $E_L(R)=\log(e+R)$.  
Since $R$ is nondecreasing,
$$
        A_3
        =
        \int_0^T \log(e+R(t))\dot R(t)\dd t
        \le
        \log(e+R(T))(R(T)-R(0))
        =
        O(R(T)\log(e+T)),
$$
where the last equality follows from the fact that $R(T)=O(T^{1/(L-1)})$ by \Cref{lem:flow-growth}.
Thus
$$
        A_3
        =
        \begin{cases}
        O(R(T)^{L-1}), & L>2,\\
        O(R(T)\log(e+T)), & L=2.
        \end{cases}
$$
Based on the upper bounds for $A_1$, $A_2$ and $A_3$, we obtain the following lower bound for \eqref{eq:flow-readable-h-lower-integral}:
$$
        \int_0^T\ip{\theta(t)}{\dot v(t)}\dd t
        \ge R(T)^L-O(R(T)^{L-1}\Lambda_L(T)).
$$
This completes the proof.
\end{proof}

Substituting the estimates from \Cref{lem:flow-momentum-work,lem:flow-envelope-cross} into the moving target Bregman identity shows that the $R(t)^L$ contribution from the potential increment is canceled by the corresponding cross term.  
The next lemma gives the resulting estimate after normalization by $R(t)$.
\begin{appendixlemma}\label{lem:flow-move-target-bregman}
Assume that \Cref{ass:loss,ass:base-potential,ass:data_separation,ass:data_bound} hold.  Let $(\theta,m):[0,\infty)\to\R^d\times\R^d$ be any global $C^1$ dual solution of \eqref{eq:main-flow} with finite initial value $(\theta(0),m(0))$.
Then
\begin{equation}\label{eq:flow-envelope-rate}
        \Dpsi\left(u,\frac{w(t)}{R(t)}\right)
        =O\left(\frac{\Lambda_L(t)}{R(t)}\right).
\end{equation}
\end{appendixlemma}

\begin{proof}
We first show the upper bound for the Bregman divergence between $\frac{v(T)}{R(T)}$ and $\frac{w(T)}{R(T)}$.
By the definition of Bregman divergence, we have
\begin{align*}
        \frac\dd{\dd t}\Dpsi(v(t),w(t)) &= \frac\dd{\dd t}\psi(v(t))-\frac\dd{\dd t}\psi(w(t))-\frac\dd{\dd t}\ip{\theta(t)}{v(t)-w(t)}\\
        &=\ip{\nabla\psi(v(t))}{\dot v(t)}-\ip{\nabla\psi(w(t))}{\dot w(t)}-\ip{\dot\theta(t)}{v(t)-w(t)}-\ip{\theta(t)}{\dot v(t)-\dot w(t)}\\
        &=\ip{\nabla\psi(v(t))-\theta(t)}{\dot v(t)}-\ip{\dot\theta(t)}{v(t)-w(t)}\\
        &=\ip{\nabla\psi(v(t))-\theta(t)}{\dot v(t)}+\ip{m(t)}{v(t)-w(t)}.
\end{align*}
We integrate the above identity from $0$ to $T$:
\begin{align}\label{eq:flow-readable-D-telescope}
        \Dpsi(v(T),w(T))
        &=\Dpsi(v(0),w(0))+\int_0^T\ip{\nabla\psi(v(t))-\theta(t)}{\dot v(t)}\dd t
        +\int_0^T\ip{m(t)}{v(t)-w(t)}\dd t\nonumber\\
        &=\Dpsi(v(0),w(0))+\int_0^T\ip{\nabla\psi(v(t))}{\dot v(t)}\dd t
        -\int_0^T\ip{\theta(t)}{\dot v(t)}\dd t\nonumber\\
        &+\int_0^T\ip{m(t)}{v(t)-w(t)}\dd t.
\end{align}
For the second term in RHS of \eqref{eq:flow-readable-D-telescope}, we have
\begin{equation}\label{eq:flow-readable-D-telescope-psi}
        \int_0^T\ip{\nabla\psi(v(t))}{\dot v(t)}\dd t=\int_0^T\frac\dd{\dd t}\psi(v(t))\dd t=(R(T)+\lambda)^L+O(1),
\end{equation}
where the last equality follows from the fact that $\psi((R(t)+\lambda)u)=(R(t)+\lambda)^L$ for all $t$.
For the third term in RHS of \eqref{eq:flow-readable-D-telescope}, by \Cref{lem:flow-envelope-cross}, we have
\begin{equation}\label{eq:flow-readable-D-telescope-cross}
        -\int_0^T\ip{\theta(t)}{\dot v(t)}\dd t
        \le -R(T)^L+O(R(T)^{L-1}\Lambda_L(T)).
\end{equation}
For the fourth term in RHS of \eqref{eq:flow-readable-D-telescope}, by \Cref{lem:flow-momentum-work}, we have
\begin{equation}\label{eq:flow-readable-D-telescope-momentum}
        \int_0^T\ip{m(t)}{v(t)-w(t)}\dd t=O(R(T)).
\end{equation}

Combining the bounds \eqref{eq:flow-readable-D-telescope-psi},
\eqref{eq:flow-readable-D-telescope-cross}, and
\eqref{eq:flow-readable-D-telescope-momentum}, we have
\begin{align}
        \Dpsi(v(T),w(T))
        &\le (R(T)+\lambda)^L-R(T)^L
        +O(R(T)^{L-1}\Lambda_L(T))\nonumber\\
        &=O(R(T)^{L-1})+O(R(T)^{L-1}\Lambda_L(T))\nonumber\\
        &=O(R(T)^{L-1}\Lambda_L(T)),
        \label{eq:flow-readable-D-telescope-final}
\end{align}
Here $(R(T)+\lambda)^L-R(T)^L=O(R(T)^{L-1})$ follows from the mean value
theorem applied to $x\mapsto x^L$, since $\lambda$ is fixed.
By (i) in \Cref{lem:app-bregman-identities}, we have
\begin{equation}\label{eq:flow-readable-D-telescope-final-2}
        \Dpsi\left(\left(1+\frac\lambda{R(T)}\right)u,\frac{w(T)}{R(T)}\right)=\frac{\Dpsi(v(T),w(T))}{R(T)^{L}}=O\left(\frac{\Lambda_L(T)}{R(T)}\right).
\end{equation}
Set
$$
        x_T:=\left(1+\frac{\lambda}{R(T)}\right)u,
        \qquad
        z_T:=\frac{w(T)}{R(T)},
        \qquad
        \delta_T:=\frac{\Lambda_L(T)}{R(T)}.
$$
We next remove the scalar factor in the first argument of
\eqref{eq:flow-readable-D-telescope-final-2}.  
Since $\psinorm{z_T}=r(T)/R(T)\le1$, $R(T)\to\infty$, and $x_T\to u$, the pairs $(x_T,z_T)$ stay in a fixed compact set.  
On this compact set, $(x,z)\mapsto\Dpsi(x,z)$ is Lipschitz in $x$.  
Therefore
\begin{equation}\label{eq:flow-readable-D-telescope-final-3}
        \Dpsi(u,z_T)
        \le
        \Dpsi(x_T,z_T)+C\psinorm{x_T-u}
        =
        O(\delta_T),
\end{equation}
where the last bound follows from \eqref{eq:flow-readable-D-telescope-final-2}
and $\psinorm{x_T-u}=O(R(T)^{-1})=O(\delta_T)$.
This completes the proof.
\end{proof}

\begin{proof}[Proof of \Cref{thm:flow}]
Let
$$
        x_T:=\left(1+\frac{\lambda}{R(T)}\right)u,
        \qquad
        z_T:=\frac{w(T)}{R(T)},
        \qquad
        \delta_T:=\frac{\Lambda_L(T)}{R(T)}.
$$
Since $\delta_T\to0$, and $\Dpsi(u,z)=0$ iff $z=u$, we have
$$
        z_T=\frac{w(T)}{R(T)}\to u .
$$
Define
$$
        \alpha_T:=\frac{r(T)}{R(T)}=\psinorm{z_T}.
$$
Taking $\psi$-norms in $z_T\to u$ gives
$$
        \alpha_T=\psinorm{z_T}\to\psinorm{u}=1.
$$
Hence, we have
\begin{equation}\label{eq:flow-conv-2}
        \frac{w(T)}{r(T)}
        =
        \frac{z_T}{\alpha_T}
        \to u.
\end{equation}
Since $\psi$ is $C^2(\R^d\setminus\{0\})$ and $\nabla^2\psi(u)\succ0$, by (iii) in \Cref{lem:app-bregman-identities} and the equivalence of norms on finite-dimensional space, $\Dpsi(u,z)$ is locally equivalent to $\psinorm{z-u}^2$ around $u$, i.e., there exist a neighborhood $U$ of $u$ and constants $c,C>0$ such that, for all $z\in U$,
\begin{equation}\label{eq:flow-conv-3}
        c\psinorm{z-u}^2\le \Dpsi(u,z)\le C\psinorm{z-u}^2.
\end{equation}
Since $z_T\to u$, we have $z_T\in U$ for all sufficiently large $T$.  
By \Cref{lem:flow-move-target-bregman} and \eqref{eq:flow-conv-3}, we obtain
\begin{equation}\label{eq:flow-conv-4}
        \psinorm{z_T-u}=O(\delta_T^{1/2}).
\end{equation}
Moreover, we have
\begin{equation}\label{eq:flow-conv-5}
        \psinorm{\frac{w(T)}{r(T)}-u}
        =
        \psinorm{\frac{z_T}{\alpha_T}-u}
        \le
        \frac{1}{\alpha_T}\psinorm{z_T-u}
        +\left|\frac{1}{\alpha_T}-1\right|\psinorm{u}
        =
        O(\delta_T^{1/2}),
\end{equation}
where the first inequality follows from the triangle inequality, and the last equality follows from \eqref{eq:flow-conv-4}, $|\alpha_T-1|=|\psinorm{z_T}-\psinorm{u}|\leq\psinorm{z_T-u}$ and $\alpha_T\ge\frac{1}{2}$ for all sufficiently large $T$.
We use the local equivalence \eqref{eq:flow-conv-3} again to obtain the upper bound for the Bregman divergence between $\frac{w(T)}{r(T)}$ and $u$:
\begin{equation}\label{eq:flow-conv-6}
        \Dpsi\left(u,\frac{w(T)}{r(T)}\right)
        \le
        C\psinorm{\frac{w(T)}{r(T)}-u}^2
        =
        O(\delta_T)
        =
        O\left(\frac{\Lambda_L(T)}{R(T)}\right).
\end{equation}
Moreover, by the definition of maximum margin, we have
\begin{align}
        0
        &\le
        \widehat\gamma-\min_i \left\langle a_i,\frac{w(T)}{r(T)}\right\rangle
        \nonumber\\
        &=
        \min_i\ip{a_i}{u}
        -
        \min_i \left\langle a_i,\frac{w(T)}{r(T)}\right\rangle
        \nonumber\\
        &\le
        \max_i
        \left|
        \left\langle a_i,u-\frac{w(T)}{r(T)}\right\rangle
        \right|
        \nonumber\\
        &\le
        C_X\psinorm{u-\frac{w(T)}{r(T)}}
        =
        O(\delta_T^{1/2}),\label{eq:flow-conv-7}
\end{align}
where the second inequality follows from the inequality $\min_i p_i-\min_i q_i\le \max_i |p_i-q_i|$, and the last inequality
follows from \Cref{ass:data_bound} and \eqref{eq:flow-conv-5}.
Substituting $R(T)=\Theta(T^{1/(L-1)})$ into \eqref{eq:flow-conv-6} and \eqref{eq:flow-conv-7} gives the desired bounds.
\end{proof}

\section{Implicit bias of normalized momentum mirror descent}
\label{app:mirror-descent-implicit-bias}

The following lemma determines the growth of the cumulative stepsize $S_t$ and shows that the sum of squared stepsizes satisfies $Q_t=o(S_t)$.  
It also establishes the weighted bounds $\sum_{s<t}\frac{\eta_s}{1+S_s}=O(\log(e+S_t))$ and $\sum_{s<t}\frac{\eta_s^2}{1+S_s}=O(1)$, which control the variation term, and the second order Taylor and Bregman remainder terms, respectively.
\begin{appendixlemma}\label{lem:disc-cumulative-time}
Assume \Cref{ass:poly-stepsize} holds.  
Let
$$
        S_t:=\sum_{s<t}\eta_s,
        \qquad
        Q_t:=\sum_{s<t}\eta_s^2.
$$
Then $\lim_{t\to\infty}S_t=\infty$, $Q_t=o(S_t)$, and
$$
        S_t=
        \begin{cases}
        \Theta(t^{1-a}), & 0<a<1,\\
        \Theta(\log(e+t)), & a=1.
        \end{cases}
$$
Moreover,
$$
        \sum_{s<t}\frac{\eta_s}{1+S_s}
        =O(\log(e+S_t)),
        \qquad
        \sum_{s<t}\frac{\eta_s^2}{1+S_s}
        =O(1).
$$
\end{appendixlemma}

\begin{proof}
We first show that $S_t$ diverges.  Since $0<a\le1$, we have
$$
        \eta_s=\eta_0(s+t_0)^{-a}
        \ge \eta_0(s+t_0)^{-1}.
$$
Therefore $S_t\ge \eta_0\sum_{s<t}(s+t_0)^{-1}\to\infty$ by the
divergence of the harmonic series.
The sharper asymptotic estimate for $S_t$ follows from the integral comparison for the decreasing function $x\mapsto (x+t_0)^{-a}$:
$$
        \sum_{s<t}(s+t_0)^{-a}
        =
        \begin{cases}
        \Theta(t^{1-a}), & 0<a<1,\\
        \Theta(\log(e+t)), & a=1.
        \end{cases}
$$
Multiplying by $\eta_0$ gives the displayed estimate for $S_t$.

Next we prove $Q_t=o(S_t)$.  
Fix $\varepsilon>0$.  
Since $\eta_s\to0$ as $s\to\infty$, there exists $s_0$ such that $\eta_s\le\varepsilon/2$ for every $s\ge s_0$.  
For $t>s_0$, we write
$$
        Q_t
        =
        \sum_{s<s_0}\eta_s^2+\sum_{s_0\le s<t}\eta_s^2.
$$
The first sum is a fixed finite constant, i.e., $C_0:=\sum_{s<s_0}\eta_s^2<\infty$.
For the second sum, we have $\eta_s^2\le\varepsilon\eta_s$ whenever $s\ge s_0$.
Therefore, we obtain
$$
        Q_t
        \le
        C_0+\frac{\varepsilon}{2}\sum_{s_0\le s<t}\eta_s
        \le C_0+\frac{\varepsilon}{2} S_t.
$$
Dividing by $S_t$ gives
$$
        0\le \frac{Q_t}{S_t}
        \le \frac{C_0}{S_t}+\frac{\varepsilon}{2}.
$$
Since $S_t\to\infty$ as $t\to\infty$, we can take a sufficiently large $t$ such that $C_0/S_t\le\frac{\varepsilon}{2}$.  
Hence, we have $Q_t/S_t\le\varepsilon$.
As $\varepsilon>0$ is arbitrary, we have $Q_t/S_t\to0$, i.e., $Q_t=o(S_t)$.

We now prove the upper bound for $\sum_{s<t}\frac{\eta_s}{1+S_s}$.
Let $x_s:=\eta_s/(1+S_s)$.   
Since $x_s\to0$ as $s\to\infty$, there exists $s_0$ such that $x_s\le1$ for all $s\ge s_0$, and hence $x_s\le2\log(1+x_s)$.  
Then we obtain
\begin{align*}
        \sum_{s<t}\frac{\eta_s}{1+S_s}
        &\le O(1)+2\sum_{s_0\le s<t}
        \log\left(1+\frac{\eta_s}{1+S_s}\right)\\
        &=O(1)+2\sum_{s_0\le s<t}
        \log\left(\frac{1+S_{s+1}}{1+S_s}\right)\\
        &=O(1)+2\log\left(\frac{1+S_t}{1+S_{s_0}}\right)
        =O(\log(e+S_t)).
\end{align*}

It remains to prove that $\sum_{s<t}\frac{\eta_s^2}{1+S_s}=O(1)$.  
If $0<a<1$, then we have
$$
        \frac{\eta_s^2}{1+S_s}
        =
        O\left(\frac{s^{-2a}}{s^{1-a}}\right)
        =O(s^{-1-a}),
$$
which implies that $\sum_{s<t}\eta_s^2/(1+S_s)=O(1)$ since $1+a>1$. 
If $a=1$, then $\eta_s=O(s^{-1})$ and $1+S_s\ge1$, so
$$
        \frac{\eta_s^2}{1+S_s}=O(s^{-2}),
$$
which also implies that $\sum_{s<t}\eta_s^2/(1+S_s)=O(1)$.
Therefore, we have $\sum_{s<t}\frac{\eta_s^2}{1+S_s}=O(1)$ for every $0<a\le1$.
\end{proof}

\subsection{Proof of the normalized momentum mirror descent theorem}
In this subsection, we prove the directional and margin convergence bounds for 
NMMD stated in \Cref{thm:descent-fixedbeta}.
\label{app:descent-proof}
\begin{appendixlemma}\label{lem:disc-growth}
Assume that \Cref{ass:loss,ass:base-potential,ass:data_separation,ass:data_bound,ass:poly-stepsize} hold.  
Let $\{(w_t,m_t,\theta_t)\}$ be generated by the normalized momentum mirror descent iteration \eqref{eq:momentum-mirror-descent}.
Set
$$
        r_t:=\psinorm{w_t},
        \qquad
        R_t:=\max_{0\le k\le t}r_k.
$$
Then
$$
        \dualnorm{m_t}=O(1),
        \qquad
        \dualnorm{\theta_t}=\Theta(S_t),
        \qquad
        r_t=\Theta(S_t^{1/(L-1)}),
        \qquad
        R_t=\Theta(S_t^{1/(L-1)}).
$$
Furthermore,
$$
        \psinorm{w_{t+1}-w_t}
        =O\left(\eta_t(1+S_t)^{-\frac{L-2}{L-1}}\right),
$$
and
\begin{align*}
        D_t:=\Dpsi(w_t,w_{t+1})
        =O\left(\eta_t^2(1+S_t)^{-\frac{L-2}{L-1}}\right)
        =O(\eta_t^2),\qquad \sum_{s<t}D_s&=O(Q_t).
\end{align*}
\end{appendixlemma}

\begin{proof}
Unrolling the momentum recursion gives the explicit formula for $m_t$:
\begin{equation}\label{eq:disc-m-explicit}
        m_t=(1-\beta)\sum_{k=0}^{t}\beta^{t-k}b_k.
\end{equation}
Since $\dualnorm{b_k}=1$, we have
$$
        \dualnorm{m_t}
        \le (1-\beta)\sum_{k=0}^{t}\beta^{t-k}
        =1-\beta^{t+1}\le1,
$$
where the first inequality follows from the triangle inequality and the second equality follows from the formula for the sum of a geometric series.  
This proves the first bound in the lemma.

By \Cref{lem:flow-signal}, we have $\ip{b_k}{u}\le -c_{\widehat\gamma}<0$.  
Hence, we obtain
$$
        \ip{m_t}{u}
        =(1-\beta)\sum_{k=0}^{t}\beta^{t-k}\ip{b_k}{u}
        \le -c_{\widehat\gamma}(1-\beta^{t+1})<0.
$$
For a sufficiently large $T$, we have $\beta^{t+1}\le\frac{1}{2}$ when $t\ge T$, so
\begin{equation}\label{eq:disc-momentum-signal}
        \ip{m_t}{u}\le -c_{\widehat\gamma}(1-\frac{1}{2})=-\frac{c_{\widehat\gamma}}{2}.
\end{equation}
Unrolling the update for $\theta_t$ gives:
\begin{equation}\label{eq:disc-theta-explicit}
        \theta_t=\theta_0-\sum_{s<t}\eta_sm_s.
\end{equation}
Combining \eqref{eq:disc-momentum-signal} with \eqref{eq:disc-theta-explicit}, we derive the lower bound for $\ip{\theta_t}{u}$:
\begin{align*}
        \ip{\theta_t}{u}
        =&\ip{\theta_0}{u}-\sum_{s<t}\eta_s\ip{m_s}{u}\\
        \ge& \ip{\theta_0}{u}-\sum_{T\le s<t}\eta_s\ip{m_s}{u}\\
        \ge& \ip{\theta_0}{u}+\frac{c_{\widehat\gamma}}2\sum_{T\le s<t}\eta_s
        =\Omega(S_t),
\end{align*}
which implies that $\dualnorm{\theta_t}=\Omega(S_t)$.
Conversely, the triangle inequality and the explicit formula for $\theta_t$ \eqref{eq:disc-theta-explicit} give the upper bound
$$
        \dualnorm{\theta_t}
        \le \dualnorm{\theta_0}+\sum_{s<t}\eta_s\dualnorm{m_s}
        =O(S_t).
$$
Thus $\dualnorm{\theta_t}=\Theta(S_t)$.  
By (vi) in \Cref{lem:app-smoothed-conjugate}, it is straightforward to show that $r_t=\Theta(\dualnorm{\theta_t}^{1/(L-1)})= \Theta(S_t^{1/(L-1)})$.
Next, we show that $R_t=\Theta(S_t^{1/(L-1)})$.
Since $R_t\ge r_t$, this gives the lower bound $R_t=\Omega(S_t^{1/(L-1)})$.  
Conversely, there exists a sufficiently large $T$ such that we have $r_s\le C S_s^{1/(L-1)}$ for all $s\ge T$.
Therefore, the upper bound for $R_t$ is
$$
        R_t=\max_{0\le s\le t}r_s
        =\max\left\{\max_{0\le s<T}r_s,\max_{T\le s\le t}r_s\right\}
        \le\max_{0\le s<T}r_s+C\max_{T\le s\le t} S_s^{1/(L-1)}
        =O(S_t^{1/(L-1)}).
$$
Hence $R_t=\Theta(S_t^{1/(L-1)})$.

We next prove the upper bound for $\psinorm{w_{t+1}-w_t}$ and $D_t$.
Let 
$$
        \Delta_t:=\theta_{t+1}-\theta_t=-\eta_t m_t,\qquad 
        \zeta_t(s):=\theta_t+s\Delta_t,\qquad 0\le s\le1.
$$
We have $\dualnorm{\Delta_t}=\eta_t\dualnorm{m_t}=O(\eta_t)$.
Since $\eta_t/(1+S_t)\to0$, there exists a sufficiently large $T$ such that,
for all $s\in[0,1]$ and all $t\ge T$,
$$
        \dualnorm{\zeta_t(s)}\ge \dualnorm{\theta_t}-\dualnorm{\Delta_t}
        \ge cS_t-C\eta_t
        \ge C'(1+S_t)>0.
$$
Hence $\zeta_t(s)\ne0$ on the whole segment.  
Since $\psi^*\in C^2(\R^d\setminus\{0\})$, the fundamental theorem of calculus gives
\begin{align*}
        \psinorm{w_{t+1}-w_t}
        &=\psinorm{\nabla\psi^*(\zeta_t(1))-\nabla\psi^*(\zeta_t(0))} \\
        &\le \int_0^1
        \psinorm{\nabla^2\psi^*(\zeta_t(s))\Delta_t}\dd s \\
        &\le C\eta_t(1+S_t)^{-\frac{L-2}{L-1}},
\end{align*}
where the last inequality follows from \Cref{lem:smoothing-verification} and the fact that $\dualnorm{\Delta_t}=O(\eta_t)$ and $\dualnorm{\zeta_t(s)}\ge C'(1+S_t)$ uniformly in $s\in[0,1]$.
This proves $\psinorm{w_{t+1}-w_t}$ is $O(\eta_t(1+S_t)^{-\frac{L-2}{L-1}})$.

For the Bregman step $D_t$, we have
\begin{align*}
        D_t
        &=D_{\psi^*}(\theta_{t+1},\theta_t)\\
        &=\psi^*(\theta_{t+1})-\psi^*(\theta_t)-\ip{\nabla\psi^*(\theta_t)}{\theta_{t+1}-\theta_t}\\
        &=\int_0^1(1-s)\ip{\Delta_t}{\nabla^2\psi^*(\zeta_t(s))\Delta_t}\dd s\\
        &\le C\dualnorm{\Delta_t}^2\int_0^1(1-s)(1+\dualnorm{\zeta_t(s)})^{-\frac{L-2}{L-1}}\dd s\\
        &\le C\eta_t^2(1+S_t)^{-\frac{L-2}{L-1}},
\end{align*}
where the first equality follows from (vi) in \Cref{lem:app-bregman-identities}, the third equality follows from Taylor expansion, the first inequality follows from \Cref{lem:smoothing-verification} and the last inequality follows from the fact that $\dualnorm{\Delta_t}=O(\eta_t)$ and $\dualnorm{\zeta_t(s)}\ge C'(1+S_t)$ uniformly in $s\in[0,1]$.
Since $(1+S_t)^{-\frac{L-2}{L-1}}\leq 1$, we have $D_t\le C\eta_t^2$.
Finally, it is straightforward to verify that $\sum_{s<t}D_s=O(Q_t)$ by the upper bound for $D_t$ and the definition of $Q_t$.
\end{proof}

Next, \Cref{lem:disc-one-step} combines the Bregman identity for one iteration with the ray comparison in \Cref{lem:ray-comparison}.  
Since the contribution of $b_t$ is non-positive, this gives an upper bound for $\Dpsi(v_t,w_{t+1})-\Dpsi(v_t,w_t)$ in terms of $D_t$ and the correction involving $m_t-m_{t-1}$.

\begin{appendixlemma}\label{lem:disc-one-step}
Assume that \Cref{ass:loss,ass:base-potential,ass:data_separation,ass:data_bound,ass:poly-stepsize} hold.  
Let $\{(w_t,m_t,\theta_t)\}$ be generated by the normalized momentum mirror descent iteration \eqref{eq:momentum-mirror-descent}.
Define $v_t:=(R_t+\lambda)u$, where $\lambda$ is the constant from \Cref{lem:ray-comparison}.  
Then there exists $T_0$ such that for all $t\ge T_0$,
\begin{equation}\label{eq:disc-one-step}
        \Dpsi(v_t,w_{t+1})
        \le \Dpsi(v_t,w_t)+D_t
        -\lambda_\beta\eta_t\ip{m_t-m_{t-1}}{v_t-w_t},
\end{equation}
where $\lambda_\beta=\frac{\beta}{1-\beta}$.
\end{appendixlemma}

\begin{proof}
we can derive the desired equality as follows:
\begin{align}
        \Dpsi(v_t,w_{t+1})
        &=\Dpsi(v_t,w_t)+\Dpsi(w_t,w_{t+1})-
        \ip{\theta_{t+1}-\theta_t}{v_t-w_t} \nonumber\\
        &=\Dpsi(v_t,w_t)+D_t+\eta_t\ip{m_t}{v_t-w_t}\nonumber\\
        &=\Dpsi(v_t,w_t)+D_t+\eta_t\ip{b_t-\lambda_\beta(m_t-m_{t-1})}{v_t-w_t},\label{eq:disc-one-step-proof}
\end{align}
where the first equality follows from (v) in \Cref{lem:app-bregman-identities}, 
the second equality follows from the update $\theta_{t+1}-\theta_t=-\eta_t m_t$, 
and the third equality follows from the momentum identity $m_t=b_t-\lambda_\beta(m_t-m_{t-1})$.  
By \Cref{lem:disc-growth}, we have $r_t\to\infty$ as $t\to\infty$.  
Hence, there exists $T_0$ such that for all $t\ge T_0$, we have $r_t\ge r_0$, where $r_0$ is the constant in \Cref{lem:ray-comparison}.  
Moreover,  Applying \Cref{lem:ray-comparison} with $w=w_t$ and $c=R_t+\lambda$, we obtain
$$
        \ip{b_t}{v_t-w_t}\le0,
$$
which proves $\Dpsi(v_t,w_{t+1})\le \Dpsi(v_t,w_t)+D_t-\lambda_\beta\eta_t\ip{m_t-m_{t-1}}{v_t-w_t}$ for all $t\ge T_0$.
\end{proof}

\Cref{lem:disc-momentum-work} applies summation by parts to the correction term in \Cref{lem:disc-one-step} and bounds its cumulative contribution by $O(R_T+Q_T+\eta_T R_T)$.

\begin{appendixlemma}\label{lem:disc-momentum-work}
Assume that \Cref{ass:loss,ass:base-potential,ass:data_separation,ass:data_bound,ass:poly-stepsize} hold.  
Let $\{(w_t,m_t,\theta_t)\}$ be generated by the normalized momentum mirror descent iteration \eqref{eq:momentum-mirror-descent}.
Define $v_t:=(R_t+\lambda)u$ and $A_t:=v_t-w_t$.  
Then
\begin{equation}\label{eq:disc-momentum-work}
        -\lambda_\beta\sum_{t<T}\eta_t\ip{m_t-m_{t-1}}{A_t}
        =O(R_T+Q_T+\eta_T R_T).
\end{equation}
\end{appendixlemma}

\begin{proof}
In the analysis below, we may discard finitely many terms without changing any asymptotic bound.  
Indeed, every fixed finite terms contributes only an $O(1)$ term, which is absorbed into the estimates below. 
For simplicity, we still write the sums with lower limit $0$.

We omit $\lambda_\beta$ in the analysis below since it is a fixed constant.
A direct rearrangement gives
\begin{align*}
        -\sum_{t<T}\eta_t\ip{m_t-m_{t-1}}{A_t}
        =\underbrace{-\ip{m_{T-1}}{\eta_{T-1}A_{T-1}}}_{B_1}
        +\ip{m_{-1}}{\eta_0A_0}
        +\underbrace{\sum_{t=0}^{T-2}\ip{m_t}{\eta_{t+1}A_{t+1}-\eta_tA_t}}_{B_2}.
\end{align*}
Since $m_{-1}=0$, it remains to bound $B_1$ and $B_2$.
For the term $B_1$, we have $\dualnorm{m_t}=O(1)$ by \Cref{lem:disc-growth}, and
\begin{equation}\label{eq:disc-A-bound}
        \psinorm{A_{T-1}}
        \le (R_{T-1}+\lambda)\psinorm{u}+\psinorm{w_{T-1}}
        =O(R_T).
\end{equation}
Then we obtain
\begin{equation}\label{eq:disc-B1-bound}
        B_1
        \le \eta_{T-1}\dualnorm{m_{T-1}}\psinorm{A_{T-1}}
        =O(\eta_T R_T).
\end{equation}
For the term $B_2$, we have
\begin{align*}
        B_2&\le C\sum_{t=0}^{T-2}\psinorm{\eta_{t+1}A_{t+1}-\eta_tA_t}\\
        &\le C\sum_{t=0}^{T-2}\left(|\eta_{t+1}-\eta_t|\,\psinorm{A_{t+1}}+\eta_t\psinorm{A_{t+1}-A_t}\right) \\
        &= C\underbrace{\sum_{t=0}^{T-2}(\eta_{t}-\eta_{t+1})\,\psinorm{A_{t+1}}}_{B_{2,1}}+C\underbrace{\sum_{t=0}^{T-2}\eta_t\psinorm{A_{t+1}-A_t}}_{B_{2,2}},
\end{align*}
where the first inequality follows from $\dualnorm{m_t}=O(1)$ and the second inequality follows from the triangle inequality.
Starting with the term $B_{2,1}$, we obtain
\begin{align*}
        B_{2,1}
        &\le C\sum_{t=0}^{T-2}(\eta_{t}-\eta_{t+1})R_{t+1}\\
        &\le C\sum_{t=0}^{T-2}(\eta_{t}-\eta_{t+1})R_{T}\\
        &=C\eta_0R_T-C\eta_{T-1}R_T
        =O(R_T),
\end{align*}
where the first inequality follows from \eqref{eq:disc-A-bound} and the second inequality follows from the non-decreasing property of $R_t$.

For the term $B_{2,2}$, we first bound $\psinorm{A_{t+1}-A_t}$ as follows:
\begin{align*}
        \psinorm{A_{t+1}-A_t}
        &\le \psinorm{w_{t+1}-w_t}+\psinorm{v_{t+1}-v_t} \\
        &\le \psinorm{w_{t+1}-w_t}+(R_{t+1}-R_t),
\end{align*}
where the second inequality follows from the definition of $v_t$ and $\psinorm{u}=1$.
Then we have
\begin{align*}
        B_{2,2}
        &\le \sum_{t=0}^{T-2}\eta_t\psinorm{w_{t+1}-w_t}+\sum_{t=0}^{T-2}\eta_t(R_{t+1}-R_t) \\
        &\le C\sum_{t=0}^{T-2}\eta^2_t(1+S_t)^{-\frac{L-2}{L-1}}+\eta_0\sum_{t=0}^{T-2}(R_{t+1}-R_t) \\
        &\le C\sum_{t=0}^{T-2}\eta^2_t+\eta_0 R_{T-1} \\
        &=O(Q_T+R_T),
\end{align*}
where the second inequality follows from the upper bound for $\psinorm{w_{t+1}-w_t}$ in \Cref{lem:disc-growth} and the decreasing property of $\eta_t$, and the last inequality follows from $(1+S_t)^{-\frac{L-2}{L-1}}\le 1$.
Combining the bounds for $B_{2,1}$ and $B_{2,2}$ gives $B_2=O(R_T+Q_T)$.
Combining the bounds for $B_1$ and $B_2$ gives the desired bound for $-\lambda_\beta\sum_{t<T}\eta_t\ip{m_t-m_{t-1}}{A_t}$.
\end{proof}

\Cref{lem:disc-h-lower} proves the lower bound of $h_t$, which is the discrete counterpart of the estimate for $h(t)=\ip{\theta(t)}{u}$ derived in the proof of \Cref{lem:flow-envelope-cross}. 

\begin{appendixlemma}\label{lem:disc-h-lower}
Assume that \Cref{ass:loss,ass:base-potential,ass:data_separation,ass:data_bound,ass:poly-stepsize} hold.  
Let $\{(w_t,m_t,\theta_t)\}$ be generated by the normalized momentum mirror descent iteration \eqref{eq:momentum-mirror-descent}.
Define $h_t:=\ip{\theta_t}{u}$ and $r_t:=\psinorm{w_t}$.  
Then there exists $T_0$ such that for all $t\ge T_0$,
\begin{equation}\label{eq:h-lower-disc}
        h_t\ge L r_t^{L-1}-C r_t^{L-2}\Lambda_L(S_t)-C.
\end{equation}
\end{appendixlemma}

\begin{proof}
In the analysis below, we may discard finitely many terms without changing any asymptotic bound.  
Indeed, every fixed finite terms contributes only an $O(1)$ term, which is absorbed into the estimates below. 
For simplicity, we still write the sums with lower limit $0$.

This argument is the discrete-time form corresponding to the continuous-time lower-bound estimate for $h(t)=\ip{\theta(t)}{u}$ in \Cref{lem:flow-envelope-cross}.  
The quantity $h_t$ is obtained by summing one-step lower bounds for the increments $h_{s+1}-h_s$.  
We therefore first derive a lower bound for $h_{s+1}-h_s$:
\begin{align}
        h_{t+1}-h_t
        &=-\eta_t\ip{m_t}{u} \nonumber\\
        &=-\eta_t\ip{b_t-\lambda_\beta(m_t-m_{t-1})}{u} \nonumber\\
        &\ge -\frac{\eta_t\ip{b_t}{w_t}}{r_t+\lambda}
        +\lambda_\beta\eta_t\ip{m_t-m_{t-1}}{u},\label{eq:disc-h-increment-0}
\end{align}
where the first equality follows from the update $\theta_{t+1}-\theta_t=-\eta_t m_t$, the second equality follows from the momentum identity $m_t=b_t-\lambda_\beta(m_t-m_{t-1})$, and the last inequality follows from $r_t\to\infty$ as $t\to\infty$ and \Cref{lem:ray-comparison} with $w=w_t$ and $c=r_t+\lambda$.
We next rewrite $-\eta_t\ip{b_t}{w_t}$ in terms of $r_t$ and $r_{t+1}$: 
\begin{align}
        -\eta_t\ip{b_t}{w_t}
        &=-\eta_t\ip{m_t+\lambda_\beta(m_t-m_{t-1})}{w_t}\nonumber\\
        &=\ip{\theta_{t+1}-\theta_t}{w_t}-\lambda_\beta\eta_t\ip{m_t-m_{t-1}}{w_t}\nonumber\\
        &=(L-1)(\psi(w_{t+1})-\psi(w_t))-D_t-\lambda_\beta\eta_t\ip{m_t-m_{t-1}}{w_t}\nonumber\\
        &=(L-1)(r_{t+1}^L-r_t^L)-D_t-\lambda_\beta\eta_t\ip{m_t-m_{t-1}}{w_t},\label{eq:disc-h-increment-1}
\end{align}
where the first equality follows from the momentum identity $m_t=b_t-\lambda_\beta(m_t-m_{t-1})$, 
the second equality follows from the update $\theta_{t+1}-\theta_t=-\eta_t m_t$, 
the third equality follows from the definition of $D_t$ and (iii) in \Cref{lem:app-smoothed-conjugate},
and the last equality follows from the fact that $\psi(w_t)=r_t^L$ by (iii) in \Cref{lem:app-smoothed-potential-properties}.

Combining \eqref{eq:disc-h-increment-1} with \eqref{eq:disc-h-increment-0}, we obtain
\begin{equation}\label{eq:disc-readable-h-increment}
        h_{t+1}-h_t
        \ge\underbrace{\frac{(L-1)(r_{t+1}^L-r_t^L)-D_t}{r_t+\lambda}}_{\clubsuit_{t,1}}-\lambda_\beta\underbrace{\eta_t\ip{m_t-m_{t-1}}{\frac{w_t}{r_t+\lambda}-u}}_{\clubsuit_{t,2}}.
\end{equation}
We first analyze the term $\clubsuit_{t,1}$.
Define
$$      \clubsuit_{t,1,1}:=\frac{(L-1)(r_{t+1}^L-r_t^L)}{r_t+\lambda}\qquad
        \clubsuit_{t,1,2}:=-\frac{D_t}{r_t+\lambda}\qquad
        G(r):=\int_1^r\frac{L(L-1)s^{L-1}}{s+\lambda}\dd s .
$$
Then, by direct computation, we have
\begin{equation}\label{eq:disc-readable-G-asymp}
        G(r)
        =\int_1^r L(L-1) s^{L-2}\dd s -\int_1^r\frac{L(L-1)\lambda s^{L-2}}{s+\lambda}\dd s
        \ge L r^{L-1}-C r^{L-2}\Lambda_L(r)-C.
\end{equation}
Let $\delta_t:=r_{t+1}-r_t$.  
By \Cref{lem:disc-growth}, we have
$$
        |\delta_t|\le \psinorm{w_{t+1}-w_t}
        = O(\eta_t(1+S_t)^{-\frac{L-2}{L-1}}),
        \qquad
        r_t=\Theta((1+S_t)^{1/(L-1)}).
$$
Hence, we obtain
$$
        \frac{|\delta_t|}{1+r_t}=O\left(\frac{\eta_t}{1+S_t}\right)\to 0.
$$
We can therefore choose a sufficiently large $T$ such that for all $t\ge T$, we have $|\delta_t|\le (1+r_t)/2$.
Then for all $s\in[0,1]$, we define $\xi_t(s):=r_t+s\delta_t$ and obtain
$$
        \frac{1+r_t}{2}
        \le
        1+\xi_t(s)
        \le
        \frac{3(1+r_t)}{2}.
$$
This allows us to control the Taylor remainders uniformly along the segment from $r_t$ to $r_{t+1}$.
Then, by Taylor expansion, we have
\begin{align*}
        r_{t+1}^L-r_t^L=L r_t^{L-1}\delta_t+O\bigl((1+r_t)^{L-2}\delta_t^2\bigr),
\end{align*}
and therefore
\begin{align}
        \clubsuit_{t,1,1}
        &=\frac{(L-1)L r_t^{L-1}\delta_t}{r_t+\lambda}+O\left((1+r_t)^{L-3}\delta_t^2\right)\nonumber\\
        &=G'(r_t)\delta_t+O\left((1+r_t)^{L-3}\delta_t^2\right).\label{eq:disc-readable-G-derivative}
\end{align}
To derive the bound for $G'(r_t)\delta_t$, we use Taylor expansion again:
\begin{align}\label{eq:disc-readable-G-Taylor}
        G(r_{t+1})-G(r_t)
        =G'(r_t)\delta_t+O\left(\sup_{\xi\in[r_t,r_{t+1}]}|G''(\xi)|\delta_t^2\right).
\end{align}
By direct computation, we have
\begin{align}
        G''(r)&=L(L-1)\frac{(L-1)r^{L-2}(r+\lambda)-r^{L-1}}{(r+\lambda)^2}\nonumber\\
        &=L(L-1)\frac{(L-2)r^{L-1}+(L-1)\lambda r^{L-2}}{(r+\lambda)^2}
        =O((1+r)^{L-3}).\label{eq:disc-readable-G-second-derivative}
\end{align}
Combining \eqref{eq:disc-readable-G-derivative}, \eqref{eq:disc-readable-G-Taylor} with \eqref{eq:disc-readable-G-second-derivative}, we obtain
\begin{align}
        \clubsuit_{t,1,1}
        &\ge G(r_{t+1})-G(r_t)-O\left((1+r_t)^{L-3}\delta_t^2\right)\nonumber\\
        &\ge G(r_{t+1})-G(r_t)-O\left(\frac{\eta^2_t}{1+S_t}\right), \label{eq:disc-readable-G-comparison}
\end{align}
where the last inequality follows from $\delta_t=O(\eta_t(1+S_t)^{-\frac{L-2}{L-1}})$ and the fact that $r_t=\Theta((1+S_t)^{1/(L-1)})$.

Summing $\clubsuit_{s,1,1}$ from 0 time to $t-1$ gives
\begin{align*}
        \sum_{s<t}\clubsuit_{s,1,1}
        &\ge G(r_t)-G(r_0)-O\left(\sum_{s<t}\frac{\eta^2_s}{1+S_s}\right) \\
        &\ge L r_t^{L-1}-C r_t^{L-2}\Lambda_L(r_t)-C,
\end{align*}
where the last inequality follows from \eqref{eq:disc-readable-G-asymp} and  $\sum_{s<t}\frac{\eta^2_s}{1+S_s}=O(1)$ by \Cref{lem:disc-cumulative-time}.

For the term $\clubsuit_{t,1,2}$, we have $D_t=O(\eta_t^2(1+S_t)^{-\frac{L-2}{L-1}})$  and $r_t=\Theta((1+S_t)^{1/(L-1)})$ by \Cref{lem:disc-growth}.  Hence,
\begin{equation}\label{eq:disc-readable-D-term}
        \clubsuit_{t,1,2}
        =-\frac{D_t}{r_t+\lambda}
        =-O\left(\frac{\eta_t^2}{1+S_t}\right).
\end{equation}

By \Cref{lem:disc-cumulative-time}, we have $\sum_{s<t}\clubsuit_{s,1,2}=-O(1)$, and therefore
\begin{equation}\label{eq:disc-readable-radial-sum-final}
        \sum_{s<t}\clubsuit_{s,1}=\sum_{s<t}\clubsuit_{s,1,1}+\sum_{s<t}\clubsuit_{s,1,2}
        \ge L r_t^{L-1}-C r_t^{L-2}\Lambda_L(r_t)-C.
\end{equation}

We next analyze the term $\clubsuit_{t,2}$.
Let
$$
        B_t:=\frac{w_t}{r_t+\lambda}-u.
$$
Then we derive the following bounds for $B_t$ and $B_{t+1}-B_t$:
\begin{equation}\label{eq:disc-readable-B-bound}
        \psinorm{B_t}\leq \frac{r_t}{r_t+\lambda}+\psinorm{u}=O(1),
\end{equation}
and
\begin{align}
        \psinorm{B_{t+1}-B_t}
        &= \psinorm{\frac{w_{t+1}}{r_{t+1}+\lambda}-\frac{w_t}{r_t+\lambda}}\nonumber\\
        &= \psinorm{\frac{w_{t+1}-w_t}{r_{t+1}+\lambda}-\frac{w_t(r_{t+1}-r_t)}{(r_{t+1}+\lambda)(r_t+\lambda)}}\nonumber\\
        &\le \frac{\psinorm{w_{t+1}-w_t}}{r_{t+1}+\lambda}+\frac{r_t|r_{t+1}-r_t|}{(r_{t+1}+\lambda)(r_t+\lambda)}\nonumber\\
        &= O\left(\frac{\eta_t}{1+S_t}\right),\label{eq:disc-readable-B-increment}
\end{align}
where the last inequality follows from $|r_{t+1}-r_t|\le\psinorm{w_{t+1}-w_t}=O(\eta_t(1+S_t)^{-\frac{L-2}{L-1}})$ and the fact that $r_t=\Theta((1+S_t)^{1/(L-1)})$ in \Cref{lem:disc-growth}.
Summing $\clubsuit_{s,2}$ from 0 time to $t-1$ gives
\begin{align}
        \sum_{s<t}\clubsuit_{s,2}
        &=\sum_{s<t}\eta_s\ip{m_s-m_{s-1}}{B_s}\nonumber\\
        &=\ip{m_{t-1}}{\eta_{t-1}B_{t-1}}-\ip{m_{-1}}{\eta_0B_0}-\sum_{s=0}^{t-2}\ip{m_s}{\eta_{s+1}B_{s+1}-\eta_sB_s}\nonumber\\
        &\leq C+C\sum_{s=0}^{t-2}\psinorm{\eta_{s+1}B_{s+1}-\eta_sB_s}\nonumber\\
        &\leq C+C\sum_{s=0}^{t-2}\left(|\eta_{s+1}-\eta_s|\psinorm{B_{s+1}}+\eta_s\psinorm{B_{s+1}-B_s}\right)\nonumber\\
        &=O(1),\label{eq:disc-readable-mom-B}
\end{align}
where the first inequality follows from $\eta_t=O(1)$, $\dualnorm{m_t}=O(1)$ by \Cref{lem:disc-growth} and the bound for $\psinorm{B_t}$ in \eqref{eq:disc-readable-B-bound}, the second inequality follows from the triangle inequality, and the last inequality follows from the bound for $\psinorm{B_t}$ in \eqref{eq:disc-readable-B-bound}, the bound for $\psinorm{B_{t+1}-B_t}$ in \eqref{eq:disc-readable-B-increment}, and the fact that $\sum_{s<t}|\eta_{s+1}-\eta_s|=O(\eta_0)=O(1)$.

Finally, combining \eqref{eq:disc-readable-radial-sum-final} with \eqref{eq:disc-readable-mom-B}, we obtain
\begin{align}
        \sum_{s<t} h_{s+1}-h_s
        &=\sum_{s<t}\clubsuit_{s,1}-\lambda_\beta\sum_{s<t}\clubsuit_{s,2}\nonumber\\
        &\ge L r_t^{L-1}-C r_t^{L-2}\Lambda_L(r_t)-C,
\end{align}
which implies the desired lower bound for $h_t$.
\end{proof}

\Cref{lem:disc-cross} shows that the cross term $\sum_{t<T}\ip{\theta_{t+1}}{v_{t+1}-v_t}$ generated by the movement of $v_t$ is bounded below by $R_T^L-O(R_T^{L-1}\Lambda_L(S_T))$.

\begin{appendixlemma}\label{lem:disc-cross}
Assume that \Cref{ass:loss,ass:base-potential,ass:data_separation,ass:data_bound,ass:poly-stepsize} hold.  
Let $\{(w_t,m_t,\theta_t)\}$ be generated by the normalized momentum mirror descent iteration \eqref{eq:momentum-mirror-descent}.
Define $v_t=(R_t+\lambda)u$.  
Then
\begin{equation}\label{eq:disc-cross}
        \sum_{t<T}\ip{\theta_{t+1}}{v_{t+1}-v_t}
        \ge
        R_T^L
        -O(R_T^{L-1}\Lambda_L(S_T)).
\end{equation}
\end{appendixlemma}

\begin{proof}
In the analysis below, we may discard finitely many terms without changing any asymptotic bound.  
Indeed, every fixed finite terms contributes only an $O(1)$ term, which is absorbed into the estimates below. 
For simplicity, we still write the sums with lower limit $0$.

Since $v_{t+1}-v_t=(R_{t+1}-R_t)u$, we have
\begin{equation}\label{eq:disc-cross-1}
        \sum_{t<T}\ip{\theta_{t+1}}{v_{t+1}-v_t}
        =\sum_{t<T}h_{t+1}(R_{t+1}-R_t).
\end{equation}
By the definition of $R_t$, we know that $R_{t+1}\ge R_t$ and if $R_{t+1}>R_t$ then $r_{t+1}=R_{t+1}$.
Substituting the lower bound for $h_{t+1}$ in \Cref{lem:disc-h-lower} into \eqref{eq:disc-cross-1} gives
\begin{align}
        \sum_{t<T}\ip{\theta_{t+1}}{v_{t+1}-v_t}
        &\ge \sum_{t<T}(Lr_{t+1}^{L-1}-C r_{t+1}^{L-2}\Lambda_L(S_{t+1})-C)(R_{t+1}-R_t)\nonumber\\
        &\ge \sum_{t<T}(L R_{t+1}^{L-1}-C R_{t+1}^{L-2}\Lambda_L(S_{t+1})-C)(R_{t+1}-R_t)\nonumber\\
        &\ge\sum_{t<T}L R_{t+1}^{L-1}(R_{t+1}-R_t)-C \sum_{t<T}R_{t+1}^{L-2}\Lambda_L(S_{t+1})(R_{t+1}-R_t)\nonumber\\
        &\quad -C\sum_{t<T}(R_{t+1}-R_t).\label{eq:disc-cross-2}
\end{align}
For the first term of \eqref{eq:disc-cross-2}, by the fact that $L R_{t+1}^{L-1}(R_{t+1}-R_t)\ge R_{t+1}^L-R_t^L$ for all $t$, we have
\begin{equation}\label{eq:disc-cross-3}
        \sum_{t<T}L R_{t+1}^{L-1}(R_{t+1}-R_t)\ge R_T^L-O(1).
\end{equation}
For the second term of \eqref{eq:disc-cross-2}, we have
\begin{align}
        &\sum_{t<T}R_{t+1}^{L-2}\Lambda_L(S_{t+1})(R_{t+1}-R_t)\nonumber\\
        \le& C R_T^{L-2}\Lambda_L(S_{T})\sum_{t<T}(R_{t+1}-R_t)\nonumber\\
        =&O(R_T^{L-1}\Lambda_L(S_{T})).\label{eq:disc-cross-4}
\end{align}
And for the third term of \eqref{eq:disc-cross-2}, we have
\begin{align}\label{eq:disc-cross-5}
        \sum_{t<T}(R_{t+1}-R_t)\le R_T-R_0=O(R_T).
\end{align}
Combining \eqref{eq:disc-cross-2} with \eqref{eq:disc-cross-3}, \eqref{eq:disc-cross-4} and \eqref{eq:disc-cross-5} gives the desired lower bound for $\sum_{t<T}\ip{\theta_{t+1}}{v_{t+1}-v_t}$.
\end{proof}

The moving target argument controls $w_T/R_T$, whereas the implicit bias
results concern $w_T/r_T$, where $r_T=\psinorm{w_T}$.  The next
deterministic lemma transfers a Bregman bound between these normalizations and
derives the corresponding directional and margin bounds, independently of the
update rule.

\begin{appendixlemma}\label{lem:normalization-transfer}
Assume that
\Cref{ass:base-potential,ass:data_separation,ass:data_bound}
hold.  Let $w_T\in\R^d$, set $r_T:=\psinorm{w_T}$, and let $R_T>0$
satisfy $r_T\le R_T$ and $R_T\to\infty$.  Let
$\delta_T\ge0$ satisfy $\delta_T\to0$, and suppose that, for some
$\lambda\in\R$,
\begin{equation}\label{eq:normalization-transfer-input}
        \Dpsi\left(
        \left(1+\frac{\lambda}{R_T}\right)u,
        \frac{w_T}{R_T}
        \right)
        =
        O(\delta_T).
\end{equation}
Set $\omega_T:=\delta_T+R_T^{-1}$.
Then $w_T\ne0$ for all sufficiently
large $T$,
\begin{equation}\label{eq:normalization-transfer-limits}
        \frac{w_T}{R_T}
        \longrightarrow u,
        \qquad
        \frac{r_T}{R_T}
        \longrightarrow1,
\end{equation}
and
\begin{equation}\label{eq:normalization-transfer-direction}
\begin{aligned}
        \psinorm{\frac{w_T}{r_T}-u}
        &=O(\omega_T^{1/2}),\\
        \Dpsi\left(u,\frac{w_T}{r_T}\right)
        &=O(\omega_T).
\end{aligned}
\end{equation}
Moreover,
\begin{equation}\label{eq:normalization-transfer-margin}
        0\le
        \widehat\gamma-
        \min_i\ip{a_i}{\frac{w_T}{r_T}}
        =
        O(\omega_T^{1/2}).
\end{equation}
\end{appendixlemma}

\begin{proof}
Set
$$
        x_T:=\left(1+\frac{\lambda}{R_T}\right)u,
        \qquad
        z_T:=\frac{w_T}{R_T},
        \qquad
        \alpha_T:=\psinorm{z_T}=\frac{r_T}{R_T}.
$$
Since $\psinorm{z_T}\le1$, the sequence $\{z_T\}$ lies in the unit ball,
while $x_T\to u$ implies that $\{x_T\}$ is bounded.
Hence, there exists
$M<\infty$ such that all $u,x_T,z_T$ lie in the closed ball
$K:=\{z\in\R^d:\psinorm{z}\le M\}$,
which is compact and convex.
By
\Cref{lem:app-smoothed-potential-properties}, $\psi\in C^1(\R^d)$, so
$$
        \nabla_x\Dpsi(x,z)=\nabla\psi(x)-\nabla\psi(z)
$$
is uniformly bounded on $K\times K$.
By mean value theorem, we obtain
\begin{align}
        \Dpsi(u,z_T)
        &\le
        \Dpsi(x_T,z_T)
        +C\psinorm{x_T-u}\nonumber\\
        &=
        O(\delta_T)+O(R_T^{-1})
        =
        O(\omega_T),
        \label{eq:normalization-transfer-fixed-target}
\end{align}
where we used \eqref{eq:normalization-transfer-input} and
$\psinorm{x_T-u}=|\lambda|/R_T$.

For any convergent subsequence $z_{T_k}\to\bar z$, continuity and
\eqref{eq:normalization-transfer-fixed-target} give
$\Dpsi(u,\bar z)=0$.  Property (ii) in
\Cref{lem:app-bregman-identities} then gives $\bar z=u$.  Compactness of
the unit ball therefore implies $z_T\to u$, and hence
$$
        \alpha_T\longrightarrow\psinorm{u}=1.
$$
This proves \eqref{eq:normalization-transfer-limits} and shows that $w_T\ne0$
for all sufficiently large $T$.

By property (i) in \Cref{lem:app-smoothed-hessian-properties},we have
$\nabla^2\psi(u)\succ0$.  Property (iii) in
\Cref{lem:app-bregman-identities} therefore gives a neighborhood $U$ of $u$ and constants
$c,C>0$ such that
\begin{equation}\label{eq:normalization-transfer-local-quadratic}
        c\psinorm{z-u}^2
        \le
        \Dpsi(u,z)
        \le
        C\psinorm{z-u}^2,
        \qquad z\in U.
\end{equation}
Since $z_T\to u$, combining
\eqref{eq:normalization-transfer-fixed-target} with the lower bound in
\eqref{eq:normalization-transfer-local-quadratic} yields
\begin{align*}
        \psinorm{z_T-u}
        &=
        O(\omega_T^{1/2}),\\
        |\alpha_T-1|
        &\le
        \psinorm{z_T-u}
        =
        O(\omega_T^{1/2}).
\end{align*}
Since $\alpha_T\to1$, we obtain
\begin{align*}
        \psinorm{\frac{w_T}{r_T}-u}
        &=
        \psinorm{\frac{z_T}{\alpha_T}-u}\\
        &\le
        \alpha_T^{-1}\psinorm{z_T-u}
        +|\alpha_T^{-1}-1|\psinorm{u}\\
        &=
        O(\omega_T^{1/2}).
\end{align*}
Thus $w_T/r_T\to u$, and the upper bound in
\eqref{eq:normalization-transfer-local-quadratic} gives
$\Dpsi(u,w_T/r_T)=O(\omega_T)$.  This proves
\eqref{eq:normalization-transfer-direction}.

Finally, we obtain
\begin{align*}
        0
        &\le
        \widehat\gamma-\min_i\ip{a_i}{\frac{w_T}{r_T}}\\
        &\le
        \max_i\left|
        \ip{a_i}{u-\frac{w_T}{r_T}}
        \right|\\
        &\le
        C_X\psinorm{u-\frac{w_T}{r_T}}
        =
        O(\omega_T^{1/2}),
\end{align*}
where 
the second inequality follows from
$\min_i p_i-\min_i q_i\le\max_i|p_i-q_i|$,
the third inequality follows from 
\Cref{ass:data_bound}.
This proves \eqref{eq:normalization-transfer-margin}.
\end{proof}

\begin{proof}[Proof of \Cref{thm:descent-fixedbeta}]

By \Cref{lem:disc-one-step}, there exists $T_0$ such that for all $t\ge T_0$, we obtain the following one-step inequality:
\begin{equation}\label{eq:disc-one-step-raw}
        \Dpsi(v_t,w_{t+1})-\Dpsi(v_t,w_t)
        \le D_t-\lambda_\beta\eta_t\ip{m_t-m_{t-1}}{v_t-w_t}.
\end{equation}
By (vi) in \Cref{lem:app-bregman-identities}, we have
\begin{equation}\label{eq:disc-target-change}
        \Dpsi(v_{t+1},w_{t+1})-
        \Dpsi(v_t,w_{t+1})
        =\psi(v_{t+1})-
        \psi(v_t)-\ip{\theta_{t+1}}{v_{t+1}-v_t}.
\end{equation}
Adding \eqref{eq:disc-one-step-raw} and \eqref{eq:disc-target-change}, we obtain, for all $t\ge T_0$,
\begin{align}
        \Dpsi(v_{t+1},w_{t+1})-\Dpsi(v_t,w_t)
        &\le
        \psi(v_{t+1})-\psi(v_t)
        -\ip{\theta_{t+1}}{v_{t+1}-v_t}
        +D_t \nonumber\\
        &\quad
        -\lambda_\beta\eta_t\ip{m_t-m_{t-1}}{v_t-w_t}.
        \label{eq:disc-one-step-target}
\end{align}
We next sum the above inequality from $t=0$ to $T-1$.
Then we have
\begin{align}\label{eq:disc-readable-master-telescope-0}
        \Dpsi(v_T,w_T)
        &\le O(1)+\psi(v_T)-\sum_{t<T}\ip{\theta_{t+1}}{v_{t+1}-v_t} \\
        &\quad+\sum_{t<T}D_t
        -\lambda_\beta\sum_{t<T}\eta_t\ip{m_t-m_{t-1}}{v_t-w_t}.\nonumber
\end{align}
The first term $O(1)$ comes from the initial terms, which are constants independent of $T$.
For the second term of right-hand side of \eqref{eq:disc-readable-master-telescope-0}, we have $\psi(v_T)=\psi((R_T+\lambda)u)=(R_T+\lambda)^L$ by the absolute homogeneity of $\psi$.
For the third term of right-hand side of \eqref{eq:disc-readable-master-telescope-0}, we have $\sum_{t<T}\ip{\theta_{t+1}}{v_{t+1}-v_t}\ge R_T^L-O(R_T^{L-1}\Lambda_L(S_T))$ by \Cref{lem:disc-cross}.
For the fourth term of right-hand side of \eqref{eq:disc-readable-master-telescope-0}, we have $\sum_{t<T}D_t=O(Q_T)$ by \Cref{lem:disc-growth}.
For the last term of right-hand side of \eqref{eq:disc-readable-master-telescope-0}, we have $-\lambda_\beta\sum_{t<T}\eta_t\ip{m_t-m_{t-1}}{v_t-w_t}=O(R_T+Q_T+\eta_T R_T)$ by \Cref{lem:disc-momentum-work}.
Therefore, we obtain
\begin{align}
        \Dpsi(v_T,w_T)
        &\le O(1)+(R_T+\lambda)^L-\bigl(R_T^L-O(R_T^{L-1}\Lambda_L(S_T))\bigr)+O(Q_T)+O(R_T+Q_T+\eta_T R_T)\nonumber\\
        &\le O(R_T^{L-1}\Lambda_L(S_T))+O(R_T^{L-1})+O(Q_T)+O(\eta_T R_T)\label{eq:disc-readable-master-telescope-1}.
\end{align}
Here
$(R_T+\lambda)^L-R_T^L=O(R_T^{L-1})$ by the mean value theorem.
By the homogeneity of $\Dpsi$, we have 
\begin{align}\label{eq:disc-readable-master-telescope-2}
        \Dpsi\left(\left(1+\frac\lambda{R_T}\right)u,\frac{w_T}{R_T}\right)
        &=R_T^{-L}\Dpsi(v_T,w_T)\nonumber\\
        &\le O\left(\frac{\Lambda_L(S_T)}{R_T}\right)+O\left(R_T^{-1}\right)+O\left(\frac{Q_T}{R_T^L}\right)+O\left(\eta_T R_T^{1-L}\right)\nonumber\\
        &\le O\left(\frac{\Lambda_L(S_T)}{R_T}\right).
\end{align}
Here the lower-order terms are absorbed by the leading one: since
$\Lambda_L(S_T)\ge1$, $R_T^{-1}=O(\Lambda_L(S_T)/R_T)$, and
$\eta_T R_T^{1-L}$ satisfies the same bound.  Moreover,
$Q_T=o(S_T)$ and $R_T^{L-1}=\Theta(S_T)$, so
$Q_T/R_T^L=o(1/R_T)=O(\Lambda_L(S_T)/R_T)$.

Set
$$
        \delta_T:=\frac{\Lambda_L(S_T)}{R_T}.
$$
By \Cref{lem:disc-growth} and the definition of $\Lambda_L$,
$\delta_T\to0$, and
$R_T^{-1}=O(\delta_T)$ since $\Lambda_L(S_T)\ge1$.
Thus \eqref{eq:disc-readable-master-telescope-2} satisfies the hypothesis
of \Cref{lem:normalization-transfer}.  Applying \Cref{lem:normalization-transfer} gives
$$
        \Dpsi\left(u,\frac{w_T}{r_T}\right)
        =
        O\left(\frac{\Lambda_L(S_T)}{R_T}\right)
$$
and
$$
        0\le
        \widehat\gamma-
        \min_i\ip{a_i}{\frac{w_T}{r_T}}
        =
        O\left(
        \left(\frac{\Lambda_L(S_T)}{R_T}\right)^{1/2}
        \right).
$$
Finally, substituting
$R_T=\Theta(S_T^{1/(L-1)})$ from \Cref{lem:disc-growth} and the
estimates for $S_T$ from \Cref{lem:disc-cumulative-time} gives the
directional and margin bounds in \Cref{thm:descent-fixedbeta}.

\end{proof}

\subsection{Analysis of NMMD with a time-varying momentum parameter}
\label{app:implicit-euler-ema-proof}
In this subsection, we analyze the implicit bias of normalized momentum mirror descent with a time-varying momentum parameter $\beta_t$ defined in \eqref{eq:main-flow-implicit-euler-update}.
\paragraph{Normalized Momentum Mirror Descent with a Time-Varying Momentum Parameter} 
\begin{equation}\label{eq:app-momentum-mirror-descent-betat}
        \begin{aligned}
        &m_{t}=\beta_t m_{t-1}+(1-\beta_t) b(w_{t}),\\
        &\nabla\psi(w_{t+1})=\nabla\psi(w_{t})-\eta_t m_{t},\\
        &\theta_t=\nabla\psi(w_t),
\end{aligned}
\end{equation}
where $\beta_t=\tau/(\tau+\eta_t)$ for some fixed $\tau>0$.
The implicit Euler discretization of the momentum equation $\tau\dot m=b(w)-m$ in \eqref{eq:main-flow} with step size $\eta_t$ is
$$
        \tau\frac{m_t-m_{t-1}}{\eta_t}=b(w_t)-m_t.
$$
Rearranging yields
$$
        m_t=\frac{\tau}{\tau+\eta_t}m_{t-1}
        +\frac{\eta_t}{\tau+\eta_t}b(w_t),
$$
which is precisely the momentum update in \eqref{eq:app-momentum-mirror-descent-betat} for $\beta_t=\tau/(\tau+\eta_t)$.

Now, we state the main result of this subsection, which shows that NMMD with a time-varying momentum parameter $\beta_t$ converges to the same maximum-margin solution as NMMD with a fixed momentum parameter.
\begin{appendixtheorem}\label{thm:app-implicit-euler-ema}
Assume that \Cref{ass:loss,ass:base-potential,ass:data_separation,ass:data_bound,ass:poly-stepsize} hold.
Let $\{(w_t,m_t,\theta_t)\}$ be generated by the NMMD iteration \eqref{eq:app-momentum-mirror-descent-betat} with a time-varying momentum parameter.
Then
\begin{equation}
        \Dpsi\left(u,\frac{w_t}{\psinorm{w_t}}\right)
        =O\left(\Delta_t^{\rm des}\right),
\end{equation}
and
\begin{equation}
        0\le\widehat\gamma-\min_i y_i\left\langle x_i,\frac{w_t}{\psinorm{w_t}}\right\rangle
        =O\left((\Delta_t^{\rm des})^{1/2}\right),
\end{equation}
where
\begin{equation}
        \Delta_t^{\rm des}:=
        \frac{\Lambda_L(S_t)}{S_t^{1/(L-1)}}
        =
        \begin{cases}
        O\left(\dfrac{\log(e+t)}{t^{1-a}}\right), & L=2,\ 0<a<1,\\[6pt]
        O\left(\dfrac{\log\log(e+t)}{\log(e+t)}\right), & L=2,\ a=1,\\[6pt]
        O\left(t^{-\frac{1-a}{L-1}}\right), & L>2,\ 0<a<1,\\[6pt]
        O\left((\log(e+t))^{-\frac1{L-1}}\right), & L>2,\ a=1.
        \end{cases}
\end{equation}
\end{appendixtheorem}

Following the analysis for fixed $\beta$, we divide the proof of \Cref{thm:app-implicit-euler-ema} into three steps.  \Cref{lem:euler-ema-growth} establishes $\dualnorm{\theta_T}=\Theta(S_T)$ and $r_T,R_T=\Theta(S_T^{1/(L-1)})$, and shows that $\sum_{t<T}D_t=O(Q_T)$.
\Cref{lem:euler-one-step-work} derives the change in the Bregman divergence over one iteration and bounds the cumulative momentum contribution by $-\tau\sum_{t<T}\ip{m_t-m_{t-1}}{v_t-w_t}=O(R_T)$.
\Cref{lem:euler-cross-lower} lower bounds $h_t=\ip{\theta_t}{u}$ and proves that $\sum_{t<T}\ip{\theta_{t+1}}{v_{t+1}-v_t}\ge R_T^L-O(R_T^{L-1}\Lambda_L(S_T))$.  Together, these estimates yield the directional and margin bounds in \Cref{thm:app-implicit-euler-ema}.
\begin{appendixlemma}\label{lem:euler-ema-growth}
Assume that \Cref{ass:loss,ass:base-potential,ass:data_separation,ass:data_bound,ass:poly-stepsize} hold.
Let $\{(w_t,m_t,\theta_t)\}$ be generated by the normalized momentum mirror
descent iteration \eqref{eq:momentum-mirror-descent} with
$\beta_t=\tau/(\tau+\eta_t)$.  Define
$$
        r_t:=\psinorm{w_t},\qquad
        R_t:=\max_{0\le k\le t}r_k,\qquad
        D_t:=\Dpsi(w_t,w_{t+1}).
$$
Then
$$
        \dualnorm{m_t}\le1,\qquad
        \dualnorm{\theta_T}=\Theta(S_T),\qquad
        r_T=\Theta(S_T^{1/(L-1)}),\qquad
        R_T=\Theta(S_T^{1/(L-1)}),
$$
and
$$
        \psinorm{w_{t+1}-w_t}
        =O\left(\eta_t(1+S_t)^{-\frac{L-2}{L-1}}\right),
        \qquad
        D_t
        =O\left(\eta_t^2(1+S_t)^{-\frac{L-2}{L-1}}\right),
        \qquad
        \sum_{t<T}D_t=O(Q_T).
$$
\end{appendixlemma}

\begin{proof}
It remains to verify the two estimates used in the proof of
\Cref{lem:disc-growth}, namely the uniform boundedness of $m_t$ and $\dualnorm{\theta_t}=\Theta(S_t)$.
Rolling out the momentum recursion gives
$$
        m_t=\sum_{k=0}^{t}\alpha_{t,k}b_k,
        \qquad
        \alpha_{t,k}:=(1-\beta_k)\prod_{j=k+1}^{t}\beta_j\ge0.
$$
Then we obtain
\begin{equation}\label{eq:disc-momentum-bound}
        \dualnorm{m_t} = \dualnorm{\sum_{k=0}^{t}\alpha_{t,k}b_k}
        \le
        \sum_{k=0}^{t}\alpha_{t,k}\dualnorm{b_k}
        \le
        \sum_{k=0}^{t}\alpha_{t,k}
        =1 - \prod_{j=0}^{t}\beta_j
        \le
        1,
\end{equation}
where the second inequality follows from $\dualnorm{b_k}\le1$ by \Cref{lem:flow-signal} and the last equality follows from the fact that $\prod_{j=0}^{t}\beta_j\le 1$.
Moreover, we have
\begin{equation}\label{eq:disc-momentum-decay}     
        \prod_{j=0}^t\beta_j
        =
        \prod_{j=0}^t\left(1+\frac{\eta_j}{\tau}\right)^{-1}
        =
        \exp\left(-\sum_{j=0}^t
        \log\left(1+\frac{\eta_j}{\tau}\right)\right)
        \le C\exp(-cS_t),
\end{equation}
where the last inequality follows from $\log(1+x)\ge c x$ for $x\in[0,1]$.
Thus $\sum_{k=0}^t\alpha_{t,k}=1-\prod_{j=0}^t\beta_j$ tends to $1$.
Taking the inner product of $m_t$ with $u$ and using
$\ip{b_k}{u}\le -c_{\widehat\gamma}$ from \Cref{lem:flow-signal}, we obtain
\begin{equation}\label{eq:euler-momentum-signal}
        \ip{m_t}{u}
        =
        \sum_{k=0}^t\alpha_{t,k}\ip{b_k}{u}
        \le
        -c_{\widehat\gamma}\sum_{k=0}^t\alpha_{t,k}
        \le
        -\frac{c_{\widehat\gamma}}2      
\end{equation}
for all sufficiently large $t$. 
By \eqref{eq:disc-theta-explicit} and \eqref{eq:euler-momentum-signal}, we derive the lower bound for $\ip{\theta_T}{u}$:
\begin{equation}\label{eq:disc-momentum-lowerbound}
        \ip{\theta_T}{u}
        =
        \ip{\theta_0}{u}-\sum_{t<T}\eta_t\ip{m_t}{u}
        =
        \Omega(S_T).
\end{equation}
Since $\psinorm{u}=1$, \eqref{eq:disc-momentum-lowerbound} implies $\dualnorm{\theta_T}=\Omega(S_T)$.
On the other hand, $\dualnorm{m_t}\le1$ yields the upper bound for $\dualnorm{\theta_T}$:
\begin{equation}\label{eq:disc-momentum-upperbound}
        \dualnorm{\theta_T}
        \le
        \dualnorm{\theta_0}+\sum_{t<T}\eta_t\dualnorm{m_t}
        =
        O(S_T).
\end{equation}
Therefore, we obtain
\begin{equation}\label{eq:disc-momentum-dualnorm}
        \dualnorm{\theta_T}=\Theta(S_T).
\end{equation}
The remaining estimates follow from the same proof strategy as in
\Cref{lem:disc-growth}.
\end{proof}

\begin{appendixlemma}\label{lem:euler-one-step-work}
Assume that \Cref{ass:loss,ass:base-potential,ass:data_separation,ass:data_bound,ass:poly-stepsize} hold.
Let $\{(w_t,m_t,\theta_t)\}$ be generated by the normalized momentum mirror
descent iteration \eqref{eq:momentum-mirror-descent} with
$\beta_t=\tau/(\tau+\eta_t)$.  
Define $v_t:=(R_t+\lambda)u$, where $\lambda$ is the constant from \Cref{lem:ray-comparison}.  
Then there exists $T_0$ such that for all $t\ge T_0$,
\begin{equation}\label{eq:euler-one-step-bregman}
        \Dpsi(v_t,w_{t+1})
        \le
        \Dpsi(v_t,w_t)+D_t
        -\tau\ip{m_t-m_{t-1}}{v_t-w_t},
\end{equation}
and
\begin{equation}\label{eq:euler-momentum-work}
        -\tau\sum_{t<T}\ip{m_t-m_{t-1}}{v_t-w_t}=O(R_T).
\end{equation}
\end{appendixlemma}

\begin{proof}
Since $\beta_t=\tau/(\tau+\eta_t)$, we have
$$
        \frac{\beta_t}{1-\beta_t}\eta_t=\tau.
$$
Therefore, the same computation as in \eqref{eq:disc-one-step-proof}, with
$\lambda_\beta\eta_t$ replaced by $\tau$, proves
\eqref{eq:euler-one-step-bregman}.

It remains to prove \eqref{eq:euler-momentum-work}.  
A direct rearrangement gives
\begin{equation}\label{eq:euler-momentum-sbp}
        -\sum_{t<T}\ip{m_t-m_{t-1}}{v_t-w_t}=
        -\ip{m_{T-1}}{v_{T-1}-w_{T-1}}
        +\sum_{t=0}^{T-2}
        \ip{m_t}{(v_{t+1}-w_{t+1})-(v_t-w_t)}.
\end{equation}
For the first term on the right-hand side, we have
\begin{equation}\label{eq:euler-momentum-sbp-1}
        -\ip{m_{T-1}}{v_{T-1}-w_{T-1}}\le \dualnorm{m_{T-1}}\psinorm{v_{T-1}-w_{T-1}} = O(R_T),
\end{equation}
where the last equality follows from $\dualnorm{m_{t}}=O(1)$ and the fact that $\psinorm{v_t-w_t}\le(R_t+\lambda)\psinorm{u}+\psinorm{w_t}=O(R_t)$.

For the second term, we first note that
\begin{equation}
        \psinorm{(v_{t+1}-w_{t+1})-(v_t-w_t)}
        =
        \psinorm{(R_{t+1}-R_t)u-(w_{t+1}-w_t)}
        \le
        |R_{t+1}-R_t|+\psinorm{w_{t+1}-w_t}.\nonumber
\end{equation}
Since $R_t$ is nondecreasing, we have $\sum_{t<T}|R_{t+1}-R_t|=R_T-R_0$.  
Furthermore, by \Cref{lem:euler-ema-growth}, we obtain
\begin{equation}\label{eq:euler-momentum-sbp-2}
        \sum_{t<T}\psinorm{(v_{t+1}-w_{t+1})-(v_t-w_t)}
        \le
        R_T-R_0
        +C\sum_{t<T}\eta_t(1+S_t)^{-\frac{L-2}{L-1}}.
\end{equation}
Let
$$
        q:=\frac{L-2}{L-1}\in[0,1).
$$
Since $\eta_t/(1+S_t)\to0$, for all sufficiently large $t$, we have
$$
        1+S_{t+1}=1+S_t+\eta_t\le 2(1+S_t).
$$
Thus, we obtain
$$
        \int_{S_t}^{S_{t+1}}(1+s)^{-q}\dd s
        \ge
        \eta_t(1+S_{t+1})^{-q}
        \ge
        2^{-q}\eta_t(1+S_t)^{-q}.
$$
Therefore, there exists a sufficiently large $T_0$ such that we have
\begin{align}
        \sum_{t<T}\eta_t(1+S_t)^{-q}
        &\le
        C+
        C\sum_{T_0<t<T}\int_{S_t}^{S_{t+1}}(1+s)^{-q}\dd s\nonumber\\
        &\le
        C+
        C\int_{T_0}^{S_T}(1+s)^{-q}\dd s\nonumber\\
        &=O\left(S_T^{1/(L-1)}\right) = O(R_T),\label{eq:euler-momentum-sbp-3}
\end{align}
where the last equality follows from $R_T=\Theta(S_T^{1/(L-1)})$ by \Cref{lem:euler-ema-growth}.
Hence, combining \eqref{eq:euler-momentum-sbp-2} and \eqref{eq:euler-momentum-sbp-3}, we obtain
\begin{equation}\label{eq:euler-momentum-sbp-4}
        \sum_{t=0}^{T-2}\ip{m_t}{(v_{t+1}-w_{t+1})-(v_t-w_t)}\leq \sum_{t=0}^{T-2}\dualnorm{m_t}\psinorm{(v_{t+1}-w_{t+1})-(v_t-w_t)}=O(R_T).
\end{equation}
By \eqref{eq:euler-momentum-sbp-1} and \eqref{eq:euler-momentum-sbp-4}, we conclude that
$$
        -\sum_{t<T}\ip{m_t-m_{t-1}}{v_t-w_t}=O(R_T).
$$
This finishes the proof of \eqref{eq:euler-momentum-work}.
\end{proof}

\begin{appendixlemma}\label{lem:euler-cross-lower}
Assume that \Cref{ass:loss,ass:base-potential,ass:data_separation,ass:data_bound,ass:poly-stepsize} hold.
Let $\{(w_t,m_t,\theta_t)\}$ be generated by the normalized momentum mirror
descent iteration \eqref{eq:momentum-mirror-descent} with
$\beta_t=\tau/(\tau+\eta_t)$.
Define $h_t:=\ip{\theta_t}{u}$ and $r_t:=\psinorm{w_t}$.  
Then there exists $T_0$ such that for all $t\ge T_0$,
\begin{equation}\label{eq:euler-h-lower}
        h_t\ge Lr_t^{L-1}-Cr_t^{L-2}\Lambda_L(S_t)-C.
\end{equation}
Furthermore,
\begin{equation}\label{eq:euler-cross}
        \sum_{t<T}\ip{\theta_{t+1}}{v_{t+1}-v_t}
        \ge
        R_T^L-O(R_T^{L-1}\Lambda_L(S_T)).
\end{equation}
\end{appendixlemma}

\begin{proof}
Following the derivation of \eqref{eq:disc-readable-h-increment}, with
$m_t=b_t-\tau(m_t-m_{t-1})/\eta_t$ replacing the fixed-$\beta$ momentum
identity, we obtain
$$
        h_{t+1}-h_t
        \ge
        \frac{(L-1)(r_{t+1}^L-r_t^L)-D_t}{r_t+\lambda}
        -\tau\left\langle m_t-m_{t-1},
        \frac{w_t}{r_t+\lambda}-u\right\rangle.
$$
For the first term, we repeat the estimate of $\sum_{s<t}\clubsuit_{s,1}$ in the proof of \Cref{lem:disc-h-lower}.
This gives
\begin{equation}\label{eq:euler-radial-sum-final}
        \sum_{s<t}
        \frac{(L-1)(r_{s+1}^L-r_s^L)-D_s}{r_s+\lambda}
        \ge
        Lr_t^{L-1}-Cr_t^{L-2}\Lambda_L(S_t)-C.
\end{equation}
It remains to bound the second term on the RHS.
Let
$$
        B_t:=\frac{w_t}{r_t+\lambda}-u.
$$
Then $\psinorm{B_t}=O(1)$.  
Moreover, we have
$$
        \psinorm{B_{t+1}-B_t}
        \le
        C\frac{\psinorm{w_{t+1}-w_t}+|r_{t+1}-r_t|}{r_t+\lambda}
        \le
        C\frac{\eta_t}{1+S_t},
$$
where the last inequality follows from $|r_{t+1}-r_t|\le\psinorm{w_{t+1}-w_t}=O(\eta_t(1+S_t)^{-\frac{L-2}{L-1}})$ and the fact that $r_t=\Theta((1+S_t)^{1/(L-1)})$ in \Cref{lem:euler-ema-growth}.
Therefore, we have
\begin{equation}\label{eq:euler-momentum-B-bound}
        \sum_{s<t}\ip{m_s-m_{s-1}}{B_s}
        =
        \ip{m_{t-1}}{B_{t-1}}-\ip{m_{-1}}{B_0}
        -\sum_{s=0}^{t-2}\ip{m_s}{B_{s+1}-B_s}
        =
        O(\log(e+S_t)),
\end{equation}
where the last equality follows from $\dualnorm{m_s}=O(1)$ and $ \sum_{s<t}\frac{\eta_s}{1+S_s}
        =O(\log(e+S_t))$ in \Cref{lem:disc-cumulative-time}.
Combining \eqref{eq:euler-momentum-B-bound} with \eqref{eq:euler-radial-sum-final}, we obtain \eqref{eq:euler-h-lower}.

The proof of \eqref{eq:euler-cross} is the same as the proof of \Cref{lem:disc-cross}.
This completes the proof.
\end{proof}

\begin{proof}[Proof of \Cref{thm:app-implicit-euler-ema}]
Adding \eqref{eq:euler-one-step-bregman} and
\eqref{eq:disc-target-change}, and then summing over $t<T$, gives
\begin{align}
        \Dpsi(v_T,w_T)
        &\le
        O(1)+(R_T+\lambda)^L
        -\sum_{t<T}\ip{\theta_{t+1}}{v_{t+1}-v_t}
        +\sum_{t<T}D_t\nonumber\\
        &\quad
        -\tau\sum_{t<T}
        \ip{m_t-m_{t-1}}{v_t-w_t}.
        \label{eq:euler-master-telescope}
\end{align}
Substituting \eqref{eq:euler-momentum-work},
\eqref{eq:euler-cross}, and the bound
$\sum_{t<T}D_t=O(Q_T)$ from \Cref{lem:euler-ema-growth} into
\eqref{eq:euler-master-telescope} yields
$$
        \Dpsi(v_T,w_T)
        =
        O\left(R_T^{L-1}\Lambda_L(S_T)\right).
$$
Here we used
$(R_T+\lambda)^L-R_T^L=O(R_T^{L-1})$,
$Q_T=o(S_T)$, and
$R_T^{L-1}=\Theta(S_T)$.
Property (i) in \Cref{lem:app-bregman-identities} therefore gives
\begin{equation}\label{eq:euler-scaled-target}
        \Dpsi\left(
        \left(1+\frac{\lambda}{R_T}\right)u,
        \frac{w_T}{R_T}
        \right)
        =
        O\left(\frac{\Lambda_L(S_T)}{R_T}\right)
        =
        O\left(\Delta_T^{\rm des}\right).
\end{equation}
Since $S_T\to\infty$, the definition of $\Lambda_L$ gives
$\Delta_T^{\rm des}\to0$.  Moreover,
\Cref{lem:euler-ema-growth} and $\Lambda_L(S_T)\ge1$ imply
$R_T^{-1}=O(\Delta_T^{\rm des})$.
Applying \Cref{lem:normalization-transfer} to
\eqref{eq:euler-scaled-target} proves the directional and margin bounds.
\end{proof}

\subsection{Proof of Corollary~\ref{cor:smoothed-to-unsmoothed-transfer}}
\label{app:smoothed-to-unsmoothed-transfer-proof}

\begin{proof}
By the definition of the norm induced by $\psi$, we have
$$
        \psinorm{w}^2
        =
        \norm{w}_{\Phi}^2+L^{-2/L}\eps\norm{w}_2^2.
$$
The identity implies $\norm{w}_{\Phi}\le \psinorm{w}$ for every $w$, and hence $\widehat\gamma\le\gamma_0$.
Let $u_0$ be the maximum-margin direction w.r.t. the norm $\norm{\cdot}_{\Phi}$, i.e.,
$$
        \norm{u_0}_{\Phi}\le1,
        \qquad
        \min_i\ip{a_i}{u_0}=\gamma_0.
$$
Let $\kappa_0:=\sup_{\norm{w}_{\Phi}\le1}\norm{w}_2$ and $K_\eps:=\left(1+L^{-2/L}\eps\kappa_0^2\right)^{1/2}$.
By the definition of $\kappa_0$ and homogeneity, we obtain $\psinorm{w}\le K_\eps \norm{w}_{\Phi}$, which gives
\begin{equation}\label{eq:psinorm-u0-bound}
        \psinorm{u_0}\le K_\eps\norm{u_0}_{\Phi}\le K_\eps.
\end{equation}
By the definition of $\widehat\gamma$ and \eqref{eq:psinorm-u0-bound}, we have
$$
        \widehat\gamma
        \ge
        \min_i\ip{a_i}{u_0/K_\eps}
        =
        \gamma_0/K_\eps.
$$
Thus, we obtain
\begin{equation}\label{eq:gamma-eps-close-gamma0}
        0\le\gamma_0-\widehat\gamma
        \le\gamma_0(1-K_\eps^{-1})=O(\eps).
\end{equation}
Writing $\bar w_T:=w_T/\psinorm{w_T}$, combining
\eqref{eq:gamma-eps-close-gamma0} with
\eqref{eq:fixed-beta-margin-rate} gives
\begin{align*}
        \gamma_0-\min_i\ip{a_i}{\bar w_T}
        &\le
        \gamma_0-\widehat\gamma \\
        &\quad+\widehat\gamma
        -\min_i\ip{a_i}{\bar w_T} \\
        &\le O(\eps)+O_\eps\left(\bigl(\widetilde{\rho}_L(T)\bigr)^{1/2}\right),
\end{align*}
which proves \eqref{eq:transfer-margin-gap}.
\end{proof}

\subsection{Mirror descent with normalization by the loss}
\label{app:loss-normalized-md}

The next result applies our analysis to the update of
\citet{SunGatmiryAhnAzizan2023}.  For the exponential loss, normalization
by the loss is equivalent to exact normalization by the dual gradient norm
with a stepsize of the same order.

\begin{appendixcorollary}\label{cor:loss-normalized-md}
Assume that
\Cref{ass:base-potential,ass:data_separation,ass:data_bound,ass:poly-stepsize}
hold, and let $\ell(z)=\e^{-z}$.  Starting from a finite
$\theta_0$, consider
\begin{equation}\label{eq:app-loss-normalized-md}
\begin{aligned}
        w_t&=\nabla\psi^*(\theta_t),\\
        \theta_{t+1}
        &=\theta_t-\eta_t
        \frac{\nabla\Loss(w_t)}{\Loss(w_t)}.
\end{aligned}
\end{equation}
Then
\begin{equation}\label{eq:app-loss-normalized-rates}
\begin{aligned}
        \Dpsi\left(u,\frac{w_t}{\psinorm{w_t}}\right)
        &=O\left(\widetilde{\rho}_L(t)\right),\\
        0\le
        \widehat\gamma
        -\min_i\ip{a_i}{\frac{w_t}{\psinorm{w_t}}}
        &=O\left(\sqrt{\widetilde{\rho}_L(t)}\right),
\end{aligned}
\end{equation}
where $\widetilde{\rho}_L(t)$ is the convergence rate in
\Cref{thm:descent-fixedbeta}.
\end{appendixcorollary}

\begin{proof}
Set
$$
        g_t:=\nabla\Loss(w_t),
        \qquad
        b_t:=\frac{g_t}{\dualnorm{g_t}},
        \qquad
        \alpha_t:=\frac{\dualnorm{g_t}}{\Loss(w_t)}.
$$
For the exponential loss,
$$
        -\nabla\Loss(w)
        =\frac1n\sum_{i=1}^n
        \e^{-\ip{a_i}{w}}a_i.
$$
Since $\psinorm{u}=1$, $\ip{a_i}{u}\ge\widehat\gamma$, and
$\dualnorm{a_i}=\dualnorm{x_i}\le C_X$, duality and the triangle
inequality give
\begin{equation}\label{eq:app-loss-gradient-equivalence}
        \widehat\gamma\Loss(w)
        \le
        \dualnorm{\nabla\Loss(w)}
        \le
        C_X\Loss(w).
\end{equation}
In particular, $g_t\ne0$ and
$\widehat\gamma\le\alpha_t\le C_X$.  Therefore,
\eqref{eq:app-loss-normalized-md} can be written exactly as
$$
        \theta_{t+1}
        =
        \theta_t-\bar\eta_t b_t,
        \qquad
        \bar\eta_t:=\alpha_t\eta_t,
$$
where
\begin{equation}\label{eq:app-loss-effective-stepsize}
        \widehat\gamma\eta_t
        \le\bar\eta_t
        \le C_X\eta_t.
\end{equation}

Let
$\bar S_t:=\sum_{s<t}\bar\eta_s$ and
$\bar Q_t:=\sum_{s<t}\bar\eta_s^2$.
Equations \eqref{eq:app-loss-effective-stepsize} and
\Cref{lem:disc-cumulative-time} imply
$$
        \bar S_t=\Theta(S_t),
        \qquad
        \bar Q_t=O(Q_t)=o(\bar S_t),
        \qquad
        \sum_{s<t}\frac{\bar\eta_s^2}{1+\bar S_s}=O(1),
        \qquad
        \frac{\bar\eta_t}{1+\bar S_t}\to0.
$$
The proof of \Cref{thm:descent-fixedbeta} with $\beta=0$ uses the
stepsizes only through these estimates.
Replacing
$(\eta_t,S_t,Q_t)$ by
$(\bar\eta_t,\bar S_t,\bar Q_t)$ in that proof, and using
$\bar S_t=\Theta(S_t)$, gives \eqref{eq:app-loss-normalized-rates}.
\end{proof}

\section{Mirror descent with normalization after momentum}
\label{app:postnorm-mirror-descent}

The algorithm in the main text normalizes each loss gradient before forming
its exponential moving average (EMA).  In this section, we analyze the
reverse ordering: we first form the EMA of the loss gradients and then
normalize the resulting dual vector before applying the mirror update.  This
ordering is used by normalized momentum steepest descent, including the
method analyzed by \citet{FanSchmidtThrampoulidis2025}.

Since normalization is nonlinear, the normalized vector
$\bar b_t=M_t/\dualnorm{M_t}$ does not satisfy the linear EMA recursion for
$M_t$.  Thus, the exact momentum identity
$m_t=b_t-\frac{\beta}{1-\beta}(m_t-m_{t-1})$ from
\eqref{eq:momentum-mirror-descent} is unavailable for $\bar b_t$, and the
derivation based on that identity no longer applies.  We
instead control the discrepancy $\bar b_t-b_t$ through a quantitative
tracking estimate, for which we impose the following additional condition on
the loss.

\begin{appendixassumption}\label{ass:postnorm-relative-curvature}
There exists $\kappa_\ell<\infty$ such that
\begin{equation}\label{eq:postnorm-relative-curvature}
        0\le \ell''(z)
        \le \kappa_\ell\bigl(-\ell'(z)\bigr),
        \qquad z\in\R.
\end{equation}
\end{appendixassumption}

\Cref{ass:postnorm-relative-curvature} requires the relative rate of change
$\ell''(z)/(-\ell'(z))$ to be uniformly bounded as the margin $z$ varies.  It holds
for the exponential and logistic losses, as well as the family $\ell_r$
introduced after \Cref{ass:loss}. In fact, we have
$$
        \frac{\ell_r''(z)}{-\ell_r'(z)}
        =
        \mu\frac{1+r\e^{-\mu z}}{1+\e^{-\mu z}}
        \le \mu\max\{1,r\}.
$$

\subsection{Algorithm and result}

\paragraph{Mirror Descent with Normalization after Momentum.}
\begin{equation}\label{eq:postnorm-mirror-descent}
\begin{aligned}
        &M_t:=\beta M_{t-1}+(1-\beta)G_t,
        \\
        &\bar b_t:=\frac{M_t}{\dualnorm{M_t}},
        \\
        &\theta_{t+1}:=\theta_t-\eta_t\bar b_t,
        \\
        &w_t:=\nabla\psi^*(\theta_t),
\end{aligned}
\end{equation}
where $G_t:=\nabla\Loss(w_t)$, $0\le\beta<1$,
$M_{-1}=0$, and the initial dual vector $\theta_0\in\R^d$ is finite.

Let
\begin{equation}\label{eq:postnorm-alpha-rho-xi}
        \alpha_L:=\frac{L-2}{L-1},
        \qquad
        \rho_t:=\eta_t(1+S_t)^{-\alpha_L},
        \qquad
        \Xi_T:=1+\sum_{t<T}\eta_t^2(1+S_t)^{-\alpha_L}.
\end{equation}

The next theorem establishes that, for every $\beta<1$, the iterates
converge to the maximum-margin solution, with quantitative bounds on the
directional error and the margin gap.

\begin{appendixtheorem}\label{thm:postnorm-descent}
Assume that
\Cref{ass:loss,ass:base-potential,ass:data_separation,ass:data_bound,ass:poly-stepsize,ass:postnorm-relative-curvature}
hold, and let
$\{(w_t,\theta_t)\}$ be generated by
\eqref{eq:postnorm-mirror-descent}.  Define
\begin{equation}\label{eq:postnorm-rate-def}
        \Delta_T^{\rm post}
        :=
        \frac{\Lambda_L(S_T)}
        {(1+S_T)^{1/(L-1)}}
        +
        \frac{\Xi_T}{1+S_T}.
\end{equation}
Then $M_t\ne0$ for every $t$, so the recursion is well defined.
Moreover, as $T\to\infty$,
\begin{equation}\label{eq:postnorm-growth-conclusion}
        \dualnorm{\theta_T}=\Theta(S_T),
        \qquad
        \psinorm{w_T}=\Theta(S_T^{1/(L-1)}),
\end{equation}
and
\begin{equation}\label{eq:postnorm-bregman-conclusion}
        \Dpsi\left(
        u,\frac{w_T}{\psinorm{w_T}}
        \right)
        =
        O\left(\Delta_T^{\rm post}\right).
\end{equation}
The corresponding margin gap satisfies
\begin{equation}\label{eq:postnorm-margin-conclusion}
        0\le
        \widehat\gamma-
        \min_i\left\langle
        a_i,\frac{w_T}{\psinorm{w_T}}
        \right\rangle
        =
        O\left((\Delta_T^{\rm post})^{1/2}\right).
\end{equation}
In particular, $\Xi_T=o(S_T)$, and hence
$$
        \frac{w_T}{\psinorm{w_T}}\longrightarrow u.
$$
\end{appendixtheorem}

The next theorem evaluates the moving target term
$\Lambda_L(S_T)/(1+S_T)^{1/(L-1)}$ and the gradient EMA tracking term
$\Xi_T/(1+S_T)$ under the polynomial stepsize in
\Cref{ass:poly-stepsize}, and identifies which term determines the
leading rate.

\begin{appendixtheorem}\label{thm:postnorm-explicit-rate}
Under the assumptions of \Cref{thm:postnorm-descent}, define
\begin{equation}\label{eq:postnorm-explicit-rate-scale}
\mathfrak R_{L,a}(T):=
\begin{cases}
T^{-a},
& L=2,\quad 0<a<\frac12,\\[4pt]
\dfrac{\log(e+T)}{T^{1-a}},
& L=2,\quad \frac12\le a<1,\\[8pt]
\dfrac{\log\log(e+T)}{\log(e+T)},
& L=2,\quad a=1,\\[8pt]
T^{-\frac{L-2+a}{L-1}},
& 2<L<3,\quad 0<a<\frac{3-L}{2},\\[6pt]
T^{-\frac{1-a}{L-1}},
&
\substack{
L\ge3,\ 0<a<1,\\
\text{or }2<L<3,\ \frac{3-L}{2}\le a<1,
}\\[8pt]
\bigl(\log(e+T)\bigr)^{-\frac1{L-1}},
& L>2,\quad a=1.
\end{cases}
\end{equation}
Then, for all sufficiently large $T$,
\begin{align}
\Dpsi\left(
u,\frac{w_T}{\psinorm{w_T}}
\right)
&=
O\left(\mathfrak R_{L,a}(T)\right),
\label{eq:postnorm-explicit-bregman-rate}\\
0\le
\widehat\gamma-
\min_i\left\langle
a_i,\frac{w_T}{\psinorm{w_T}}
\right\rangle
&=
O\left(\mathfrak R_{L,a}(T)^{1/2}\right).
\label{eq:postnorm-explicit-margin-rate}
\end{align}
\end{appendixtheorem}

\begin{proof}
We first evaluate the tracking term
$\Xi_T/(1+S_T)$.  Suppose that $0<a<1$.
By \Cref{lem:disc-cumulative-time},
$$
S_t=\Theta\left((t+t_0)^{1-a}\right).
$$
Substituting this estimate and the definition of $\alpha_L$ into
\eqref{eq:postnorm-alpha-rho-xi} gives
\begin{align*}
&\eta_t^2(1+S_t)^{-\alpha_L}
=
\Theta\left(
(t+t_0)^{-\nu_{L,a}}
\right),\\
&\nu_{L,a}
:=
2a+\alpha_L(1-a)
=
\frac{L-2+aL}{L-1}.
\end{align*}
Since
$$
1-\nu_{L,a}
=
\frac{1-aL}{L-1},
$$
an integral comparison yields
\begin{equation}\label{eq:postnorm-xi-explicit}
\Xi_T=
\begin{cases}
\Theta\left(T^{\frac{1-aL}{L-1}}\right),
&0<a<\frac1L,\\[4pt]
\Theta\left(\log(e+T)\right),
&a=\frac1L,\\[4pt]
\Theta(1),
&\frac1L<a<1.
\end{cases}
\end{equation}
When $a=1$, \Cref{lem:disc-cumulative-time} gives
$S_t=\Theta(\log(e+t))$, while each summand in
\eqref{eq:postnorm-alpha-rho-xi} is at most
$C(t+t_0)^{-2}$.  Therefore, $\Xi_T=\Theta(1)$ also when $a=1$.
Dividing \eqref{eq:postnorm-xi-explicit} by $1+S_T$ and applying these
estimates for $S_T$, we obtain
\begin{equation}\label{eq:postnorm-tracking-rate-explicit}
\frac{\Xi_T}{1+S_T}
=
\begin{cases}
\Theta\left(T^{-\frac{L-2+a}{L-1}}\right),
&0<a<\frac1L,\\[4pt]
\Theta\left(
\dfrac{\log(e+T)}{T^{(L-1)/L}}
\right),
&a=\frac1L,\\[8pt]
\Theta\left(T^{-(1-a)}\right),
&\frac1L<a<1,\\[4pt]
\Theta\left((\log(e+T))^{-1}\right),
&a=1.
\end{cases}
\end{equation}

We next evaluate the moving target term in
\eqref{eq:postnorm-rate-def}.  Applying
\eqref{eq:app-log-scale} and \eqref{eq:app-rate-scale-relation} to the
estimates for $S_T$ in \Cref{lem:disc-cumulative-time} gives
\begin{equation}\label{eq:postnorm-original-rate-explicit}
\rho_L(S_T)
=
\begin{cases}
\Theta\left(\dfrac{\log(e+T)}{T^{1-a}}\right),
&L=2,\quad 0<a<1,\\[8pt]
\Theta\left(\dfrac{\log\log(e+T)}{\log(e+T)}\right),
&L=2,\quad a=1,\\[8pt]
\Theta\left(T^{-\frac{1-a}{L-1}}\right),
&L>2,\quad 0<a<1,\\[6pt]
\Theta\left((\log(e+T))^{-\frac1{L-1}}\right),
&L>2,\quad a=1.
\end{cases}
\end{equation}

It remains to compare \eqref{eq:postnorm-tracking-rate-explicit} and
\eqref{eq:postnorm-original-rate-explicit}.  When $0<a<1/L$, the
tracking term is dominant precisely when
$L-2+a<1-a$, or equivalently $L<3$ and
$a<(3-L)/2$.  Thus, for $L=2$, the tracking term determines the
rate when $0<a<1/2$, while the two terms both have order
$\log(e+T)/T^{1/2}$ at $a=1/2$.  For $2<L<3$, it determines the
rate when $0<a<(3-L)/2$.  In all remaining cases, the moving target term
is dominant or the two terms have the same order.  Hence,
substituting \eqref{eq:postnorm-tracking-rate-explicit} and
\eqref{eq:postnorm-original-rate-explicit} into
\eqref{eq:postnorm-rate-def} yields
$$
\Delta_T^{\rm post}
=
\Theta\left(\mathfrak R_{L,a}(T)\right).
$$
Applying \eqref{eq:postnorm-bregman-conclusion} and
\eqref{eq:postnorm-margin-conclusion} proves
\eqref{eq:postnorm-explicit-bregman-rate} and
\eqref{eq:postnorm-explicit-margin-rate}, respectively.
\end{proof}

\subsection{Proof of \Cref{thm:postnorm-descent}}

\paragraph{Proof overview.}
The proof follows the moving target strategy of
\Cref{app:descent-proof}, with
$r_t:=\psinorm{w_t}$,
$R_t:=\max_{0\le s\le t}r_s$, and
$v_t:=(R_t+\lambda)u$.  We first use the representation
$M_t=-\sum_i c_{i,t}a_i$, where $c_{i,t}>0$, to establish alignment,
growth of the dual and primal iterates, and bounds for one mirror step in
\Cref{lem:postnorm-alignment-growth}.  This part does not require the EMA to
track the current gradient.

We next use \Cref{ass:postnorm-relative-curvature} to convert the primal
increment bound into the relative gradient variation estimate in
\Cref{lem:postnorm-relative-gradient}.  The decay estimate and cumulative
bound for $\rho_t$ in \Cref{lem:postnorm-clock} then allow us to control
the geometric convolution in the EMA recursion, and
\Cref{lem:postnorm-ema-tracking} shows that the normalized EMA direction
satisfies
$\bar b_t=b_t+e_t$, where
$\dualnorm{e_t}=O(\rho_t)$.  This tracking estimate replaces the
exact discrete derivative and summation by parts used for the main
recursion.

Finally, \Cref{lem:postnorm-one-step} retains the ray comparison for
$b_t$ and keeps the perturbation $e_t$ explicit.  The scalar estimate
in \Cref{lem:postnorm-scalar-radial} and the radial argument in
\Cref{lem:postnorm-radial-lower} control the cross term generated by the
movement of $v_t$.  Substituting these estimates into the Bregman
telescope cancels the terms of order $R_T^L$, leaving the additional
tracking remainder $O(\Xi_T R_T)$.  After rescaling by $R_T$,
\Cref{lem:normalization-transfer} converts the resulting moving target
estimate into the directional and margin bounds in
\Cref{thm:postnorm-descent}.

\paragraph{Alignment, growth, and mirror step bounds.}

We first establish alignment and radial growth from the representation
$M_t=-\sum_i c_{i,t}a_i$ with $c_{i,t}>0$.  This argument does not
compare $M_t$ with $G_t$, and therefore determines the scale of one
primal step before the tracking estimate is used.

\begin{appendixlemma}\label{lem:postnorm-alignment-growth}
Under the assumptions of \Cref{thm:postnorm-descent}, for every $t\ge0$,
\begin{equation}\label{eq:postnorm-alignment}
        M_t\ne0,
        \qquad
        \dualnorm{\bar b_t}=1,
        \qquad
        \ip{\bar b_t}{u}
        \le-\frac{\widehat\gamma}{C_X}.
\end{equation}
Let
$$
        r_t:=\psinorm{w_t},
        \qquad
        R_t:=\max_{0\le s\le t}r_s.
$$
Then
\begin{equation}\label{eq:postnorm-growth}
        \dualnorm{\theta_t}=\Theta(S_t),
        \qquad
        r_t=\Theta(S_t^{1/(L-1)}),
        \qquad
        R_t=\Theta(S_t^{1/(L-1)}).
\end{equation}
Furthermore,
\begin{equation}\label{eq:postnorm-primal-increment}
        \psinorm{w_{t+1}-w_t}
        =
        O\left(\eta_t(1+S_t)^{-\alpha_L}\right),
\end{equation}
and, with $D_t:=\Dpsi(w_t,w_{t+1})$,
\begin{equation}\label{eq:postnorm-step-bregman}
        D_t
        =
        O\left(\eta_t^2(1+S_t)^{-\alpha_L}\right),
        \qquad
        \sum_{t<T}D_t=O(\Xi_T).
\end{equation}
\end{appendixlemma}

\begin{proof}
For each $i\in[n]$, define
$q_i(w):=-\ell'(\ip{a_i}{w})>0$.  Unrolling the EMA recursion in
\eqref{eq:postnorm-mirror-descent}, we obtain
\begin{equation}\label{eq:postnorm-cone-expansion}
        M_t
        =
        -\sum_{i=1}^n c_{i,t}a_i,
        \qquad
        c_{i,t}:=
        \frac{1-\beta}{n}
        \sum_{s=0}^t\beta^{t-s}q_i(w_s)>0.
\end{equation}
Since $\ip{a_i}{u}\ge\widehat\gamma$ and
$\dualnorm{a_i}\le C_X$,
\begin{align}
        \ip{M_t}{u}
        &\le-\widehat\gamma\sum_i c_{i,t},
        \label{eq:postnorm-cone-inner}\\
        \dualnorm{M_t}
        &\le C_X\sum_i c_{i,t}.
        \label{eq:postnorm-cone-norm}
\end{align}
Here, \eqref{eq:postnorm-cone-inner} uses
$\ip{a_i}{u}\ge\widehat\gamma$, while
\eqref{eq:postnorm-cone-norm} follows from
$\dualnorm{a_i}\le C_X$ and the triangle inequality.  In particular,
\eqref{eq:postnorm-cone-inner} implies $M_t\ne0$.  Dividing
\eqref{eq:postnorm-cone-inner} by
\eqref{eq:postnorm-cone-norm} then gives
$$
        \ip{\bar b_t}{u}
        =
        \frac{\ip{M_t}{u}}{\dualnorm{M_t}}
        \le-\frac{\widehat\gamma}{C_X}.
$$
This proves \eqref{eq:postnorm-alignment}.

We next derive the growth estimates.  Unrolling
\eqref{eq:postnorm-mirror-descent} gives
$$
        \theta_t=\theta_0-\sum_{s<t}\eta_s\bar b_s.
$$
Taking the inner product with $u$ and applying
\eqref{eq:postnorm-alignment} yields
$$
        \ip{\theta_t}{u}
        \ge
        \ip{\theta_0}{u}
        +
        \frac{\widehat\gamma}{C_X}S_t.
$$
Hence $\dualnorm{\theta_t}=\Omega(S_t)$.  Conversely,
$\dualnorm{\bar b_s}=1$ gives
$$
        \dualnorm{\theta_t}
        \le\dualnorm{\theta_0}+S_t
        =O(S_t).
$$
Consequently, $\dualnorm{\theta_t}=\Theta(S_t)$.  Property (vi) in
\Cref{lem:app-smoothed-conjugate} then implies
$$
        r_t
        =
        \Theta\left(\dualnorm{\theta_t}^{1/(L-1)}\right)
        =
        \Theta\left(S_t^{1/(L-1)}\right).
$$
Since $R_t\ge r_t$, this proves the corresponding lower bound for $R_t$.
Conversely, the monotonicity of $S_t$ and the upper bound for $r_t$
imply
$$
        R_t
        =
        \max_{0\le s\le t}r_s
        =
        O\left(S_t^{1/(L-1)}\right),
$$
where the finite prefix preceding the asymptotic estimate is absorbed into
the constant.  This proves \eqref{eq:postnorm-growth}.

It remains to control one mirror step.  Set
$$
        \delta_t:=\theta_{t+1}-\theta_t=-\eta_t\bar b_t,
        \qquad
        \zeta_t(s):=\theta_t+s\delta_t,
        \quad 0\le s\le1.
$$
By \eqref{eq:postnorm-alignment},
$\dualnorm{\delta_t}=\eta_t$.  Moreover,
\eqref{eq:postnorm-growth} and
$\eta_t/(1+S_t)\to0$ imply that, for all sufficiently large $t$,
$$
        \dualnorm{\zeta_t(s)}
        \ge
        \dualnorm{\theta_t}-\eta_t
        \ge c(1+S_t)
$$
uniformly in $s\in[0,1]$.  The fundamental theorem of calculus and
\eqref{eq:dual-smoothness} therefore give
\begin{align*}
        \psinorm{w_{t+1}-w_t}
        &\le
        \int_0^1
        \psinorm{\nabla^2\psi^*(\zeta_t(s))\delta_t}\dd s\\
        &\le
        C\eta_t(1+S_t)^{L^*-2}
        =
        C\eta_t(1+S_t)^{-\alpha_L},
\end{align*}
which proves \eqref{eq:postnorm-primal-increment}.  By property (iv) in
\Cref{lem:app-bregman-identities},
$$
        D_t
        =
        D_{\psi^*}(\theta_{t+1},\theta_t).
$$
Taylor's formula and the same dual Hessian estimate yield
\begin{align*}
        D_t
        &=
        \int_0^1(1-s)
        \ip{\delta_t}
        {\nabla^2\psi^*(\zeta_t(s))\delta_t}\dd s\\
        &\le
        C\eta_t^2(1+S_t)^{-\alpha_L}.
\end{align*}
The same bounds remain valid after enlarging the constants to absorb
finitely many initial indices.  Summing the estimate for $D_t$ and using
\eqref{eq:postnorm-alpha-rho-xi} proves
\eqref{eq:postnorm-step-bregman}, which completes the proof.
\end{proof}

\paragraph{Relative gradient variation and EMA tracking.}

We now relate the change in the loss gradient to the primal increment in
\eqref{eq:postnorm-primal-increment}.  This is the only step that uses
\Cref{ass:postnorm-relative-curvature}.  The separation condition provides
a lower bound for the norm of the full gradient, so the argument does not
require a condition that prevents cancellation in each coordinate.

\begin{appendixlemma}\label{lem:postnorm-relative-gradient}
Under
\Cref{ass:loss,ass:data_separation,ass:data_bound,ass:postnorm-relative-curvature},
there are constants $C_0,C_1<\infty$ such that, for all
$w,z\in\R^d$,
\begin{equation}\label{eq:postnorm-finite-gradient-variation}
        \frac{\dualnorm{\nabla\Loss(z)-\nabla\Loss(w)}}
        {\dualnorm{\nabla\Loss(w)}}
        \le
        C_0\left(
        \exp\bigl(C_1\psinorm{z-w}\bigr)-1
        \right).
\end{equation}
Consequently, along \eqref{eq:postnorm-mirror-descent},
\begin{equation}\label{eq:postnorm-relative-gradient-step}
        \frac{\dualnorm{G_t-G_{t-1}}}{\dualnorm{G_t}}
        =
        O(\rho_{t-1}),
        \qquad
        \frac{\dualnorm{G_{t-1}}}{\dualnorm{G_t}}
        =
        1+O(\rho_{t-1}).
\end{equation}
\end{appendixlemma}

\begin{proof}
Let $q(s):=-\ell'(s)>0$.  By
\eqref{eq:postnorm-relative-curvature},
$$
        \left|\frac{\dd}{\dd s}\log q(s)\right|
        =
        \frac{\ell''(s)}{-\ell'(s)}
        \le\kappa_\ell.
$$
Integrating this logarithmic derivative between
$\ip{a_i}{w}$ and $\ip{a_i}{z}$, and then applying
$\lvert\ip{a_i}{z-w}\rvert
\le C_X\psinorm{z-w}$, gives
\begin{equation}\label{eq:postnorm-weight-ratio}
        \exp\bigl(-\kappa_\ell C_X\psinorm{z-w}\bigr)
        \le
        \frac{q(\ip{a_i}{z})}{q(\ip{a_i}{w})}
        \le
        \exp\bigl(\kappa_\ell C_X\psinorm{z-w}\bigr).
\end{equation}
Then applying the triangle
inequality, we obtain
\begin{align}
        \dualnorm{\nabla\Loss(z)-\nabla\Loss(w)}
        &\le
        C_X\left(
        \exp(\kappa_\ell C_X\psinorm{z-w})-1
        \right)
        \frac1n\sum_i q(\ip{a_i}{w}).
        \label{eq:postnorm-gradient-difference}
\end{align}
To obtain a lower bound with the same scalar weights, we use
$\psinorm{u}=1$ and
$\ip{a_i}{u}\ge\widehat\gamma$:
\begin{align}
        \dualnorm{\nabla\Loss(w)}
        &\ge-\ip{\nabla\Loss(w)}{u}\nonumber\\
        &=
        \frac1n\sum_iq(\ip{a_i}{w})\ip{a_i}{u}\nonumber\\
        &\ge
        \frac{\widehat\gamma}{n}
        \sum_iq(\ip{a_i}{w}).
        \label{eq:postnorm-gradient-lower}
\end{align}
Dividing \eqref{eq:postnorm-gradient-difference} by
\eqref{eq:postnorm-gradient-lower} proves
\eqref{eq:postnorm-finite-gradient-variation}.

We next specialize \eqref{eq:postnorm-finite-gradient-variation} to two
consecutive iterates.  Applying it with $z=w_t$ and
$w=w_{t-1}$, and then using
\eqref{eq:postnorm-primal-increment}, gives
$$
        \frac{\dualnorm{G_t-G_{t-1}}}
        {\dualnorm{G_{t-1}}}
        =
        O(\rho_{t-1}).
$$
By \Cref{lem:postnorm-clock}, $\rho_t\to0$.  The triangle and reverse
triangle inequalities therefore imply
$\dualnorm{G_t}/\dualnorm{G_{t-1}}=1+O(\rho_{t-1})$.
Inverting this norm ratio and substituting it into the estimate for
$\dualnorm{G_t-G_{t-1}}/\dualnorm{G_{t-1}}$ proves both conclusions in
\eqref{eq:postnorm-relative-gradient-step}.  Enlarging the constants
absorbs the finitely many initial indices.
\end{proof}

The next lemma records the scale and cumulative variation of
$\rho_t$.  The resulting bounds ensure that the contraction induced by
the fixed momentum parameter dominates the variation of the current
gradient in the EMA recursion.

\begin{appendixlemma}\label{lem:postnorm-clock}
Under \Cref{ass:poly-stepsize}, $\rho_t\to0$ and
\begin{equation}\label{eq:postnorm-rho-asymptotics}
        \rho_t=
        \begin{cases}
        \Theta\left(t^{-\frac{L-2+a}{L-1}}\right),
        &0<a<1,\\[4pt]
        \Theta\left(
        t^{-1}(\log(e+t))^{-\alpha_L}
        \right),
        &a=1.
        \end{cases}
\end{equation}
Moreover,
\begin{equation}\label{eq:postnorm-rho-slow}
        \rho_{\lfloor t/2\rfloor}=O(\rho_t),
        \qquad
        \sum_{s<t}\rho_s
        =
        O\left((1+S_t)^{1/(L-1)}\right)
        =
        o(t).
\end{equation}
\end{appendixlemma}

\begin{proof}
Substituting the estimates for $S_t$ from
\Cref{lem:disc-cumulative-time} into
\eqref{eq:postnorm-alpha-rho-xi} yields
\eqref{eq:postnorm-rho-asymptotics}.  In particular,
$\rho_t\to0$, and the explicit orders also give
$\rho_{\lfloor t/2\rfloor}=O(\rho_t)$.

It remains to bound the partial sums of $\rho_t$.  Define
$F(s):=(1+s)^{1/(L-1)}$.  Since
$$
        F'(s)=\frac1{L-1}(1+s)^{-\alpha_L},
$$
the mean value theorem gives, for some
$\xi_t\in[S_t,S_{t+1}]$,
$$
        F(S_{t+1})-F(S_t)
        =
        \frac{\eta_t}{L-1}
        (1+\xi_t)^{-\alpha_L}.
$$
Since $\eta_t/(1+S_t)\to0$, the factors
$(1+\xi_t)^{-\alpha_L}$ and
$(1+S_t)^{-\alpha_L}$ are uniformly comparable after a finite prefix.
Thus
$$
        \rho_t
        \le
        C\bigl(F(S_{t+1})-F(S_t)\bigr).
$$
Summing this inequality over $t$ proves the first bound in
\eqref{eq:postnorm-rho-slow}.  If $0<a<1$, then
$$
        (1+S_t)^{1/(L-1)}
        =
        O\left(t^{\frac{1-a}{L-1}}\right)
        =
        o(t),
$$
where the last relation uses $L\ge2$ and $a>0$.  If $a=1$, the same
conclusion follows from
$(1+S_t)^{1/(L-1)}
=O((\log(e+t))^{1/(L-1)})$.  This proves the second relation in
\eqref{eq:postnorm-rho-slow}.
\end{proof}

We can now compare the gradient EMA with the current gradient.
The next lemma first controls their relative difference and then transfers
the relative difference estimate through normalization to obtain the
directional perturbation used in the moving target argument.

\begin{appendixlemma}\label{lem:postnorm-ema-tracking}
Under the assumptions of \Cref{thm:postnorm-descent}, define
$$
        b_t:=\frac{G_t}{\dualnorm{G_t}},
        \qquad
        e_t:=\bar b_t-b_t.
$$
Then
\begin{equation}\label{eq:postnorm-direction-tracking}
        \dualnorm{e_t}=O(\rho_t).
\end{equation}
Consequently,
\begin{equation}\label{eq:postnorm-error-sums}
        1+\sum_{t<T}\eta_t\dualnorm{e_t}
        =
        O(\Xi_T),
        \qquad
        \sum_{t<T}\eta_t\dualnorm{e_t}R_t
        =
        O(\Xi_T R_T).
\end{equation}
\end{appendixlemma}

\begin{proof}
Set
$$
        E_t:=M_t-G_t,
        \qquad
        z_t:=\frac{\dualnorm{E_t}}{\dualnorm{G_t}}.
$$
The denominator is strictly positive by
\eqref{eq:postnorm-gradient-lower}.  Subtracting $G_t$ from the EMA
recursion in \eqref{eq:postnorm-mirror-descent} gives
$$
        E_t
        =
        \beta\bigl(E_{t-1}+G_{t-1}-G_t\bigr).
$$
Taking the dual norm, dividing by $\dualnorm{G_t}$, and applying both
estimates in \eqref{eq:postnorm-relative-gradient-step}, we obtain, for all
sufficiently large $t$,
\begin{equation}\label{eq:postnorm-tracking-recursion}
        z_t
        \le
        \beta(1+C\rho_{t-1})z_{t-1}
        +C\rho_{t-1}.
\end{equation}
Fix $q_\beta\in(\beta,1)$.  Since $\rho_t\to0$ by
\Cref{lem:postnorm-clock}, there exists $t_0$ such that
$\beta(1+C\rho_{t-1})\le q_\beta$ whenever $t\ge t_0$.
Iterating \eqref{eq:postnorm-tracking-recursion} from $t_0$ to $t$
yields
\begin{equation}\label{eq:postnorm-geometric-convolution}
        z_t
        \le
        q_\beta^{t-t_0}z_{t_0}
        +
        C\sum_{s=t_0}^{t-1}
        q_\beta^{t-1-s}\rho_s.
\end{equation}

We split the convolution in
\eqref{eq:postnorm-geometric-convolution} at $\lfloor t/2\rfloor$.
Both $\eta_s$ and
$(1+S_s)^{-\alpha_L}$ are nonincreasing, so $\rho_s$ is
nonincreasing.  Hence, for
$s\ge\lfloor t/2\rfloor$, \Cref{lem:postnorm-clock} gives
$$
        \rho_s
        \le
        \rho_{\lfloor t/2\rfloor}
        =
        O(\rho_t).
$$
The corresponding part of the geometric convolution is therefore
$O(\rho_t)$.  For $s<\lfloor t/2\rfloor$, the geometric factor
is at most $q_\beta^{t/2-1}$.  Combining this exponential factor with
$\sum_{s<t}\rho_s=o(t)$ from \eqref{eq:postnorm-rho-slow} and the explicit
orders in \eqref{eq:postnorm-rho-asymptotics} shows that both the earlier
part of the convolution and the initial term in
\eqref{eq:postnorm-geometric-convolution} are $o(\rho_t)$.  Hence,
\begin{equation}\label{eq:postnorm-gradient-tracking}
        \frac{\dualnorm{M_t-G_t}}{\dualnorm{G_t}}
        =
        O(\rho_t).
\end{equation}

For any nonzero vectors $x,y$ in a normed space,
$$
        \left\|
        \frac{x}{\|x\|}-\frac{y}{\|y\|}
        \right\|
        \le
        \frac{2\|x-y\|}{\|y\|}.
$$
This inequality follows by adding and subtracting $x/\|y\|$, applying
the triangle inequality, and then using the reverse triangle inequality.
Applying it with $x=M_t$, $y=G_t$, and the dual norm, and then invoking
\eqref{eq:postnorm-gradient-tracking}, proves
\eqref{eq:postnorm-direction-tracking}.

Finally, substituting \eqref{eq:postnorm-direction-tracking} and the
definition of $\rho_t$ from
\eqref{eq:postnorm-alpha-rho-xi}, we obtain
\begin{align*}
        \sum_{t<T}\eta_t\dualnorm{e_t}
        &\le
        C_\beta\sum_{t<T}
        \eta_t^2(1+S_t)^{-\alpha_L}
        =
        O(\Xi_T).
\end{align*}
Adding one absorbs the finite initial prefix.  Since $R_t\le R_T$, the
second estimate in \eqref{eq:postnorm-error-sums} follows from the first.
\end{proof}

\paragraph{Perturbed moving target argument.}

The normalized current gradient $b_t$, rather than $\bar b_t$, retains
the sign from the ray comparison.  We therefore write
$\bar b_t=b_t+e_t$ and keep the tracking error explicit.

\begin{appendixlemma}\label{lem:postnorm-one-step}
Under the assumptions of \Cref{thm:postnorm-descent}, let
$\lambda\ge0$ be the offset from \Cref{lem:ray-comparison}, and set
$$
        v_t:=(R_t+\lambda)u.
$$
For every sufficiently large $t$,
\begin{equation}\label{eq:postnorm-one-step}
        \Dpsi(v_t,w_{t+1})
        \le
        \Dpsi(v_t,w_t)+D_t
        +\eta_t\ip{e_t}{v_t-w_t}.
\end{equation}
Moreover,
\begin{equation}\label{eq:postnorm-one-step-error-sum}
        \sum_{t<T}\eta_t
        \left|\ip{e_t}{v_t-w_t}\right|
        =
        O(\Xi_T R_T).
\end{equation}
\end{appendixlemma}

\begin{proof}
Property (v) in \Cref{lem:app-bregman-identities} and
\eqref{eq:postnorm-mirror-descent} give
\begin{align}
        \Dpsi(v_t,w_{t+1})
        &=
        \Dpsi(v_t,w_t)+D_t
        -\ip{\theta_{t+1}-\theta_t}{v_t-w_t}\nonumber\\
        &=
        \Dpsi(v_t,w_t)+D_t
        +\eta_t\ip{b_t+e_t}{v_t-w_t}.
        \label{eq:postnorm-one-step-proof}
\end{align}
By \eqref{eq:postnorm-growth}, $r_t\to\infty$.  Since
$R_t+\lambda\ge r_t+\lambda$, applying
\Cref{lem:ray-comparison} with $w=w_t$ and $c=R_t+\lambda$ gives
$\ip{b_t}{v_t-w_t}\le0$ for every sufficiently large $t$.
Substituting this inequality into
\eqref{eq:postnorm-one-step-proof} proves
\eqref{eq:postnorm-one-step}.  Furthermore,
$$
        \psinorm{v_t-w_t}
        \le R_t+\lambda+r_t
        =O(R_t).
$$
By duality,
$$
        \eta_t
        \left|\ip{e_t}{v_t-w_t}\right|
        \le
        C\eta_t\dualnorm{e_t}R_t.
$$
Summing this inequality and applying
\eqref{eq:postnorm-error-sums} proves
\eqref{eq:postnorm-one-step-error-sum}, after enlarging the constant to
absorb the finite initial prefix.
\end{proof}

The next lemma isolates the scalar estimate used to convert changes in
$r_t^L$ into a lower bound of order $r_t^{L-1}$.  It is the discrete
counterpart of the radial integral in the flow analysis and the same bridge
between the mirror step and the radial lower bound used in
\Cref{lem:disc-h-lower}.

\begin{appendixlemma}\label{lem:postnorm-scalar-radial}
Under the assumptions of \Cref{thm:postnorm-descent}, for all sufficiently
large $t$,
\begin{equation}\label{eq:postnorm-scalar-radial-sum}
        \sum_{s<t}
        \frac{(L-1)(r_{s+1}^L-r_s^L)-D_s}
        {r_s+\lambda}
        \ge
        Lr_t^{L-1}
        -Cr_t^{L-2}\Lambda_L(S_t)-C.
\end{equation}
\end{appendixlemma}

\begin{proof}
We may discard a finite initial prefix because it contributes only a
constant.  Define
$$
        \mathcal H(r)
        :=
        \int_1^r
        \frac{L(L-1)s^{L-1}}{s+\lambda}\dd s.
$$
Since
$$
        \frac{s^{L-1}}{s+\lambda}
        =
        s^{L-2}
        -
        \frac{\lambda s^{L-2}}{s+\lambda},
$$
direct integration gives, for $r\ge1$,
\begin{equation}\label{eq:postnorm-H-lower}
        \mathcal H(r)
        \ge
        Lr^{L-1}
        -Cr^{L-2}\Lambda_L(r)-C.
\end{equation}
Indeed, the second integral is $O(\log(e+r))$ when $L=2$ and
$O(r^{L-2})$ when $L>2$.

Let $\delta_s:=r_{s+1}-r_s$.  By the reverse triangle inequality and
\eqref{eq:postnorm-primal-increment},
$$
        |\delta_s|
        \le
        C\eta_s(1+S_s)^{-\alpha_L},
        \qquad
        r_s=\Theta\left((1+S_s)^{1/(L-1)}\right).
$$
Consequently,
$$
        \frac{|\delta_s|}{1+r_s}
        =
        O\left(\frac{\eta_s}{1+S_s}\right)
        \longrightarrow0.
$$
Thus, for all sufficiently large $s$, every point on the segment between
$r_s$ and $r_{s+1}$ is comparable to $1+r_s$.  Taylor expansion of
$r^L$ along this segment gives
\begin{equation}\label{eq:postnorm-power-taylor}
        r_{s+1}^L-r_s^L
        =
        Lr_s^{L-1}\delta_s
        +
        O\left((1+r_s)^{L-2}\delta_s^2\right).
\end{equation}
Since
$$
        \mathcal H'(r)
        =
        \frac{L(L-1)r^{L-1}}{r+\lambda},
$$
substituting \eqref{eq:postnorm-power-taylor} yields
\begin{equation}\label{eq:postnorm-H-derivative}
        \frac{(L-1)(r_{s+1}^L-r_s^L)}{r_s+\lambda}
        =
        \mathcal H'(r_s)\delta_s
        +
        O\left((1+r_s)^{L-3}\delta_s^2\right).
\end{equation}
On the other hand, a second Taylor expansion gives
\begin{equation}\label{eq:postnorm-H-taylor}
        \mathcal H(r_{s+1})-\mathcal H(r_s)
        =
        \mathcal H'(r_s)\delta_s
        +
        O\left((1+r_s)^{L-3}\delta_s^2\right),
\end{equation}
because direct differentiation shows that
$$
        \mathcal H''(r)
        =
        L(L-1)
        \frac{(L-2)r^{L-1}+(L-1)\lambda r^{L-2}}
        {(r+\lambda)^2}
        =
        O\left((1+r)^{L-3}\right).
$$
Combining \eqref{eq:postnorm-H-derivative} and
\eqref{eq:postnorm-H-taylor}, and then using the estimates for
$\delta_s$ and $r_s$, we obtain
\begin{align}
        \frac{(L-1)(r_{s+1}^L-r_s^L)}{r_s+\lambda}
        &\ge
        \mathcal H(r_{s+1})-\mathcal H(r_s)
        -
        C(1+r_s)^{L-3}\delta_s^2\nonumber\\
        &\ge
        \mathcal H(r_{s+1})-\mathcal H(r_s)
        -
        C\frac{\eta_s^2}{1+S_s}.
        \label{eq:postnorm-H-comparison}
\end{align}
Moreover, \eqref{eq:postnorm-step-bregman} and
\eqref{eq:postnorm-growth} imply
\begin{equation}\label{eq:postnorm-radial-defect}
        \frac{D_s}{r_s+\lambda}
        =
        O\left(\frac{\eta_s^2}{1+S_s}\right).
\end{equation}
By \Cref{lem:disc-cumulative-time},
$\sum_s\eta_s^2/(1+S_s)=O(1)$.  Summing
\eqref{eq:postnorm-H-comparison}, subtracting the defects using
\eqref{eq:postnorm-radial-defect}, and applying
\eqref{eq:postnorm-H-lower}, we obtain
$$
        \sum_{s<t}
        \frac{(L-1)(r_{s+1}^L-r_s^L)-D_s}
        {r_s+\lambda}
        \ge
        Lr_t^{L-1}
        -Cr_t^{L-2}\Lambda_L(r_t)-C.
$$
When $L=2$, the growth estimate makes
$\log(e+r_t)=O(\log(e+S_t))$; when $L>2$, both scale functions equal
one.  Therefore,
$r_t^{L-2}\Lambda_L(r_t)
=O(r_t^{L-2}\Lambda_L(S_t))$, which proves
\eqref{eq:postnorm-scalar-radial-sum}.
\end{proof}

We next use the scalar estimate to lower bound
$h_t=\ip{\theta_t}{u}$.  As in
\Cref{lem:disc-h-lower}, this radial bound is then integrated only at the
times when the running maximum $R_t$ increases, which controls the cross
term produced by the movement of $v_t$.

\begin{appendixlemma}\label{lem:postnorm-radial-lower}
Under the assumptions of \Cref{thm:postnorm-descent}, define
$$
        h_t:=\ip{\theta_t}{u}.
$$
For every sufficiently large $t$,
\begin{equation}\label{eq:postnorm-radial-lower}
        h_t
        \ge
        Lr_t^{L-1}
        -Cr_t^{L-2}\Lambda_L(S_t)
        -C_\beta\Xi_t.
\end{equation}
Consequently,
\begin{equation}\label{eq:postnorm-cross-lower}
        \sum_{t<T}
        \ip{\theta_{t+1}}{v_{t+1}-v_t}
        \ge
        R_T^L
        -C R_T^{L-1}\Lambda_L(S_T)
        -C_\beta\Xi_T R_T.
\end{equation}
\end{appendixlemma}

\begin{proof}
We discard the finite prefix before the ray comparison applies; its
contribution is absorbed by the final constant because $\Xi_t\ge1$.
From
\eqref{eq:postnorm-mirror-descent} and
$\bar b_t=b_t+e_t$,
$$
        h_{t+1}-h_t
        =
        -\eta_t\ip{b_t+e_t}{u}.
$$
Applying \Cref{lem:ray-comparison} with
$c=r_t+\lambda$ gives
$$
        -\eta_t\ip{b_t}{u}
        \ge
        -\frac{\eta_t\ip{b_t}{w_t}}{r_t+\lambda}.
$$
Since
$-\eta_tb_t=(\theta_{t+1}-\theta_t)+\eta_te_t$, we have
\begin{align}
        -\eta_t\ip{b_t}{w_t}
        &=
        \ip{\theta_{t+1}-\theta_t}{w_t}
        +\eta_t\ip{e_t}{w_t}\nonumber\\
        &=
        (L-1)(\psi(w_{t+1})-\psi(w_t))-D_t
        +\eta_t\ip{e_t}{w_t}\nonumber\\
        &=
        (L-1)(r_{t+1}^L-r_t^L)-D_t
        +\eta_t\ip{e_t}{w_t}.
        \label{eq:postnorm-radial-identity}
\end{align}
Here the second equality follows from the definition of $D_t$ and Euler
homogeneity, and the last equality follows from
$\psi(w_t)=r_t^L$.
Substituting \eqref{eq:postnorm-radial-identity} into the ray comparison
bound and then into the increment of $h_t$, we obtain
\begin{equation}\label{eq:postnorm-radial-increment}
        h_{t+1}-h_t
        \ge
        \frac{(L-1)(r_{t+1}^L-r_t^L)-D_t}
        {r_t+\lambda}
        +
        \eta_t\left\langle
        e_t,\frac{w_t}{r_t+\lambda}-u
        \right\rangle.
\end{equation}
Since $\lambda\ge0$ and $\psinorm{u}=1$,
$$
        \psinorm{\frac{w_t}{r_t+\lambda}-u}
        \le
        \frac{r_t}{r_t+\lambda}+1
        \le2.
$$
Therefore, the first estimate in
\eqref{eq:postnorm-error-sums} gives
$$
        \sum_{s<t}
        \eta_s\left\langle
        e_s,\frac{w_s}{r_s+\lambda}-u
        \right\rangle
        \ge
        -2\sum_{s<t}\eta_s\dualnorm{e_s}
        \ge
        -C_\beta\Xi_t.
$$
Summing \eqref{eq:postnorm-radial-increment} and applying
\Cref{lem:postnorm-scalar-radial} proves
\eqref{eq:postnorm-radial-lower}.

It remains to control the movement of the comparison target.  Since
$$
        v_{t+1}-v_t=(R_{t+1}-R_t)u,
$$
we have
\begin{equation}\label{eq:postnorm-cross-expansion}
        \sum_{t<T}
        \ip{\theta_{t+1}}{v_{t+1}-v_t}
        =
        \sum_{t<T}h_{t+1}(R_{t+1}-R_t).
\end{equation}
Whenever $R_{t+1}>R_t$, one has
$r_{t+1}=R_{t+1}$.  Applying
\eqref{eq:postnorm-radial-lower} at time $t+1$ in
\eqref{eq:postnorm-cross-expansion}, and using the monotonicity of
$R_t$, $S_t$, and $\Xi_t$, yields
\begin{align*}
        \sum_{t<T}
        \ip{\theta_{t+1}}{v_{t+1}-v_t}
        &\ge
        \sum_{t<T}
        L R_{t+1}^{L-1}(R_{t+1}-R_t)\\
        &\quad
        -C R_T^{L-2}\Lambda_L(S_T)
        \sum_{t<T}(R_{t+1}-R_t)\\
        &\quad
        -C_\beta\Xi_T
        \sum_{t<T}(R_{t+1}-R_t).
\end{align*}
The first sum is at least $R_T^L-R_0^L$, because
$$
        L R_{t+1}^{L-1}(R_{t+1}-R_t)
        \ge
        R_{t+1}^L-R_t^L.
$$
The other two increment sums equal $R_T-R_0$.  Substituting these three
estimates into \eqref{eq:postnorm-cross-expansion} proves
\eqref{eq:postnorm-cross-lower}.
\end{proof}

\paragraph{Completion of the proof.}

The preceding lemmas control every term in the moving target Bregman
telescope.  We now combine them, rescale the resulting estimate, and pass
from normalization by $R_T$ to normalization by $r_T$.

\begin{proof}
Property (vi) in \Cref{lem:app-bregman-identities} gives
\begin{equation}\label{eq:postnorm-target-change}
        \Dpsi(v_{t+1},w_{t+1})
        -
        \Dpsi(v_t,w_{t+1})
        =
        \psi(v_{t+1})-\psi(v_t)
        -
        \ip{\theta_{t+1}}{v_{t+1}-v_t}.
\end{equation}
Adding \eqref{eq:postnorm-one-step} and
\eqref{eq:postnorm-target-change}, summing over $t<T$, and absorbing the
finite initial prefix, we obtain
\begin{align}
        \Dpsi(v_T,w_T)
        &\le
        O(1)+\psi(v_T)
        -
        \sum_{t<T}
        \ip{\theta_{t+1}}{v_{t+1}-v_t}
        +
        \sum_{t<T}D_t\nonumber\\
        &\quad
        +
        \sum_{t<T}\eta_t
        \ip{e_t}{v_t-w_t}.
        \label{eq:postnorm-master-telescope}
\end{align}
Since $\psi(u)=1$ and $\psi$ is $L$-homogeneous,
$$
        \psi(v_T)=(R_T+\lambda)^L.
$$
Substituting
\eqref{eq:postnorm-cross-lower},
\eqref{eq:postnorm-step-bregman}, and
\eqref{eq:postnorm-one-step-error-sum} in
\eqref{eq:postnorm-master-telescope} gives
\begin{equation}\label{eq:postnorm-master-bound}
        \Dpsi(v_T,w_T)
        \le
        C R_T^{L-1}\Lambda_L(S_T)
        +
        C_\beta\Xi_T R_T
        +
        C_\beta\Xi_T+C,
\end{equation}
where
$(R_T+\lambda)^L-R_T^L=O(R_T^{L-1})$.
Dividing \eqref{eq:postnorm-master-bound} by $R_T^L$ and applying
property (i) in \Cref{lem:app-bregman-identities} gives
\begin{align}
        \Dpsi\left(
        \left(1+\frac{\lambda}{R_T}\right)u,
        \frac{w_T}{R_T}
        \right)
        &\le
        C\frac{\Lambda_L(S_T)}{R_T}
        +
        C_\beta\frac{\Xi_T}{R_T^{L-1}}
        +
        C_\beta\frac{\Xi_T}{R_T^L}.
        \label{eq:postnorm-scaled-target}
\end{align}
By \eqref{eq:postnorm-growth},
$$
        R_T^{L-1}=\Theta(S_T).
$$
Moreover,
$$
        \Xi_T
        \le1+Q_T
        =
        o(S_T),
$$
where the inequality follows from
$(1+S_t)^{-\alpha_L}\le1$, and the last relation follows from
\Cref{lem:disc-cumulative-time}.  In addition,
$\Lambda_L(S_T)/R_T\to0$ by
\eqref{eq:postnorm-growth} and the definition of $\Lambda_L$.
Consequently, \eqref{eq:postnorm-rate-def} gives
$\Delta_T^{\rm post}\to0$.  Substituting
$R_T^{L-1}=\Theta(S_T)$ and $\Xi_T=o(S_T)$ into
\eqref{eq:postnorm-scaled-target} shows that
\begin{equation}\label{eq:postnorm-scaled-rate}
        \Dpsi\left(
        \left(1+\frac{\lambda}{R_T}\right)u,
        \frac{w_T}{R_T}
        \right)
        =
        O(\Delta_T^{\rm post}),
\end{equation}

By \eqref{eq:postnorm-growth} and $\Lambda_L(S_T)\ge1$,
$$
        R_T^{-1}=O(\Delta_T^{\rm post}).
$$
Thus \eqref{eq:postnorm-scaled-rate} satisfies the hypothesis of
\Cref{lem:normalization-transfer} with
$\delta_T=\Delta_T^{\rm post}$.  Applying the lemma proves
\eqref{eq:postnorm-bregman-conclusion},
\eqref{eq:postnorm-margin-conclusion}, and
$$
        \frac{w_T}{\psinorm{w_T}}\longrightarrow u.
$$
The growth statement
\eqref{eq:postnorm-growth-conclusion} was proved in
\Cref{lem:postnorm-alignment-growth}, and the estimate
$\Xi_T=o(S_T)$ was established above.  The proof is complete.
\end{proof}

\begin{appendixremark}\label{rem:postnorm-scope}
The fixed value $\beta<1$ is essential to the geometric convolution in
\eqref{eq:postnorm-geometric-convolution}; the constants deteriorate as
$\beta\uparrow1$.  For a momentum parameter $\beta_t$ tending to $1$, we need a separate
comparison between the growing EMA window and the decay of $\rho_t$.
The theorem therefore does not follow by substituting
$\beta_t=\tau/(\tau+\eta_t)$ into the present proof.
\end{appendixremark}

\section{$\ell_p^p$ Potentials}
\label{app:unsmoothed-lp}

The Euclidean term in \eqref{eq:psi-eps} provides the global estimate
for the dual Hessian in \Cref{lem:smoothing-verification}.  
In this section, we show that this term can be omitted for the $\ell_p^p$
potential while retaining the directional and margin convergence results for
both the continuous and discrete dynamics at $\eps=0$.  

For the $\ell_p^p$ potential, all other properties used in our proofs, including positive definiteness, strict convexity,
homogeneity, Fenchel duality, and the Bregman identities, already hold at
$\eps=0$.  The sole obstruction is the loss of
regularity near the coordinate hyperplanes of the dual space: as a coordinate
of the dual variable approaches zero, the Hessian of the Fenchel conjugate
develops a singularity, and the global estimate in
\Cref{lem:smoothing-verification} need not hold.  It therefore remains to
establish the corresponding estimate along the dual directions visited by
the dynamics and the perturbation directions that arise in the proofs.  When
$p=2$, this obstruction is absent because
$\nabla^2\psi_2^*\equiv I$.  For $p>2$, we impose a cone separation
condition that keeps the relevant dual directions uniformly away from the
coordinate hyperplanes and yields the required estimate on an open set
containing the cone generated by the negative loss gradients.  We then show
that the dual trajectory of the flow and the interpolation segments arising
in the discrete updates eventually enter this set, so the restricted estimate
applies to every Hessian term used in the original proofs.  Consequently,
under the cone separation condition and the remaining assumptions of the
respective theorems, the conclusions of
\Cref{thm:flow,thm:descent-fixedbeta,thm:app-implicit-euler-ema} continue to hold
for the $\ell_p^p$ geometry at $\eps=0$; the flow result additionally
requires $m(0)\in\calS_X$.  Finally, we give a coordinatewise sign condition
on the signed data vectors that guarantees the required cone separation.  

For the remainder of this section, fix $p>2$ and set $q:=p/(p-1)$.  
The $\ell_p^p$ potential, its Fenchel conjugate, and the induced primal and dual norms are
\begin{equation}\label{eq:app-lp-geometry}
\begin{aligned}
        \psi_p(w)&:=\frac1p\norm{w}_p^p,
        &\qquad
        \psi_p^*(\theta)&=\frac1q\norm{\theta}_q^q,\\
        \norm{w}_{\psi_p}&=p^{-1/p}\norm{w}_p,
        &
        \norm{\theta}_{\psi_p,*}&=p^{1/p}\norm{\theta}_q.
\end{aligned}
\end{equation}

To state the separation condition and the Hessian estimate below, define
$$
\begin{aligned}
        J
        &:=\bigcup_{i\in[n]}\operatorname{supp}(a_i),
        \qquad
        \calS_X:=\operatorname{span}\{a_i:i\in[n]\},\\
        \mathcal C_{\ell}
        &:=\overline{\operatorname{cone}
        \{-\nabla\Loss(w):w\in\R^d\}},\\
        \calK_{\ell,p}
        &:=\mathcal C_{\ell}\cap\{\zeta:\norm{\zeta}_q=1\}.
\end{aligned}
$$
Here $\mathcal C_{\ell}$ consists of finite nonnegative combinations of
negative loss gradients and the closure ensures that all limits remain in
$\mathcal C_{\ell}$.  
It also makes $\calK_{\ell,p}$ a closed subset of
the $q$-unit sphere and hence compact, so the separation condition below
covers all possible limiting directions.

The following cone nondegeneracy assumption requires the directions in $\calK_{\ell,p}$ to
remain uniformly away from the hyperplanes
$\{\zeta:\zeta_j=0\}$, $j\in J$.
\begin{appendixassumption}\label{ass:loss-cone-separation}
There exists a constant $\delta_p>0$ such that
\begin{equation}\label{eq:app-loss-cone-separation}
        |\zeta_j|\ge\delta_p
        \qquad
        \text{for every }\zeta\in\calK_{\ell,p}\text{ and }j\in J.
\end{equation}
\end{appendixassumption}

The following result makes precise how the cone nondegeneracy condition restores the
restricted dual-Hessian estimate required for the analysis.
\begin{appendixlemma}
\label{lem:app-lp}
Define the active coordinate subspace
$$
        \mathcal E_J
        :=\{\xi\in\R^d:\xi_j=0\text{ for every }j\notin J\}.
$$
Under \Cref{ass:loss-cone-separation}, there exists an open set
$\mathcal O_{p,*}\subseteq\R^d\setminus\{0\}$ such that
$$
        \mathcal C_{\ell}\setminus\{0\}
        \subseteq
        \mathcal O_{p,*}.
$$
For $\theta\in\mathcal O_{p,*}$ and $\xi\in\mathcal E_J$, define
\begin{equation}\label{eq:app-lp-restricted-inverse-derivative}
        \bigl(H_{p,J}(\theta)\xi\bigr)_j
        :=
        \begin{cases}
        (q-1)|\theta_j|^{q-2}\xi_j, & j\in J,\\
        0, & j\notin J.
        \end{cases}
\end{equation}
Then there exists a constant $C_p<\infty$ such that
\begin{equation}\label{eq:app-lp-restricted-inverse-bound}
        \norm{H_{p,J}(\theta)\xi}_p
        \le
        C_p\norm{\theta}_q^{q-2}\norm{\xi}_q,
        \qquad
        \theta\in\mathcal O_{p,*},\quad \xi\in\mathcal E_J.
\end{equation}
\end{appendixlemma}

\begin{proof}
Define
$$
        \mathcal O_{p,*}:=
        \left\{\theta\in\R^d\setminus\{0\}:
        \min_{j\in J}|\theta_j|>
        \frac{\delta_p}{2}\norm{\theta}_q\right\}.
$$
Fix $\theta\in\mathcal C_{\ell}\setminus\{0\}$, and set
$$
        \bar\theta:=\frac{\theta}{\norm{\theta}_q}.
$$
Since $\mathcal C_{\ell}$ is a cone, $\bar\theta\in\mathcal C_{\ell}$,
and $\norm{\bar\theta}_q=1$ implies
$\bar\theta\in\calK_{\ell,p}$.  Therefore,
\Cref{ass:loss-cone-separation} gives
$$
        \min_{j\in J}|\theta_j|
        =\norm{\theta}_q\min_{j\in J}|\bar\theta_j|
        \ge\delta_p\norm{\theta}_q
        >\frac{\delta_p}{2}\norm{\theta}_q.
$$
Thus $\theta\in\mathcal O_{p,*}$.  Since $\theta$ was arbitrary, we
obtain
$$
        \mathcal C_{\ell}\setminus\{0\}
        \subseteq
        \mathcal O_{p,*}.
$$
The openness of $\mathcal O_{p,*}$ follows from its definition.

Next, we establish the restricted derivative estimate.
Fix $\theta\in\mathcal O_{p,*}$ and $\xi\in\mathcal E_J$, and write
$$
        \rho:=\norm{\theta}_q,
        \qquad
        \zeta:=\frac{\theta}{\rho}.
$$
For every $j\in J$, we have $\theta_j=\rho\zeta_j$.  Since $q-2<0$,
the map $r\mapsto r^{q-2}$ is decreasing on $(0,\infty)$, and the bound
$|\zeta_j|>\delta_p/2$ therefore gives
\begin{equation}\label{eq:app-lp-component-power-bound}
        |\theta_j|^{q-2}
        =
        \rho^{q-2}|\zeta_j|^{q-2}
        \le
        \rho^{q-2}
        \left(\frac{\delta_p}{2}\right)^{q-2}.
\end{equation}
Combining \eqref{eq:app-lp-component-power-bound} with
\eqref{eq:app-lp-restricted-inverse-derivative}, and using $\xi_j=0$ for
$j\notin J$, we obtain, for every $j\in[d]$,
\begin{equation}\label{eq:app-lp-componentwise-hessian-bound}
        \left|
        \bigl(H_{p,J}(\theta)\xi\bigr)_j
        \right|
        \le
        (q-1)\rho^{q-2}
        \left(\frac{\delta_p}{2}\right)^{q-2}|\xi_j|.
\end{equation}
Taking the $\ell_p$ norm gives
\begin{align*}
        \norm{H_{p,J}(\theta)\xi}_p
        &\le
        (q-1)\rho^{q-2}
        \left(\frac{\delta_p}{2}\right)^{q-2}\norm{\xi}_p \\
        &\le
        (q-1)\left(\frac{\delta_p}{2}\right)^{q-2}
        \rho^{q-2}\norm{\xi}_q,
\end{align*}
where the first inequality follows from
\eqref{eq:app-lp-componentwise-hessian-bound}, and the second inequality follows from
$\norm{\xi}_p\le\norm{\xi}_q$ for $p>q$.
Therefore, we complete the proof of \eqref{eq:app-lp-restricted-inverse-bound}.
\end{proof}

\paragraph{Why the Euclidean term can be omitted.}
Fix $\xi\in\mathcal E_J$ and suppose that
$\theta+s\xi\in\mathcal O_{p,*}$ for every $s\in[0,1]$.
Although $\psi_p^*$ is not twice differentiable on
$\mathbb R^d\setminus\{0\}$, the map
$s\mapsto\nabla\psi_p^*(\theta+s\xi)$ is differentiable and satisfies
$$
        \frac{\dd}{\dd s}\nabla\psi_p^*(\theta+s\xi)
        =
        H_{p,J}(\theta+s\xi)\xi.
$$

We begin with the discrete dynamics and show that, for all sufficiently
large $t$, the entire segment from $\theta_t$ to $\theta_{t+1}$ lies
in $\mathcal O_{p,*}$.  For either discrete recursion, define
$$
        \Delta_t:=\theta_{t+1}-\theta_t,
        \qquad
        \zeta_t(s):=\theta_t+s\Delta_t,
        \qquad s\in[0,1].
$$
Then we have $b(w)\in\calS_X\subseteq\mathcal E_J$ and
$-b(w)\in\mathcal C_\ell$ for every $w$.  Since each momentum iterate
is a nonnegative combination of normalized loss gradients and $m_{-1}=0$, we have
$m_t,\Delta_t\in\calS_X$ and $-m_t\in\mathcal C_\ell$.  
Consequently,
\begin{equation}\label{eq:app-lp-discrete-cone-decomposition}
        \zeta_t(s)
        =\theta_0+z_{t,s},
        \qquad
        z_{t,s}:=
        -\sum_{k<t}\eta_km_k-s\eta_tm_t
        \in\mathcal C_\ell.
\end{equation}

The proof of \Cref{lem:disc-growth} establishes
$\norm{\theta_t}_q=\Theta(S_t)$ and $\norm{m_t}_q=O(1)$ before
using the inverse mirror derivative.
Then we have $\norm{\Delta_t}_q=O(\eta_t)$.  
Applying these bounds to
\eqref{eq:app-lp-discrete-cone-decomposition} yields
\begin{equation}\label{eq:app-lp-discrete-segment-growth}
\begin{aligned}
        \norm{\zeta_t(s)}_q=\Theta(S_t),
        \qquad
        \norm{z_{t,s}}_q=\Theta(S_t),
\end{aligned}
\end{equation}
uniformly over $s\in[0,1]$.
Since $S_t\to\infty$ by \Cref{lem:disc-cumulative-time},
\eqref{eq:app-lp-discrete-segment-growth} ensures that both
$\zeta_t(s)$ and $z_{t,s}$ are nonzero for all sufficiently large
$t$, uniformly over $s\in[0,1]$.  Moreover,
\eqref{eq:app-lp-discrete-cone-decomposition} and the definition of
$\calK_{\ell,p}$ give
$$
        \kappa_{t,s}:=
        \frac{z_{t,s}}{\norm{z_{t,s}}_q}
        \in\calK_{\ell,p}.
$$
Then we have
\begin{equation}\label{eq:app-lp-discrete-cone-approach}
\begin{aligned}
        \sup_{s\in[0,1]}
        \operatorname{dist}_q
        \left(
        \frac{\zeta_t(s)}{\norm{\zeta_t(s)}_q},
        \calK_{\ell,p}
        \right)
        &\le
        \sup_{s\in[0,1]}
        \norm{
        \frac{\zeta_t(s)}{\norm{\zeta_t(s)}_q}
        -\kappa_{t,s}
        }_q\\
        &\le
        2\norm{\theta_0}_q
        \sup_{s\in[0,1]}
        \frac{1}{\norm{z_{t,s}}_q}
        =O(S_t^{-1})
        \longrightarrow0,
\end{aligned}
\end{equation}
where $\operatorname{dist}_q$ denotes the distance induced by
$\norm{\cdot}_q$, the second inequality from that $\norm{\frac{x}{\norm{x}_q}-\frac{y}{\norm{y}_q}}_q\le\frac{2\norm{x-y}_q}{\norm{y}_q}$ and the last equality follows from
\eqref{eq:app-lp-discrete-segment-growth}.  
For all sufficiently large $t$, we have
$$
\begin{aligned}
        \min_{j\in J}
        \frac{|\zeta_{t,j}(s)|}{\norm{\zeta_t(s)}_q}
        &\ge
        \min_{j\in J}|(\kappa_{t,s})_j|
        -
        \norm{
        \frac{\zeta_t(s)}{\norm{\zeta_t(s)}_q}
        -\kappa_{t,s}
        }_q\\
        &>\frac{\delta_p}{2},
        \qquad  \forall s\in[0,1],
\end{aligned}
$$
where the first inequality follows from the triangle inequality and the second inequality follows from \eqref{eq:app-lp-discrete-cone-approach} and \Cref{ass:loss-cone-separation}.
By the definition of $\mathcal O_{p,*}$, we know that the entire
segment $\{\zeta_t(s):s\in[0,1]\}$ is contained in
$\mathcal O_{p,*}$ for all sufficiently large $t$.

Since $\Delta_t\in\mathcal E_J$, it yields
\begin{equation}\label{eq:app-lp-two-hessian-uses}
\begin{aligned}
        w_{t+1}-w_t
        &=
        \int_0^1H_{p,J}(\zeta_t(s))\Delta_t\dd s,\\
        D_{\psi_p^*}(\theta_{t+1},\theta_t)
        &=
        \int_0^1(1-s)
        \left\langle\Delta_t,
        H_{p,J}(\zeta_t(s))\Delta_t\right\rangle\dd s.
\end{aligned}
\end{equation}
Applying \eqref{eq:app-lp-restricted-inverse-bound} to the identities in
\eqref{eq:app-lp-two-hessian-uses} and using
$\norm{\Delta_t}_q=O(\eta_t)$,
$\norm{\zeta_t(s)}_q=\Theta(S_t)$ yields
\begin{align}\label{eq:app-lp-discrete-recovered-bounds}
        \norm{w_{t+1}-w_t}_p
        &=
        O\left(\eta_t(1+S_t)^{-\frac{p-2}{p-1}}\right),
        \nonumber\\
        D_{\psi_p^*}(\theta_{t+1},\theta_t)
        &=
        O\left(\eta_t^2(1+S_t)^{-\frac{p-2}{p-1}}\right).
\end{align}
Thus \eqref{eq:app-lp-discrete-recovered-bounds} recovers the only two
estimates in the discrete proof that use the inverse
mirror derivative.  
These estimates hold once the update segments enter
$\mathcal O_{p,*}$. 
Equations \eqref{eq:app-lp-discrete-recovered-bounds} provide the bounds
required by
\Cref{lem:disc-momentum-work,lem:disc-h-lower,lem:disc-cross}.  
The proof of \Cref{thm:descent-fixedbeta} then gives
\begin{equation}\label{eq:app-lp-moving-comparison-rate}
        D_{\psi_p}\left(u,\frac{w_T}{R_T}\right)
        =O\left(\frac{\Lambda_p(S_T)}{R_T}\right)
        =O\left(R_T^{-1}\right),
\end{equation}
where the last equality follows from $p>2$.

It remains to replace the running normalization $R_T$ in
\eqref{eq:app-lp-moving-comparison-rate} by $r_T$, and then to derive the margin rate.  
We proceed in two steps.  
For notational simplicity, write
$$
        z:=\frac{w}{R},
        \qquad
        \alpha:=\norm{z}_{\psi_p}=\frac{r}{R},
        \qquad
        y:=\frac{w}{r},
        \qquad
        z=\alpha y.
$$
First, $r\le R$ implies that $z$ lies in the compact unit ball of
$\norm{\cdot}_{\psi_p}$.  Since
\eqref{eq:app-lp-moving-comparison-rate} gives
$D_{\psi_p}(u,z)\to0$, strict convexity implies that $z\to u$, and
hence $\alpha\to1$ and $y\to u$.  
Using $\psi_p(u)=\psi_p(y)=1$ and the homogeneity of $\nabla\psi_p$, we obtain
\begin{equation}\label{eq:app-lp-radial-bregman-identity}
        D_{\psi_p}(u,\alpha y)
        =
        1+(p-1)\alpha^p-p\alpha^{p-1}
        +\alpha^{p-1}D_{\psi_p}(u,y).
\end{equation}
The scalar function $1+(p-1)\alpha^p-p\alpha^{p-1}$ is nonnegative on $[0,\infty)$,
since it is minimized at $\alpha=1$.  
Therefore,
\begin{equation}\label{eq:app-lp-unit-normalized-bregman-rate}
        D_{\psi_p}(u,y)
        \le
        \alpha^{1-p}D_{\psi_p}(u,z)
        =O(R^{-1}).
\end{equation}

Second, for the margin rate, only local quadratic control on the data subspace is needed.  
Let $P_J$ denote the coordinate projection onto $\mathcal E_J$.  
Since every $a_i$ is supported on $J$,
$\ip{a_i}{P_Ju}=\ip{a_i}{u}$ for every $i\in[n]$.
In particular, $P_Ju\ne0$ because $\widehat\gamma>0$.
If $P_Ju\ne u$, then the definition of $\norm{\cdot}_{\psi_p}$ gives
$c:=\norm{P_Ju}_{\psi_p}\in(0,1)$, and
$$
        \norm{\frac{P_Ju}{c}}_{\psi_p}=1,
        \qquad
        \min_i\ip{a_i}{\frac{P_Ju}{c}}
        =\frac{\widehat\gamma}{c}
        >\widehat\gamma.
$$
This contradicts the definition of $\widehat\gamma$, and hence $P_Ju=u$.
Setting $s=0$ in \eqref{eq:app-lp-discrete-cone-approach} gives
$$
        \operatorname{dist}_q
        \left(
        \frac{\theta}{\norm{\theta}_q},
        \calK_{\ell,p}
        \right)
        \longrightarrow0.
$$
Since $\theta=\nabla\psi_p(w)$, $w=Rz$, and $\nabla\psi_p$ is
homogeneous of degree $p-1$, we have
$$
        \frac{\theta}{\norm{\theta}_q}
        =
        \frac{\nabla\psi_p(z)}{\norm{\nabla\psi_p(z)}_q}
        \longrightarrow
        \frac{\nabla\psi_p(u)}{\norm{\nabla\psi_p(u)}_q},
$$
where the convergence follows from $z\to u$, the continuity of
$\nabla\psi_p$, and $\nabla\psi_p(u)\ne0$.  Since
$\calK_{\ell,p}$ is closed, we have
$$
        \frac{\nabla\psi_p(u)}{\norm{\nabla\psi_p(u)}_q}
        \in\calK_{\ell,p}.
$$
By \Cref{ass:loss-cone-separation}, $u_j\ne0$ for every $j\in J$, so
$\nabla^2\psi_p(u)$ is positive definite on $\mathcal E_J$.  
Therefore, for all $y$ sufficiently close to $u$, we have
\begin{equation}\label{eq:app-lp-active-quadratic-control}
        D_{\psi_p}(u,y)
        \ge
        c_p\norm{P_J(y-u)}_2^2.
\end{equation}
By \Cref{ass:data_bound} we have
$\max_{i\in[n]}\norm{a_i}_2\le p^{-1/p}C_X$.
Then we obtain
\begin{align}
        0
        &\le
        \widehat\gamma-\min_i\ip{a_i}{y}\nonumber\\
        &\le
        \max_i\left|\ip{a_i}{P_J(u-y)}\right|
        \le
        p^{-1/p}C_X\norm{P_J(u-y)}_2
        =O\left(R^{-1/2}\right).
        \label{eq:app-lp-unit-normalized-margin-rate}
\end{align}

Finally, substituting $R_T=\Theta(S_T^{1/(p-1)})$ into \eqref{eq:app-lp-unit-normalized-margin-rate} recovers the rates in
\Cref{thm:descent-fixedbeta} with $\psi=\psi_p$.
The flow case is analogous and is omitted; it additionally requires
$m(0)\in\calS_X$, which includes the standard initialization $m(0)=0$.

\Cref{lem:app-data-cone-sufficient} gives a sufficient condition for
\Cref{ass:loss-cone-separation}: in each active coordinate $j\in J$, the
entries $a_{ij}$, $i\in[n]$, have the same strict sign.
\begin{appendixlemma}
\label{lem:app-data-cone-sufficient}
Suppose that, for every $j\in J$, there exists $s_j\in\{-1,1\}$ such
that
\begin{equation}\label{eq:app-data-cone-condition}
        s_j a_{ij}>0,
        \qquad i\in[n].
\end{equation}
Then \Cref{ass:loss-cone-separation} holds.
\end{appendixlemma}

\begin{proof}
For each $j\in J$, define
$$
        \delta_j:=
        \min_{i\in[n]}
        \frac{s_ja_{ij}}{\norm{a_i}_q}>0.
$$
We know that every negative loss gradient is a positive
combination of the signed data vectors:
$$
        -\nabla\Loss(w)
        =
        \frac1n\sum_{i=1}^n
        \bigl(-\ell'(\ip{a_i}{w})\bigr)a_i,
        \qquad
        -\ell'(\ip{a_i}{w})>0.
$$
It follows that every
$z\in\operatorname{cone}\{-\nabla\Loss(w):w\in\R^d\}$ can be expressed as
$z=\sum_{i=1}^n\alpha_i a_i$ for some coefficients
$\alpha_i\ge0$, $i\in[n]$.  
For each $j\in J$, we have
$$
        s_jz_j
        =
        \sum_i\alpha_i s_ja_{ij}
        \ge
        \delta_j\sum_i\alpha_i\norm{a_i}_q
        \ge
        \delta_j\norm{z}_q,
$$
where the first inequality follows from the definition of $\delta_j$, and the
second inequality follows from the triangle inequality.  
By continuity, the same
inequality holds for every $z\in\mathcal C_{\ell}$.  In particular, every
$\zeta\in\calK_{\ell,p}$ satisfies
$$
        |\zeta_j|\ge\delta_j,
        \qquad j\in J.
$$
Thus
$$
        \delta_p:=\min_{j\in J}\delta_j>0
$$
satisfies \eqref{eq:app-loss-cone-separation}, which proves
\Cref{ass:loss-cone-separation}.
\end{proof}

\end{document}